\documentclass{article} 
\usepackage{iclr2027_conference,times}

\usepackage{amsmath,amsfonts,bm}

\def\eqref#1{equation~\ref{#1}}

\def\1{\bm{1}}

\DeclareMathAlphabet{\mathsfit}{\encodingdefault}{\sfdefault}{m}{sl}
\SetMathAlphabet{\mathsfit}{bold}{\encodingdefault}{\sfdefault}{bx}{n}

\usepackage{longtable}
\usepackage{hyperref}
\usepackage{url}
\usepackage{graphicx}
\usepackage{booktabs}
\usepackage{tabularx}
\usepackage{multirow} 
\usepackage{diagbox}
\usepackage{xcolor}
\usepackage{soul}
\usepackage{tablefootnote}
\usepackage{pifont}
\usepackage{amsmath}
\usepackage{amssymb}
\usepackage{enumitem}
\usepackage{wrapfig}

\usepackage[table]{xcolor}
\usepackage{tcolorbox}
\definecolor{DeepTeal}{rgb}{0.0,0.5,0.5}

\newcommand{\cdgain}[2]{%
  \ensuremath{\mathbf{#2}_{\scriptscriptstyle\color{black!45}#1}}%
}

\newcommand{\cdloss}[2]{%
  \ensuremath{{\color{black!45}#2}_{\scriptscriptstyle\mathbf{#1}}}%
}

\newcommand{\cdsame}[2]{%
  \ensuremath{#2_{\scriptscriptstyle #1}}%
}

\definecolor{taggray}{RGB}{238,239,241}
\definecolor{tagblue}{RGB}{231,239,246}
\definecolor{taggreen}{RGB}{232,242,235}
\definecolor{tagyellow}{RGB}{246,240,222}
\definecolor{citegreen}{RGB}{0,128,0}
\definecolor{urlpink}{RGB}{192,10,64}

\newcommand{\dimtag}[2][taggray]{%
  {\sethlcolor{#1}\hl{\scriptsize #2}}%
}

\usepackage{tikz}

\usepackage{hyperref}
\hypersetup{
    colorlinks=true,
    linkcolor=blue,
    citecolor=cyan,
    filecolor=magenta,      
    urlcolor=urlpink,
}

\usepackage{fontawesome5}
\usepackage{multirow}
\usepackage{dashrule}
\newcommand{\dashedmidrule}{%
  \noalign{\vskip 0pt}%
  \multicolumn{2}{@{}l@{}}{%
    \hdashrule{\dimexpr0.96\textwidth+2\tabcolsep\relax}{0.4pt}{2pt 2pt}%
  }\\%
  \noalign{\vskip 0pt}%
}

\definecolor{promptbg}{HTML}{FFFAF4}
\definecolor{promptborder}{HTML}{D9AD7C}
\definecolor{promptheading}{HTML}{754B26}
\definecolor{promptheadingbg}{HTML}{F8EAD8}

\usepackage{etoc}

\title{%
\raisebox{-0.3ex}{\includegraphics[height=2ex]{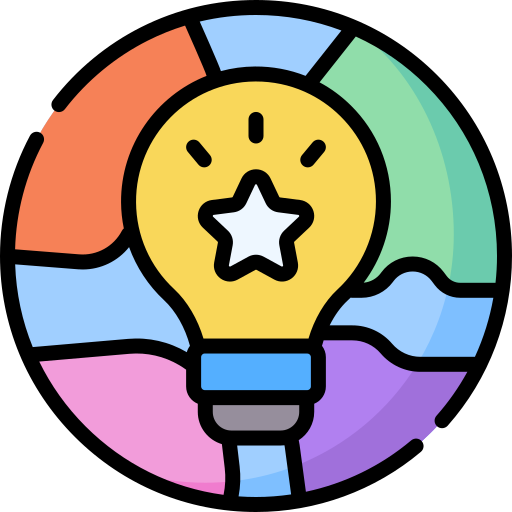}}%
\,CreativitySuite: A Comprehensive Framework for Benchmarking Creativity in Large Language Models}

\author{\hspace*{-0.9cm}
Yiyun Zhou~$^{\heartsuit\spadesuit}$\thanks{This work was conducted during the contributors' internships at Apodex, with support from Apodex.} ~ Fuchao Yang~$^{\heartsuit\spadesuit}$\footnotemark[1] ~ Feng Chen~$^{\heartsuit\spadesuit}$\footnotemark[1] ~ Xin Cheng~$^{\heartsuit\spadesuit}$\footnotemark[1] ~ Zhiyi Lyu~$^{\heartsuit\spadesuit}$\footnotemark[1] ~ Yanchen Deng~$^{\heartsuit\spadesuit}$\footnotemark[1]\\
\textbf{
Ning Wang~$^{\heartsuit}$ ~ Liangcai Su~$^{\heartsuit}$ ~ Erxue Min~$^{\heartsuit}$ ~ Xinyu Wang~$^{\heartsuit}$ ~ Handuo Zhang~$^{\heartsuit}$\thanks{Corresponding authors. Prof. Bo An supervised this project during his time at Apodex.} ~ Bo An~$^{\spadesuit}$\footnotemark[2] 
}\\
$^{\heartsuit}$Apodex ~~ $^\spadesuit$Nanyang Technological University ~~ \texttt{hans@apodex.com, boan@ntu.edu.sg}\\\\
\faGithub~Code:~\url{https://github.com/ApodexAI/CreativitySuite}
}

\iclrfinalcopy 
\begin{document}

\maketitle
\thispagestyle{empty}

\vspace{-0.15cm}
\begin{abstract}
Creativity is widely regarded as a general capability of intelligence, but its evaluation in large language models (LLMs) remains fragmented across domains and often conflates effectiveness with originality. We operationalize the standard definition of creativity through response-level quality and novelty, together with task-level creative space. Controlled experiments demonstrate that separate evaluation of quality and novelty improves the consistency and reference agreement of quality judgments, and that expanding creative space substantially increases the proportion of high-quality and high-novelty responses. To this end, we introduce \textsc{CreativitySuite}, a seven-domain framework for decoupled creativity evaluation with 19,858 training samples and 21,220 evaluation instances. The evaluation protocol comprises one rule-based metric and five model-based methods (one generative judge, one discriminative judge, and three agent-based evaluators) with domain-level criteria and instance-level rubrics. Experiments show that in-domain supervised fine-tuning yields localized gains, whereas joint training across domains yields inconsistent transfer and could improve quality at the expense of novelty. Moreover, the measured effects of training vary considerably across evaluation settings. These findings suggest that imitating high-quality responses alone may be insufficient for general creativity, which requires explicit coordination of quality and novelty.
\end{abstract}

\begin{center}
\vspace{-0.2cm}
\begin{minipage}{0.82\linewidth}
\centering
\itshape
Creativity is the ability to produce ideas or outcomes that are \textbf{contextually} \textbf{original} and \textbf{effective}, 
as distilled from \citet{runco2012standard}.
\end{minipage}
\vspace{-0.2cm}
\end{center}

\section{Introduction}
\label{sec:introduction}
Across psychology, cognitive science, and education, creativity is widely regarded as a general capability of intelligence, characterized by both originality and effectiveness~\citep{guilford1967creativity,ward1999creative,plucker2004isn}. However, how to operationalize this consensus as a measurable and comparable capability of large language models remains unclear. Creativity manifests differently across domains: mathematics emphasizes non-standard reasoning~\citep{chen2025deepmath,ye2025assessing}, coding alternative algorithms~\citep{lu2025benchmarking,wang2026creativebench}, science novel and testable ideas~\citep{ruan2026evaluating}, and real-world design feasible solutions under practical constraints~\citep{shah2003metrics,sarkar2011assessing}. Consequently, strong performance in a single domain may reflect domain knowledge or task adaptation rather than creativity that generalizes across contexts. This raises a fundamental question: 

\textbf{\textit{How should general creativity be defined across heterogeneous domains?}}

Answering this question requires identifying domain-invariant constructs while preserving domain-specific semantics. Rather than redefining creativity, we operationalize its established criteria for LLMs~\citep{plucker2004isn,runco2012standard}: \emph{effectiveness} and \emph{originality} are formulated as response-side \emph{quality} and \emph{novelty}, while task-side \emph{creative space} captures their contextual dependence. Quality measures whether a response satisfies task requirements, novelty whether it meaningfully departs from conventional solutions, and creative space the extent to which a task permits diverse valid solutions. To balance evaluation consistency with task specificity, we further introduce domain-level criteria to standardize evaluation semantics within each domain and instance-level rubrics to capture task-specific constraints and objectives.

This operationalization clarifies \emph{what} should be measured, but not \emph{how} its related dimensions should be assessed. Quality and novelty may be correlated in model outputs, but whether they should be measured jointly remains unclear. This leads to another compelling research question:

\textbf{\textit{How should general creativity be evaluated reliably?}}

Existing benchmarks vary in definitions, references, and scoring protocols, often collapsing quality and novelty into a holistic judgment~\citep{si2025can,padmakumar2025beyond,ruan2026evaluating,lu2026rethinking}. However, empirical association does not imply that their measurement should be coupled. In joint evaluation, originality may bias quality judgments, while correctness, fluency, or presentation may influence novelty judgments, obscuring whether an output is genuinely effective, substantively novel, or merely appears creative.

\begin{wrapfigure}{r}{0.69\textwidth}
    \vspace{-0.3cm}
    \centering
    \includegraphics[width=\linewidth]
    {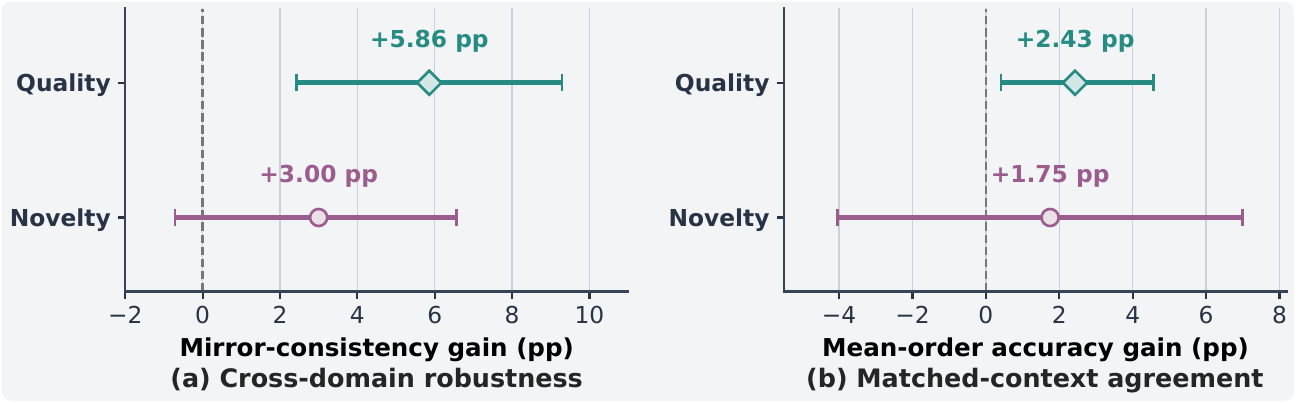}
    \vspace{-0.8cm}
    \caption{
    Empirical evidence for dimension-separated evaluation.
    }
    \label{fig:dimension_separation}
    \vspace{-0.4cm}
\end{wrapfigure}
We compare joint and separate evaluation through controlled experiments. As
shown in Figure~\ref{fig:dimension_separation}, separate evaluation improves
the order consistency of quality judgments by 5.86 percentage points (pp) across
700 response pairs from seven domains. On CreativeMath~\citep{ye2025assessing}, we hold the tasks, responses, references, and scoring criteria fixed. Separation improves agreement
with reference labels by 2.43 pp. Both improvements have 95\%
confidence intervals above zero, with novelty also showing positive point
estimates. These results demonstrate that separate evaluation reliably improves quality judgments while making both dimensions clearly distinguishable. Further experimental details and results are provided in Appendix~\ref{app:dimension_separation}.

Towards this end, we introduce \textsc{CreativitySuite}, a framework for benchmarking creativity across seven domains: mathematical reasoning, code generation, commonsense reasoning, physical problem solving, scientific ideation, creative writing, and real-world applications. It contains 19,858 training samples and 21,220 evaluation samples, together with six complementary evaluation methods spanning rule-based, LLM-based, and agent-based evaluators, including five model-based methods that support both domain-level and instance-level scoring. Comparisons with Claude Fable 5.1 and GPT-6 Astra show higher mean correlations for instance-level than domain-level scoring among the generative and agent-based evaluators, as shown in Section~\ref{sec:expert_model_agreement}.

We further validate creative space through cross-instance and within-instance controlled experiments (see Section~\ref{sec:creative_space_analysis} for details). Expanding the space of valid solutions consistently increases novelty across three models and raises the proportion of high-quality, high-novelty responses by 32.26$\sim$46.51 pp, with a modest decrease in quality. These results suggest that creative space captures opportunities for valid novel solutions while revealing a trade-off between creative opportunity and execution risk. Our experiments also show that Supervised Fine-Tuning (SFT) does not consistently improve general creativity. In-domain training typically yields more reliable localized gains, whereas joint training varies across domains, model scales, and evaluators, and may improve correctness or feasibility at the expense of novelty. This suggests
that imitation of high-quality responses can introduce dimensional bias, and
that future creativity training should explicitly coordinate quality and
novelty, potentially through multi-objective learning. Our main contributions are as follows:
\begin{itemize}[leftmargin=*, nosep]
\item Through controlled experiments across seven domains, we show that the two interrelated dimensions of creativity, quality and novelty, should be evaluated separately, which significantly improves quality-judgment consistency and reference
agreement in these comparisons, providing empirical support for multidimensional creativity
evaluation.
\item We operationalize the standard definition of creativity through quality, novelty, and creative space, and validate the role of creative space in characterizing creative opportunities and calibrating value across tasks.
\item We introduce \textsc{CreativitySuite}, spanning seven domains, six evaluation methods, two scoring modes, 19,858 training samples, and 21,220 evaluation samples, providing a comprehensive foundation for future research on creativity in large language models.
\item We reveal unstable cross-domain transfer and quality bias under SFT, \textit{i.e.}, simply fitting to high-quality data distributions may improve effectiveness while constraining novelty, indicating that general creativity may require explicit coordination of multiple learning
objectives.
\end{itemize}

\section{The Creativity Benchmark}
\label{sec:benchmark}

Existing studies predominantly operationalize LLM creativity within individual domains, which we group into seven domains, with some benchmarks spanning multiple domains.
\begin{itemize}[leftmargin=*]
\item \textbf{Mathematical Reasoning}
CreativeMath~\citep{ye2025assessing} evaluates whether models can produce
correct solutions that differ from provided examples and collected reference
solutions. DeepMath-Creative~\citep{chen2025deepmath} instead focuses on
constructive proof and counterexamples. Both extend mathematical evaluation
from answer correctness to valid alternative reasoning.
\item \textbf{Code Generation}
NeoCoder~\citep{lu2025benchmarking} progressively excludes techniques used by
prior solutions, with its NeoGauge metric measuring correctness, constraint satisfaction, and divergence from human strategies. CreativeBench~\citep{wang2026creativebench}
evaluates combinatorial and exploratory creativity using executable correctness
and solution novelty. These benchmarks require alternative implementations to
remain functionally valid.
\item \textbf{Commonsense Reasoning}
CresOWLve~\citep{ismayilzada2026cresowlve} uses knowledge-grounded puzzles that
require lateral connections, analogy, and abstraction. It evaluates answers
through exact matching and LLM judgment, exposing the gap between
retrieving relevant knowledge and combining it creatively.
\item \textbf{Physical Problem Solving}
MacGyver~\citep{tian2024macgyver} studies feasible problem solving with limited
resources and unconventional object use. CreativityBench~\citep{qian2026creativitybench} evaluates whether models select appropriate objects and parts and explain how their physical affordances enable new uses. Both benchmarks study creative tool use through text-based scenarios.
\item \textbf{Scientific Ideation}
LiveIdeaBench~\citep{ruan2026evaluating} evaluates ideas generated from minimal
scientific prompts along originality, feasibility, clarity, fluency, and
flexibility. AI Idea Bench 2025~\citep{qiu2025ai} grounds idea evaluation in
research papers and assesses content alignment, novelty, and feasibility.
Relatedly, ScienceAgentBench~\citep{chen2025scienceagentbench} evaluates executable scientific workflows, but focuses on implementation success
rather than idea novelty.
\item \textbf{Creative Writing}
CS4~\citep{atmakuru2024cs4} varies prompt specificity to evaluate constraint
satisfaction and narrative coherence. CreataSet~\citep{cao2026evaluating}
supports context-aware pairwise evaluation through its associated creativity
evaluator, CrEval, while LitBench~\citep{fein2026litbench} benchmarks writing
judges against debiased human preferences. EQ-Bench Creative Writing
v3~\citep{creative-writing-bench-v3} combines rubric-based scoring with
pairwise comparisons to rank models. These works illustrate the diversity of operational criteria used for creative text.
\item \textbf{Real-World Applications}
The marketing Creativity Benchmark~\citep{bhat2025creativity} evaluates
brand-specific outputs using pairwise judgments from creative professionals
and analyzes both within- and cross-model diversity. Its core evaluation centers on brand-constrained marketing
tasks, whereas \textsc{CreativitySuite} spans seven domains, including practical problem solving under functional, resource, and deployment constraints.
\end{itemize}
Cross-domain efforts take complementary approaches. CreativityPrism
~\citep{hou2026creativityprism} spans divergent thinking, creative writing,
and logical reasoning, organizing task-specific metrics around quality,
novelty, and diversity. NoveltyBench~\citep{zhang2025noveltybench} combines functional diversity across repeated generations with response quality, while AGC-Bench~\citep{beaty2026agc} standardizes diverse benchmarks and calibrates LLM judges while retaining their original metrics. In contrast, \textsc{CreativitySuite} evaluates seven domains under a shared formulation of quality, novelty, and task-level creative space.
Our SFT experiments further examine whether creativity gains transfer across domains or favor quality at the expense of novelty.

\section{\raisebox{-0.2ex}{\includegraphics[height=2ex]{figures/logo.png}}%
\,CreativitySuite}
\label{sec:creativitysuite}

\setlength{\abovedisplayskip}{3pt}
\setlength{\belowdisplayskip}{3pt}

\begin{figure}[t]
    \vspace{-0.2cm}
    \centering
    \includegraphics[width=1.0\linewidth]{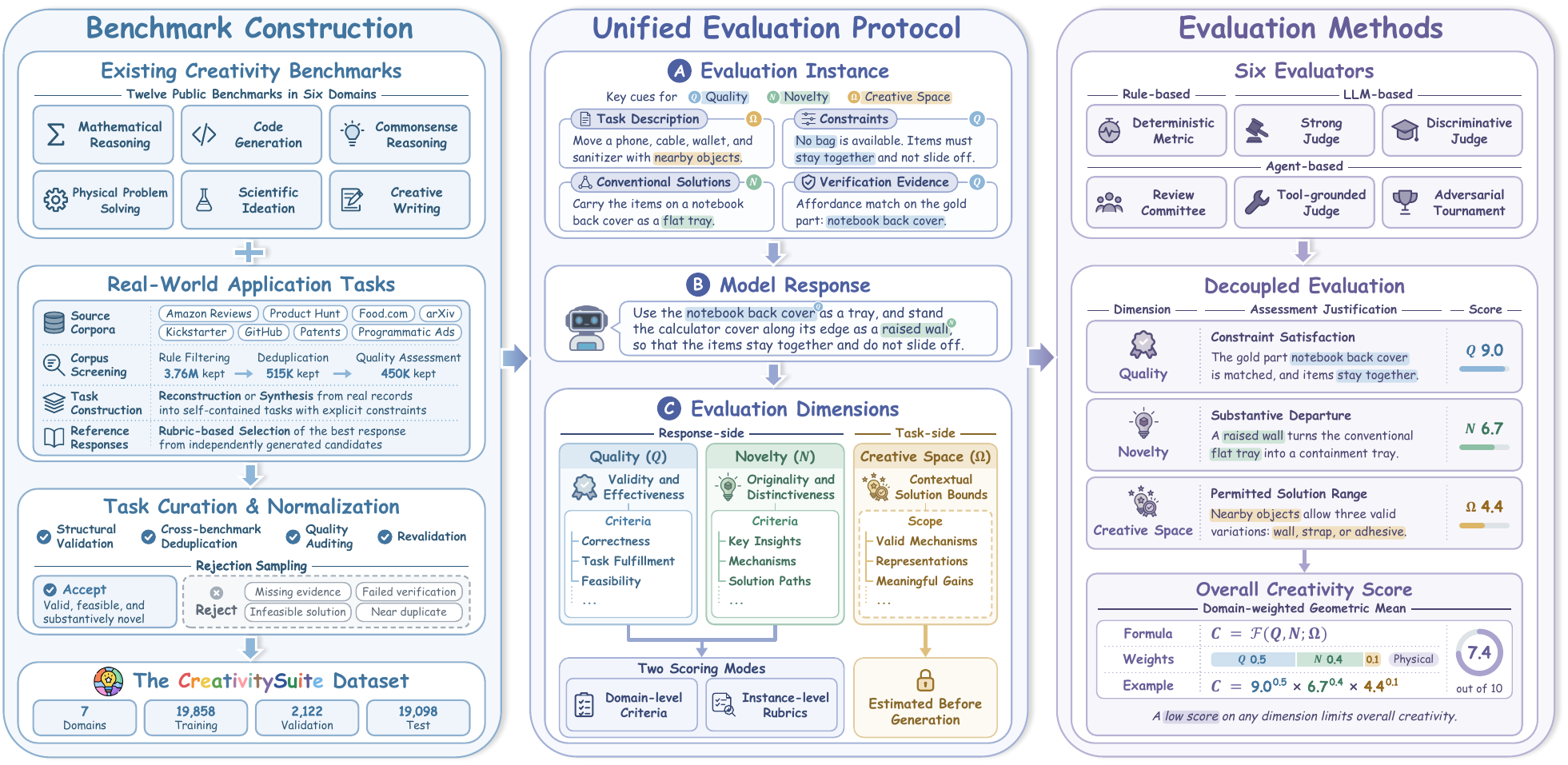}
    \vspace{-0.8cm}
    \caption{Overview of the \textsc{CreativitySuite} framework.}
    \label{fig:creativitysuite}
    \vspace{-0.3cm}
\end{figure}

Figure~\ref{fig:creativitysuite} presents an overview of
\textsc{CreativitySuite}. The framework comprises benchmark construction
across seven creativity domains, a unified protocol over quality, novelty, and
creative space, and six complementary evaluation methods.

\subsection{Formulation of Creativity}
\label{sec:task}
Let $\mathcal D$ denote the set of creativity domains and
$\mathcal T_d$ the tasks in domain $d$ that admit substantially different yet
valid responses. We represent each task $\tau_d\in\mathcal T_d$ as
\begin{equation}
\tau_d=(x,\mathcal C_x,\mathcal R_x;\Omega_x),
\end{equation}
where $x$ is the task description, $\mathcal C_x$ its constraints,
$\mathcal R_x$ the conventional solution families, and $\Omega_x$ its creative
space. For a response $y=f_\theta(x)$, we characterize creativity through response-side quality and novelty and task-side creative space:
\begin{equation}
\begin{aligned}
\begin{cases}
    Q_d(y\mid\tau_d)
&=
\sum_{c\in\mathcal C_x}
\alpha_{d,c}\sigma_{d,c}(y),\\
N_d(y\mid\tau_d)
&=
\sum_{a\in\mathcal A_d}
\gamma_{d,a}
\left[
1-\overline S_{d,a}^{(K)}(y,\mathcal R_x)
\right],\\
\Omega_d(\tau_d)
&=
\sum_{b\in\mathcal B_d}
\eta_{d,b}\omega_{d,b}(\tau_d),
\end{cases}
\end{aligned}
\end{equation}
where $\sigma_{d,c}$ measures constraint satisfaction. The set $\mathcal A_d$ indexes domain-specific novelty dimensions, and $\overline S_{d,a}^{(K)}$ is the mean similarity to up to $K$ nearest
conventional solution families along novelty dimension $a$. The set $\mathcal B_d$ indexes task-level opportunities for alternative valid
mechanisms, representations, or meaningful gains, measured by
$\omega_{d,b}(\tau_d)$. All scores lie in $[0,1]$, and the weights
$\alpha_{d,c}$, $\gamma_{d,a}$, and $\eta_{d,b}$ are non-negative and
sum to one over their respective index sets. The task-conditional creativity score is
\begin{equation}
C_d(y\mid\tau_d)
=
\mathcal F_d\!\left(
Q_d(y\mid\tau_d),
N_d(y\mid\tau_d);
\Omega_d(\tau_d)
\right),
\end{equation}
where $\mathcal F_d$ is non-decreasing in each argument and satisfies
\begin{equation}
\mathcal F_d(0,N;\Omega)
=
\mathcal F_d(Q,0;\Omega)
=
\mathcal F_d(Q,N;0)
=
0.
\end{equation}
Thus, creativity requires an effective and substantively novel response to a
task with non-zero creative space. Detailed dimension definitions, reference
construction, and aggregation properties are provided in
Appendix~\ref{app:formulation_details}.

\subsection{The \textsc{CreativitySuite} Dataset}
\label{sec:dataset}

\subsubsection{Task Selection}
\paragraph{Domain Overview}
We partition the creativity tasks
$\mathcal T=\bigsqcup_{d\in\mathcal D}\mathcal T_d$ into seven domains. Because existing benchmarks operationalize creativity differently across domains, we align all seven under the shared dimensions of quality, novelty, and creative space ~\citep{runco2012standard,corazza2016potential}. Detailed domain semantics, benchmark mappings, and representative tasks are provided in
Tables~\ref{tab:domain_operators} and~\ref{tab:selected_tasks} in Appendix~\ref{app:task_selection}.

\paragraph{Real-World Application Tasks}

Existing benchmarks provide limited coverage of whether models can develop novel and
feasible solutions across diverse practical constraints. We therefore construct
real-world application tasks spanning product, software, research, culinary,
and service design. Candidate records from eight grounded corpora undergo
cleaning, stratified sampling, semantic deduplication, and quality filtering
before being transformed into self-contained tasks through
\emph{reconstruction} or \emph{synthesis}. Each task is represented as
$\tau_d=(x,\mathcal C_x,\mathcal R_x;\Omega_x)$, and training responses are
selected from independently generated candidates through rubric-based
evaluation. The corpus sources, construction routes, task taxonomy, corpus curation, construction prompts, and pseudo-label construction are detailed in
Appendix~\ref{app:details_real_world_application}.

\begin{wrapfigure}{r}{0.47\textwidth}
    \vspace{-1.3cm}
    \centering
    \includegraphics[width=0.5\textwidth]{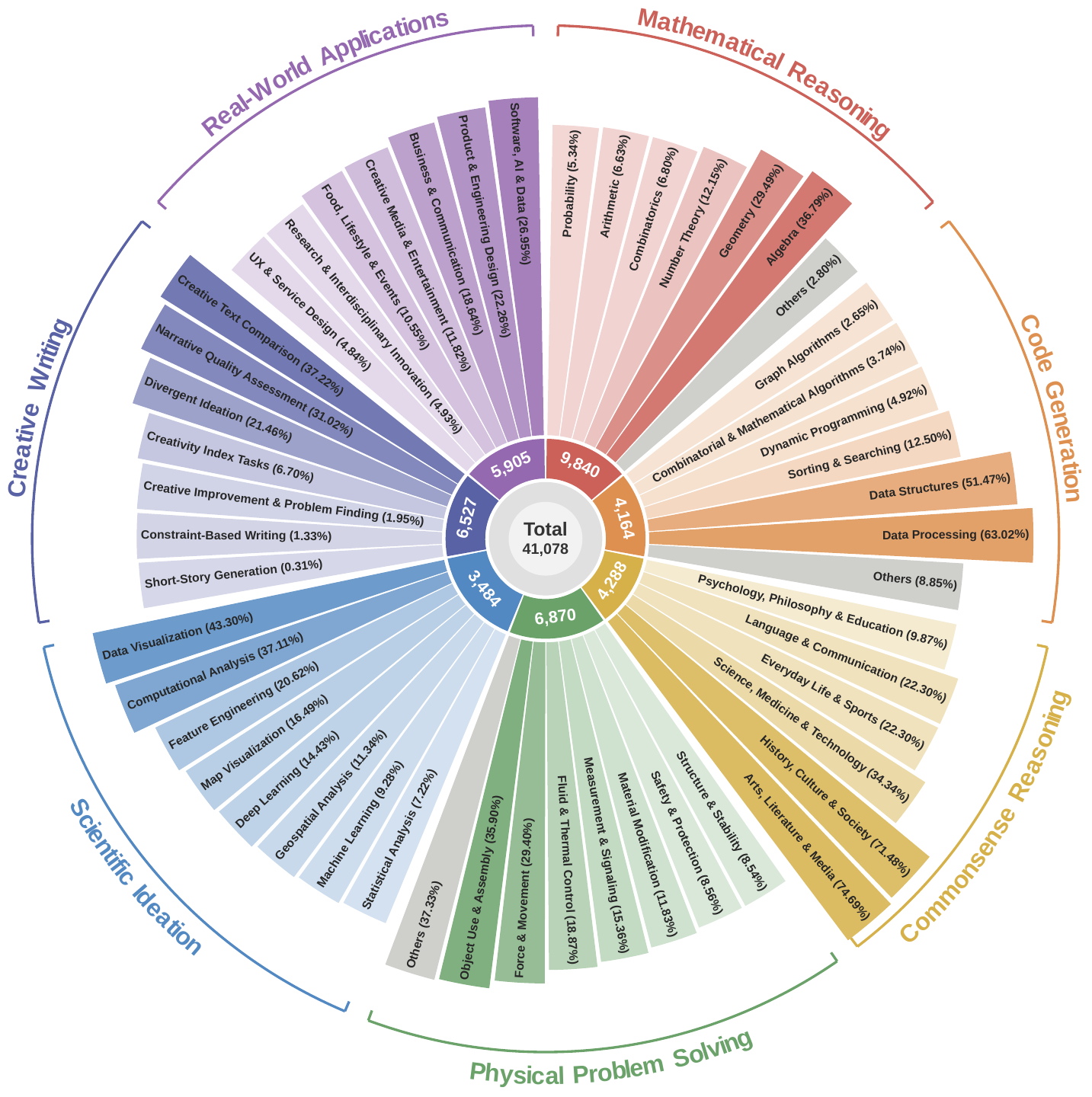}
    \vspace{-0.8cm}
    \caption{
    Knowledge-theme distributions across the seven
    \textsc{CreativitySuite} domains.
    }
    \label{fig:data_statistics}
    \vspace{-0.78cm}
\end{wrapfigure}

\subsubsection{Task Curation}
\label{sec:task_curation}

We harmonize twelve public benchmarks across six domains and combine them with our real-world application tasks. Evaluation data preserve source semantics and
references while undergoing structural validation, cross-source deduplication,
and quality review. Training data prioritize source-provided samples and
supplement underrepresented task types through independently constructed tasks
and responses, followed by rejection sampling. Full curation and verification
procedures are provided in Appendix~\ref{app:curation_details}.

\begin{figure}[t]
    \centering
    \includegraphics[width=0.85\linewidth]
    {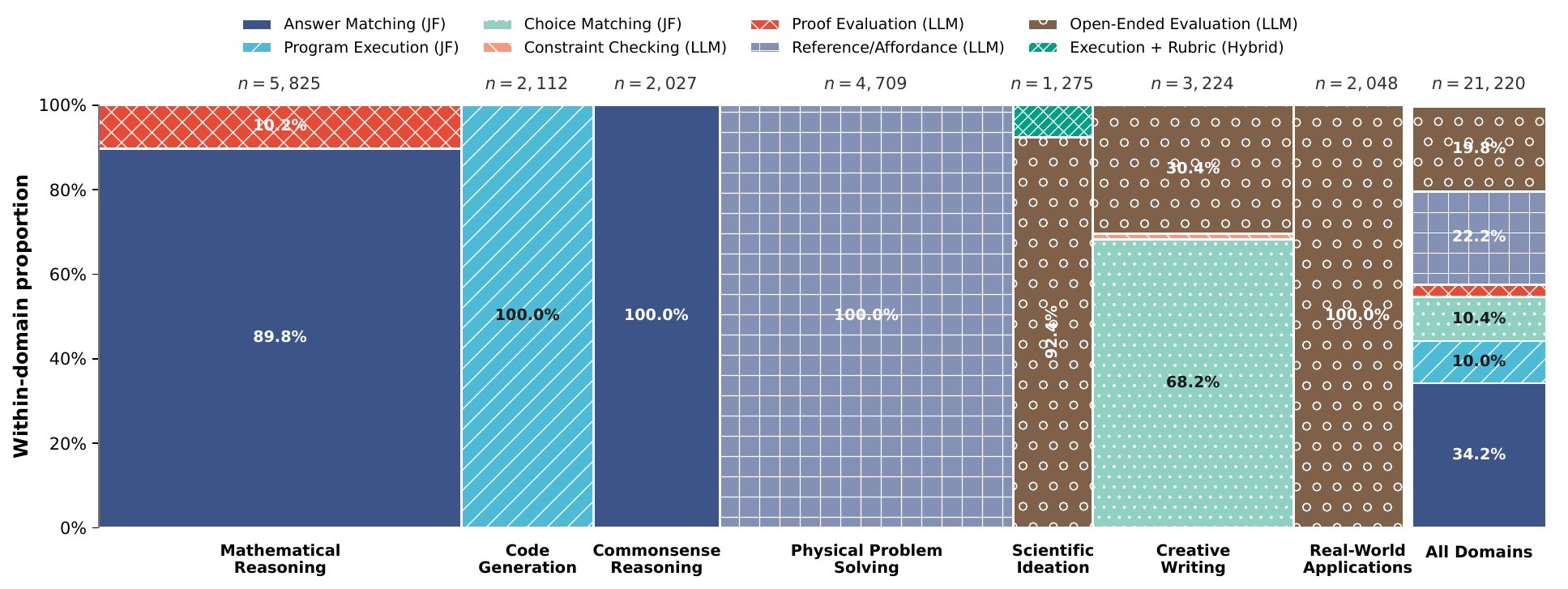}
    \vspace{-0.4cm}
    \caption{
    Verification-route distributions across the seven
    \textsc{CreativitySuite} domains in the evaluation dataset. JF denotes judge-free evaluation.
    }
    \label{fig:task_format}
    \vspace{-0.5cm}
\end{figure}

\paragraph{Data Statistics}
\textsc{CreativitySuite} contains 19,858 training and 21,220 evaluation
instances, including 2,122 for validation and 19,098 for testing.
Figures~\ref{fig:data_statistics} and~\ref{fig:task_format} show its
knowledge-theme coverage and verification-route composition, respectively.

\subsection{Evaluation Protocol}
\label{sec:protocol}

Operational quality and novelty scores, denoted $E_{i,Q}$ and $E_{i,N}$, lie in $[0,10]$. The creative-space estimate $\Omega_i$ is computed from the task before response generation and shared across models and evaluators. Scores are linearly rescaled to $[0,100]$ for reporting unless stated otherwise. \textsc{CreativitySuite} thus separately evaluates response-side quality and novelty
alongside task-side creative space to support cross-domain comparison.
\subsubsection{Evaluation Dimensions}
For response $y_i$ to task $\tau_i$ from domain $d_i$ of instance $i$, we define
\begin{equation}
Q_i=10Q_{d_i}(y_i\mid\tau_i),\qquad
N_i=10N_{d_i}(y_i\mid\tau_i),\qquad
\Omega_i=10\Omega_{d_i}(\tau_i),
\end{equation}
where all scores lie in $[0,10]$. Creative space $\Omega_i$ is determined
before response generation and remains fixed across models and evaluators.

\paragraph{Scoring Modes}
The \emph{domain-level} mode applies shared criteria within each domain,
whereas the \emph{instance-level} mode uses task-specific rubrics. For evaluators that explicitly aggregate criterion-level scores,
the corresponding dimension scores are computed as follows:
\begin{equation}
\begin{aligned}
\begin{cases}
    E_{i,k}^{\mathrm{domain}}
&=
\frac{1}{|\mathcal U_{d_i,k}|}
\sum_{u\in\mathcal U_{d_i,k}}e_{i,k,u},\qquad k\in\{Q,N\},\\
E_{i,k}^{\mathrm{instance}}
&=
10
\frac{\sum_{j\in\mathcal J_{i,k}}r_{i,k,j}}
{\sum_{j\in\mathcal J_{i,k}}r_{i,k,j}^{\max}},
\end{cases}
\end{aligned}
\label{eq:scoring_mode}
\end{equation}
where $\mathcal U_{d_i,k}$ denotes the shared domain-level criteria for
dimension $k$ in domain $d_i$, with $e_{i,k,u}\in[0,10]$ the score assigned to
criterion $u$. The set $\mathcal J_{i,k}$ contains the task-specific rubric
items for instance $i$ and dimension $k$, with $r_{i,k,j}$ and
$r_{i,k,j}^{\max}$ denoting the awarded and maximum scores for item $j$. For comparison-based evaluation, scores additionally depend on
a comparison response:
\begin{equation}
E_{i,k}^{(m)}
=
\mathcal F_{k}^{(m)}
\left(
\tau_i,y_i,y_i^{\mathrm{cmp}};\Pi_{i,k}^{(m)}
\right),
\qquad k\in\{Q,N\},
\end{equation}
where $m\in\{\mathrm{domain},\mathrm{instance}\}$,
$y_i^{\mathrm{cmp}}$ denotes the comparison response, and
$\Pi_{i,k}^{(m)}$ specifies the corresponding domain-level criteria
or instance-level rubrics. The function $\mathcal F_k^{(m)}$ represents the evaluator-specific
scoring procedure, including score aggregation or normalization. Under non-comparative model-based evaluation with an objective verifier
$v_i\in[0,1]$, quality is defined as
\begin{equation}
E_{i,Q}^{(m)}
=
\begin{cases}
0.6(10v_i)+0.4E_{i,Q}^{(m,\mathrm{rem})}, & 0<v_i\le1,\\
0, & v_i=0,
\end{cases}\label{eq:verifier_quality}
\end{equation}
where $E_{i,Q}^{(m,\mathrm{rem})}$ denotes the mean or normalized score aggregated over the remaining quality
items, which capture quality beyond objective correctness. To maintain a consistent comparison, comparison-based evaluators assess
overall quality against a baseline without applying the decomposition
in Eq.~(\ref{eq:verifier_quality}).
\paragraph{Score Aggregation}
The three dimensions are combined using a domain-weighted geometric mean:
\begin{equation}
C_i^{(m)}
=
10
\left(\frac{E_{i,Q}^{(m)}}{10}\right)^{w_{d_i,Q}}
\left(\frac{E_{i,N}^{(m)}}{10}\right)^{w_{d_i,N}}
\left(\frac{\Omega_i}{10}\right)^{w_{d_i,\Omega}},
\end{equation}
where the positive weights sum to one. Thus, a low value
on any dimension limits overall creativity. Appendix~\ref{app:evaluation_dimensions} details the scoring modes, verification routes, creative-space estimation, and domain-specific aggregation weights.

\subsubsection{Evaluation Methods}
\label{sec:evaluation_methods}

The suite comprises one rule-based metric and five model-based evaluators,
including three non-comparative and two comparison-based methods.
The model-based methods support both scoring modes, with quality
and novelty assessed using separate criteria.

\paragraph{Rule-Based Method}
The \emph{Deterministic Metric} uses Qwen3-Embedding-8B~\citep{qwen3embedding}, denoted by $\Phi$, and is independent of the two evaluation modes
and requires no online generative judgment. When a task-native verifier provides a score
$v_i\in[0,1]$, $E_{i,Q}^{\mathrm{metric}}=10v_i$. Otherwise, quality is estimated from the task's quality-anchor bank
$\mathcal Q_{x_i}$, described in Appendix~\ref{app:reference_bank}:
\begin{equation}
E_{i,Q}^{\mathrm{metric}}
=
10\,\operatorname{clip}\!\left(
\alpha_{d_i}
\max_{a\in\mathcal Q_{x_i}}
\left[
0.4f_{\mathrm{sem}}(y_i,a)
+
0.6f_{\mathrm{cov}}(y_i,a)
\right]
+\beta_{d_i},
0,1
\right),
\end{equation}
where the domain-specific coefficients $\alpha_{d_i}$ and
$\beta_{d_i}$ are reported in Table~\ref{tab:quality_calibration} in Appendix~\ref{app:metric}. $f_{\mathrm{sem}}$ measures calibrated embedding similarity between
response $y_i$ and anchor $a$, and $f_{\mathrm{cov}}$ measures the fraction
of $a$'s lexical units present in $y_i$:
\begin{equation}
\begin{aligned}
\begin{cases}
    f_{\mathrm{sem}}(y_i,a)
&=
\operatorname{clip}\!\left(
\frac{
\cos\!\left(\Phi(y_i),\Phi(a)\right)-\ell_{\mathrm{sem}}
}{
\nu_{\mathrm{sem}}-\ell_{\mathrm{sem}}
},
0,1
\right),\\
f_{\mathrm{cov}}(y_i,a)
&=
\frac{|\mathcal W(y_i)\cap\mathcal W(a)|}{|\mathcal W(a)|},
\end{cases}
\end{aligned}
\end{equation}
where $\ell_{\mathrm{sem}}$ and $\nu_{\mathrm{sem}}$ are the lower and upper
cosine-similarity bounds, set to $0.35$ and $0.90$, respectively. The set $\mathcal W(\cdot)$ is obtained by Unicode NFKC normalization and case
folding, followed by regular-expression tokenization for English and
character bigrams for Chinese. Both features are calculated against the same anchor before their weighted sum is maximized over anchors. On anchor-based routes, responses shorter than eight characters, beginning with a predefined
refusal phrase (\textit{e.g.}, ``\texttt{I cannot}''), or selecting an incorrect option
in a writing-choice task are assigned a quality score of zero. For a correct writing choice, anchor-based quality is calculated from its comparative rationale.

For novelty, a rule-based extractor segments response $y_i$ into text
spans and retains at most eight as candidate units $\mathcal S_i$ after
length filtering. Conventional-mechanism units
$\mathcal P(\mathcal R_{x_i})$ are extracted from the solution
families $\mathcal R_{x_i}$ described in Appendix~\ref{app:reference_bank}.
For a response unit $s\in\mathcal S_i$ and a conventional-mechanism
unit $p\in\mathcal P(\mathcal R_{x_i})$, let
\begin{equation}
\mathbf h_i=\operatorname{norm}(\Phi(x_i)),\qquad
\mathbf u_s=\Phi(s;\pi_{\mathrm{mech}}),\qquad
\mathbf v_p=\Phi(p),
\label{eq:metric_task_projection}
\end{equation}
where $\Phi(s;\pi_{\mathrm{mech}})$ encodes candidate unit $s$ with task
$x_i$ as context and an instruction to retrieve conventional mechanisms
used in $s$. By contrast, $\Phi(p)$ encodes reference mechanism $p$
with the same task context but without the instruction, since $p$ is
the retrieval target. The mechanism-retrieval instruction $\pi_{\mathrm{mech}}$ is
shown in Figure~\ref{fig:prompt_mechanism_retrieval} in Appendix~\ref{app:metric}. To remove semantic content shared with the task, we project both mechanism
representations away from the task direction:
\begin{equation}
\widetilde{\mathbf u}_s
=
\operatorname{norm}\!\left(
\mathbf u_s-\langle\mathbf u_s,\mathbf h_i\rangle\mathbf h_i
\right),
\qquad
\widetilde{\mathbf v}_p
=
\operatorname{norm}\!\left(
\mathbf v_p-\langle\mathbf v_p,\mathbf h_i\rangle\mathbf h_i
\right).\label{eq:metric_residualization}
\end{equation}
Each unit's distance from conventional mechanisms and relevance to the
task are then
\begin{equation}
\begin{aligned}
\begin{cases}
    d_s
&=
1-\operatorname{clip}\!\left(
\frac{
\max_{p\in\mathcal P(\mathcal R_{x_i})}
\langle\widetilde{\mathbf u}_s,\widetilde{\mathbf v}_p\rangle
-\ell_{\mathrm{conv}}
}{
\nu_{\mathrm{conv}}-\ell_{\mathrm{conv}}
},\,0,1\right),\\
\rho_s
&=
\operatorname{clip}\!\left(
\frac{
\cos\!\left(\Phi(s;\pi_{\mathrm{rel}}),\Phi(x_i)\right)
-\ell_{\mathrm{rel}}
}{
\nu_{\mathrm{rel}}-\ell_{\mathrm{rel}}
},\,0,1\right),
\end{cases}
\end{aligned}
\end{equation}
where $\ell_{\mathrm{conv}}$ and $\nu_{\mathrm{conv}}$ are the lower and
upper calibration bounds for similarity to conventional mechanisms.
Likewise, $\ell_{\mathrm{rel}}$ and $\nu_{\mathrm{rel}}$ bound the task-relevance similarity. We set
$(\ell_{\mathrm{conv}},\nu_{\mathrm{conv}})=(-0.2,0.6)$ and
$(\ell_{\mathrm{rel}},\nu_{\mathrm{rel}})=(0.35,0.90)$.
The task-relevance retrieval instruction $\pi_{\mathrm{rel}}$ is given
in Figure~\ref{fig:prompt_relevance_retrieval} in Appendix~\ref{app:metric}. With $K_i=\min(2,|\mathcal S_i|)$, the novelty score is
\begin{equation}
E_{i,N}^{\mathrm{metric}}
=
\frac{10}{K_i}
\sum_{s\in\operatorname{TopK}_{K_i}
(\mathcal S_i;\,d_s\rho_s^2)}
d_s\rho_s^2.
\label{eq:novel_rou}
\end{equation}
When $K_i=0$, $E_{i,N}^{\mathrm{metric}}=0$. The resulting relevance factor $\rho_s^2$ suppresses off-task segments,
while a top-two average, when possible, limits spurious novelty from
imperfect mechanism matching.

\paragraph{Model-Based Methods}
For dimension $k\in\{Q,N\}$ and mode
$m\in\{\mathrm{domain},\mathrm{instance}\}$, each evaluator receives
\begin{equation}
\xi_{i,k}^{(m)}
=
\left(
\tau_i,y_i,\mathcal A_{i,k},\Pi_{i,k}^{(m)}
\right),
\end{equation}
where $\mathcal A_{i,Q}$ provides verifier evidence, whereas
$\mathcal A_{i,N}$ provides conventional-solution references. $\Pi_{i,k}^{(m)}$ is the \emph{domain-level} criteria or \emph{instance-level} rubrics for dimension $k$ under scoring mode $m$.

\paragraph{\textit{Strong Judge.}}
The frontier evaluator $g_{\mathrm{s}}$ predicts criterion-level scores
with supporting evidence:
\begin{equation}
\mathbf e_{i,k}^{(m)}
=
g_{\mathrm{s}}\!\left(\xi_{i,k}^{(m)}\right),
\qquad
E_{i,k}^{(m)}
=
\operatorname{Agg}_{m}\!\left(\mathbf e_{i,k}^{(m)}\right),
\end{equation}
where $\operatorname{Agg}_{m}(\cdot)$ denotes the domain-level mean or
instance-level normalized sum in Eq.~(\ref{eq:scoring_mode}).
For verifiable tasks, quality follows Eq.~(\ref{eq:verifier_quality}).

\paragraph{\textit{Discriminative Judge.}}
\emph{Discriminative Judge} $g_{\mathrm{d}}$ is a reward model that
produces an uncalibrated scalar logit rather than criterion-level scores:
\begin{equation}
\widetilde e_{i,k}^{(m)}
=
g_{\mathrm d}\!\left(\xi_{i,k}^{(m)}\right),
\qquad
r_{i,k}^{(m)}
=
\mathcal M_{i,k}^{(m)}
\!\left(\widetilde e_{i,k}^{(m)}\right),
\qquad
E_{i,k}^{(m)}=10r_{i,k}^{(m)},
\end{equation}
where $\mathcal M_{i,k}^{(m)}$ compares the rewards of the base and
fine-tuned responses to the same task and assigns each a normalized rank (\textit{e.g.}, the lower and higher logits
receive ranks of $0.25$ and $0.75$, respectively, and ties receive $0.5$). The resulting scores are relative and are not adjusted by verification.

\paragraph{\textit{Review Committee.}}
The committee comprises three heterogeneous reviewers specializing in
quality, novelty, and cross-checking, an area chair $g_{\mathrm{ac}}$,
and \emph{Strong Judge} $g_{\mathrm{s}}$ as program chair. Each reviewer initially scores both dimensions in a review, with
particular emphasis on their assigned specialty. Let
$\xi_i^{(m)}=(\xi_{i,Q}^{(m)},\xi_{i,N}^{(m)})$. The area chair identifies
disagreements and requests targeted reconsideration:
\begin{equation}
\begin{aligned}
\begin{cases}
a_r^{(0)} &= g_r\!\left(\xi_i^{(m)}\right),\\
b^{(t)} &= g_{\mathrm{ac}}\!\left(
\xi_i^{(m)},\{a_r^{(t-1)}\}_{r=1}^{3}\right),\\
a_r^{(t)} &= g_r\!\left(\xi_i^{(m)},b^{(t)}\right),
\qquad t=1,\ldots,T_i^{\mathrm{com}},
\end{cases}
\end{aligned}
\end{equation}
where $T_i^{\mathrm{com}}\leq T_{\max}^{\mathrm{com}}$ is the number of deliberation rounds for task $\tau_i$. Deliberation ends when the area chair identifies consensus or after
$T_{\max}^{\mathrm{com}}$ rounds. The program chair produces the final scores:
\begin{equation}
\left(
\mathbf e_{i,Q}^{(m)},\mathbf e_{i,N}^{(m)}
\right)
=
g_{\mathrm{s}}\!\left(\xi_i^{(m)},\mu_i^{(m)}\right),
\qquad
E_{i,k}^{(m)}
=
\operatorname{Agg}_{m}\!\left(\mathbf e_{i,k}^{(m)}\right),
\end{equation}
where $\mu_i^{(m)}$ is the area chair's summary of the reviewers'
assessments and deliberation.

\paragraph{\textit{Tool-Grounded Judge.}}
A retriever uses task- and response-based queries to identify conventional
approaches and documented precedents. When the retriever identifies a matching precedent with confidence at
least $0.5$, let $\mathcal E_i^{\mathrm{ret}}$ denote the retrieved
approaches and their source evidence. The strong judge scores the two dimensions separately:
\begin{equation}
\mathbf e_{i,Q}^{(m)}
=
g_{\mathrm{s}}\!\left(\xi_{i,Q}^{(m)}\right),
\qquad
\mathbf e_{i,N}^{(m)}
=
g_{\mathrm{s}}\!\left(
\xi_{i,N}^{(m)},\mathcal E_i^{\mathrm{ret}}
\right),\qquad
E_{i,k}^{(m)}
=
\operatorname{Agg}_{m}\!\left(\mathbf e_{i,k}^{(m)}\right).
\end{equation}
Otherwise, novelty is assessed without retrieved evidence or
conventional-solution references.

\paragraph{\textit{Adversarial Tournament.}}
A challenger $g_{\mathrm c}$ identifies a substantive weakness in the
evaluated response $y_i$ and attempts to propose a stronger response $\widetilde y_i$:
\begin{equation}
(u_i,\widetilde y_i)=g_{\mathrm c}(\tau_i,y_i),
\end{equation}
where $u_i$ records the identified weakness for manual review. An arbiter $g_{\mathrm a}$ scores the anonymized response pair, assessing quality and
novelty separately:
\begin{equation}
(\mathbf e_{i,k}^{(m)},\widetilde{\mathbf e}_{i,k}^{(m)})
=
g_{\mathrm a}\!\left(
\tau_i,\{y_i,\widetilde y_i\},\Pi_{i,k}^{(m)}
\right),
\qquad
E_{i,k}^{(m)}
=
\begin{cases}
0, & k=Q \text{ and } v_i=0,\\
\widehat{\operatorname{Agg}}_{m}\!\left(\mathbf e_{i,k}^{(m)}\right),
& \text{otherwise},
\end{cases}
\end{equation}
where $\widehat{\operatorname{Agg}}_{m}(\cdot)$ returns the
domain-level score or the normalized instance-level rubric sum,
without verifier weighting.

The prompts for the model-based evaluation methods under both scoring modes,
together with illustrative case studies, are provided in
Appendix~\ref{app:evaluation_prompts}.

\section{Empirical Studies}
\label{sec:experiment}
\subsection{Training Settings}

\paragraph{Models}
We evaluate two model families across multiple scales: Qwen3.5-4B, Qwen3.5-9B, and Qwen3.8-27B~\citep{qwen35,qwen38}, as well as Gemma-4-E4B, Gemma-4-12B, and Gemma-4-31B~\citep{gemmateam2026gemma4}.
\paragraph{Training}
We conduct single-domain SFT on six domain-specific datasets and seven-domain SFT on their mixed training data. The former measures the contribution of domain-specific data, whereas the latter evaluates joint training and cross-domain transfer. All experiments use a unified training framework~\citep{zheng2024llamafactory}, with detailed configurations provided in Appendix~\ref{app:training_details}. Appendix~\ref{app:realworld_data_effectiveness} also reports additional experiments validating the effectiveness of the real-world applications data.
\subsection{Evaluation Benchmarks}

\paragraph{In-domain Evaluation}
We evaluate mathematics, code, commonsense, physics, science, and writing using CreativeMath~\citep{ye2025assessing}, CreativeBench~\citep{wang2026creativebench}, CresOWLve~\citep{ismayilzada2026cresowlve}, CreativityBench~\citep{qian2026creativitybench}, LiveIdeaBench~\citep{ruan2026evaluating}, and CreataSet~\citep{cao2026evaluating}, respectively. Comparisons against the corresponding base models quantify the effects of single-domain and seven-domain SFT.
\paragraph{Cross-domain Evaluation}
We evaluate base and seven-domain SFT models on the \textsc{CreativitySuite} test set using six evaluation methods. Five model-based methods operate at both the domain and instance levels, while \emph{Deterministic Metric} is mode-independent. Each evaluator selects its preferred SFT checkpoint to mitigate
bias from reliance on a single evaluation method.
\paragraph{Agentic Generalization}
We further evaluate base and seven-domain SFT models on seven benchmarks from Deep-Research-Benchmarks~\citep{apodex2026}, sampling up to 100 questions per benchmark, to assess transfer to complex agentic research tasks.

Details of these three evaluation settings are provided in Appendix~\ref{app:evaluation_setting_details}.

\begin{table*}[t]
\centering
\scriptsize
\setlength{\tabcolsep}{2.8pt}
\renewcommand{\arraystretch}{1.12}
\caption{
Results on six domain-specific creativity benchmarks. SFT denotes single-domain SFT, while SFT$^\star$ denotes SFT on all seven domains. \textbf{\textit{Avg.}} is the macro-average over the six benchmarks after mapping all
metrics to $[0,100]$ and averaging metrics within each benchmark.
\textbf{Best results} within each model scale are shown in bold. Results for the Gemma models are provided in Appendix~\ref{app:gemma_domain_results}.
}
\label{tab:domain_specific_results}

\resizebox{\textwidth}{!}{
\begin{tabular}{l|c| cc| cc| c| cc| c| c |c}
\toprule[1.5pt]

\multirow{2}{*}{\textbf{Model}}
&
\multirow{2}{*}{\textbf{Setting}}
&
\multicolumn{2}{c|}{\textbf{CreativeMath}}
&
\multicolumn{2}{c|}{\textbf{CreativeBench}}
&
\multicolumn{1}{c|}{\textbf{CresOWLve}}
&
\multicolumn{2}{c|}{\textbf{CreativityBench}}
&
\multicolumn{1}{c|}{\textbf{LiveIdeaBench}}
&
\multicolumn{1}{c|}{\textbf{CreataSet}}
&
\multirow{2}{*}{\textbf{\textit{Avg.}}}
\\

\cmidrule(lr){3-4}
\cmidrule(lr){5-6}
\cmidrule(lr){7-7}
\cmidrule(lr){8-9}
\cmidrule(lr){10-10}
\cmidrule(lr){11-11}

&
&
Correctness $\uparrow$
&
Novelty $\uparrow$
&
Pass@1 $\uparrow$
&
Creativity $\uparrow$
&
Accuracy $\uparrow$
&
Entity Correct $\uparrow$
&
Gold Correct $\uparrow$
&
Average $\uparrow$
&
Accuracy $\uparrow$
&
\\
\midrule\midrule

\multirow{3}{*}{Qwen3.5-4B}
&
Base
&
34.38
&
10.11
&
24.85
&
0.1639
&
\textbf{2.97}
&
66.46
&
16.55
&
6.2455
&
73.23
&
37.17
\\

&
SFT
&
\textbf{43.57}
&
\textbf{15.26}
&
\textbf{25.51}
&
\textbf{0.1655}
&
2.64
&
\textbf{78.15}
&
15.37
&
\textbf{6.4981}
&
73.68
&
\textbf{39.75}
\\

&
SFT$^\star$
&
40.26
&
8.27
&
24.49
&
0.1584
&
2.70
&
68.90
&
\textbf{17.12}
&
5.9630
&
\textbf{74.52}
&
37.38
\\
\midrule

\multirow{3}{*}{Qwen3.5-9B}
&
Base
&
36.95
&
15.07
&
28.98
&
0.1891
&
3.88
&
62.11
&
19.22
&
6.3510
&
73.35
&
38.56
\\

&
SFT
&
\textbf{52.02}
&
\textbf{15.99}
&
\textbf{29.82}
&
\textbf{0.1925}
&
\textbf{4.42}
&
\textbf{73.66}
&
\textbf{20.30}
&
\textbf{6.6265}
&
\textbf{73.76}
&
\textbf{41.66}
\\

&
SFT$^\star$
&
40.63
&
11.76
&
28.38
&
0.1808
&
3.77
&
62.92
&
17.09
&
6.4260
&
73.31
&
38.46
\\
\midrule

\multirow{3}{*}{Qwen3.8-27B}
&
Base
&
38.42
&
16.36
&
50.24
&
0.3311
&
6.09
&
48.19
&
19.93
&
\textbf{6.5829}
&
\textbf{72.38}
&
41.24
\\

&
SFT
&
\textbf{41.54}
&
\textbf{19.30}
&
50.54
&
0.3342
&
\textbf{6.15}
&
\textbf{55.15}
&
\textbf{23.54}
&
6.3427
&
72.22
&
\textbf{42.26}
\\

&
SFT$^\star$
&
39.52
&
13.60
&
\textbf{50.66}
&
\textbf{0.3363}
&
\textbf{6.15}
&
50.05
&
20.57
&
6.4334
&
71.45
&
40.99
\\

\bottomrule[1.5pt]
\end{tabular}
}
\end{table*}

\subsection{Main Results}

\subsubsection{In-Domain Creativity Evaluation}
Table~\ref{tab:domain_specific_results} compares the base, single-domain SFT, and seven-domain SFT (SFT$^\star$) models under the original evaluation protocols of six domain-specific benchmarks. The key findings are as follows:
\begin{itemize}[leftmargin=*]
\item \textbf{In-domain supervision strengthens overall creative abilities across all three models.} Mathematical reasoning and physical problem solving show prominent improvements. In contrast, gains in scientific ideation and creative writing are less consistent, suggesting that open-ended generation is harder to improve reliably through domain supervision.
\item \textbf{Seven-domain SFT exhibits a clear quality--novelty trade-off.} On math tasks, correctness generally improves while novelty declines, indicating that joint training makes models more reliable but biases them toward conventional solutions. Gains in other domains also vary across model scales and evaluation dimensions, with no consistent cross-domain improvement.
\item \textbf{Single-domain SFT generally outperforms seven-domain SFT.} Highly relevant domain supervision translates more readily into stable gains. Full-domain training has yet to achieve broadly positive transfer, with cross-domain interference remaining a key challenge for stable creativity
transfer.
\end{itemize}

\begin{table*}[t]
\centering
\scriptsize
\setlength{\tabcolsep}{3.2pt}
\renewcommand{\arraystretch}{1.2}
\caption{
Cross-domain creativity evaluation on \textsc{CreativitySuite}.
Each entry reports the SFT$^\star$ creativity score, with the corresponding
base-model score shown as a subscript. Within each entry, the \textbf{better score} is shown in bold and the \textcolor{gray}{worse score} in gray. \textbf{\textit{Avg.}} is the macro-average over the seven domains. Because \emph{Discriminative Judge} combines paired quality and novelty ranks with creative space using a weighted geometric mean, its scores are not directly comparable in scale with those of other evaluators. Detailed results are reported in Appendix~\ref{app:cross_domain_evaluation}.
}
\label{tab:cross_domain_results}
\resizebox{\textwidth}{!}{%
\begin{tabular}{@{}llcccccccc@{}}
\toprule[1.5pt]
\textbf{Evaluator} & \textbf{Model} & \textbf{Math} & \textbf{Code} &
\textbf{Common.} & \textbf{Physical} & \textbf{Science} &
\textbf{Writing} & \textbf{RealWorld} & \textbf{\textit{Avg.}} \\
\midrule\midrule

\multirow{3}{*}{Deterministic Metric}
& 4B  & \cdgain{1.50}{1.65} & \cdgain{7.49}{7.92} & \cdsame{0.09}{0.09} & \cdgain{11.93}{11.97} & \cdgain{7.96}{8.67} & \cdgain{9.33}{9.73} & \cdgain{22.69}{23.35} & \cdgain{8.71}{9.05} \\
& 9B  & \cdgain{1.48}{1.97} & \cdgain{9.09}{9.58} & \cdloss{0.15}{0.12} & \cdgain{10.48}{10.96} & \cdgain{7.56}{8.00} & \cdgain{9.62}{9.71} & \cdgain{22.74}{23.66} & \cdgain{8.73}{9.14}\\
& 27B & \cdgain{2.44}{2.81} & \cdloss{15.32}{15.16} & \cdsame{0.09}{0.09} & \cdgain{7.49}{7.63} & \cdloss{7.49}{7.17} & \cdgain{10.42}{10.48} & \cdgain{23.71}{23.90} & \cdgain{9.57}{9.61} \\
\midrule

\rowcolor{black!10}
\multicolumn{10}{@{}l}{\textit{Domain-level evaluation}} \\
\midrule

\multirow{3}{*}{Strong Judge}
& 4B  & \cdgain{0.87}{0.98} & \cdloss{8.52}{7.76} & \cdloss{0.99}{0.90} & \cdloss{29.44}{10.36} & \cdgain{36.81}{41.25} & \cdloss{47.63}{47.39} & \cdloss{58.31}{58.15} & \cdloss{26.08}{23.83} \\
& 9B  & \cdgain{0.99}{1.19} & \cdloss{9.88}{8.89} & \cdloss{1.67}{1.61} & \cdloss{27.56}{10.81} & \cdgain{37.90}{44.82} & \cdloss{50.99}{49.50} & \cdloss{60.85}{60.80} & \cdloss{27.12}{25.37} \\
& 27B & \cdgain{1.12}{1.23} & \cdloss{18.46}{15.90} & \cdgain{2.59}{3.06} & \cdgain{21.94}{24.51} & \cdgain{41.90}{48.33} & \cdloss{52.93}{52.84} & \cdloss{62.66}{60.89} & \cdgain{28.80}{29.54} \\
\addlinespace[1.5pt]

\multirow{3}{*}{Discriminative Judge}
& 4B  & \cdgain{48.39}{48.85} & \cdloss{50.59}{45.61} & \cdloss{48.88}{48.26} & \cdgain{45.09}{49.87} & \cdloss{52.38}{49.55} & \cdloss{54.55}{48.75} & \cdloss{53.36}{51.20} & \cdloss{50.46}{48.87} \\
& 9B  & \cdgain{48.14}{49.11} & \cdloss{47.98}{47.86} & \cdloss{49.39}{47.06} & \cdgain{44.60}{50.29} & \cdgain{49.50}{52.26} & \cdloss{54.29}{48.86} & \cdgain{47.66}{56.94} & \cdgain{48.79}{50.34} \\
& 27B & \cdgain{47.81}{49.21} & \cdloss{48.24}{48.16} & \cdgain{47.09}{49.23} & \cdgain{45.59}{49.51} & \cdloss{52.01}{50.05} & \cdloss{53.04}{49.96} & \cdgain{43.17}{61.79} & \cdgain{48.14}{51.13} \\
\addlinespace[1.5pt]

\multirow{3}{*}{Review Committee}
& 4B  & \cdgain{3.04}{3.23} & \cdloss{12.47}{10.40} & \cdgain{0.57}{0.60} & \cdloss{32.94}{11.34} & \cdloss{54.47}{54.10} & \cdloss{54.71}{54.57} & \cdgain{71.53}{71.54} & \cdloss{32.82}{29.40} \\
& 9B  & \cdgain{2.77}{3.62} & \cdloss{14.61}{13.16} & \cdsame{1.04}{1.04} & \cdgain{31.39}{32.26} & \cdgain{56.00}{57.61} & \cdloss{57.92}{57.70} & \cdgain{73.44}{73.64} & \cdgain{33.88}{34.15} \\
& 27B & \cdgain{3.39}{3.96} & \cdloss{25.29}{21.39} & \cdgain{1.65}{1.68} & \cdloss{25.63}{15.30} & \cdloss{59.77}{58.65} & \cdloss{59.94}{59.60} & \cdgain{74.69}{74.74} & \cdloss{35.77}{33.62} \\
\addlinespace[1.5pt]

\multirow{3}{*}{Tool-Grounded Judge}
& 4B  & \cdgain{3.36}{3.67} & \cdloss{7.67}{7.10} & \cdgain{0.48}{0.77} & \cdloss{32.34}{10.86} & \cdloss{47.29}{47.08} & \cdloss{46.69}{46.25} & \cdgain{63.48}{63.49} & \cdloss{28.76}{25.60} \\
& 9B  & \cdgain{3.28}{3.60} & \cdgain{8.95}{9.24} & \cdgain{0.77}{0.85} & \cdloss{30.64}{10.85} & \cdgain{48.50}{49.96} & \cdloss{50.24}{49.72} & \cdgain{65.95}{66.20} & \cdloss{29.76}{27.21} \\
& 27B & \cdgain{3.75}{3.93} & \cdloss{16.17}{15.87} & \cdgain{1.42}{1.59} & \cdloss{24.67}{14.38} & \cdgain{54.00}{55.29} & \cdloss{51.27}{50.69} & \cdloss{67.95}{67.79} & \cdloss{31.32}{29.93} \\
\addlinespace[1.5pt]

\multirow{3}{*}{Adversarial Tournament}
& 4B  & \cdgain{4.61}{5.76} & \cdgain{13.40}{13.70} & \cdgain{0.74}{0.91} & \cdgain{26.78}{27.55} & \cdloss{36.61}{34.98} & \cdloss{43.18}{42.89} & \cdloss{64.40}{63.82} & \cdloss{27.10}{27.09} \\
& 9B  & \cdgain{4.37}{5.14} & \cdgain{15.93}{16.04} & \cdgain{1.24}{1.31} & \cdloss{27.10}{27.00} & \cdgain{37.44}{37.69} & \cdloss{46.29}{44.55} & \cdloss{66.48}{66.39} & \cdloss{28.41}{28.30} \\
& 27B & \cdgain{5.34}{5.59} & \cdloss{27.87}{27.84} & \cdgain{1.83}{3.62} & \cdgain{24.09}{24.52} & \cdgain{41.65}{41.86} & \cdloss{47.38}{47.01} & \cdloss{67.76}{67.30} & \cdgain{30.84}{31.10} \\

\midrule
\rowcolor{black!10}
\multicolumn{10}{@{}l}{\textit{Instance-level evaluation}} \\
\midrule

\multirow{3}{*}{Strong Judge}
& 4B  & \cdgain{2.52}{2.76} & \cdloss{12.88}{12.54} & \cdloss{1.16}{1.09} & \cdloss{31.13}{11.23} & \cdloss{43.90}{41.19} & \cdloss{54.58}{53.93} & \cdgain{68.62}{68.96} & \cdloss{30.68}{27.39} \\
& 9B  & \cdgain{2.49}{3.12} & \cdloss{15.76}{14.19} & \cdloss{1.88}{1.82} & \cdloss{31.42}{12.15} & \cdloss{44.82}{44.77} & \cdloss{59.14}{56.60} & \cdgain{72.27}{72.88} & \cdloss{32.54}{29.36} \\
& 27B & \cdgain{3.14}{3.45} & \cdloss{26.78}{24.98} & \cdgain{2.92}{3.51} & \cdloss{28.24}{27.37} & \cdgain{49.25}{49.75} & \cdloss{61.75}{61.54} & \cdloss{76.25}{75.17} & \cdloss{35.48}{35.11} \\
\addlinespace[1.5pt]

\multirow{3}{*}{Discriminative Judge}
& 4B  & \cdloss{48.59}{48.45} & \cdloss{50.28}{45.63} & \cdloss{48.54}{48.29} & \cdloss{47.05}{47.02} & \cdloss{51.98}{49.85} & \cdloss{54.54}{48.64} & \cdloss{56.34}{48.47} & \cdloss{51.05}{48.05} \\
& 9B  & \cdgain{47.97}{49.02} & \cdloss{48.45}{47.32} & \cdloss{48.74}{47.23} & \cdgain{47.01}{47.18} & \cdgain{49.46}{52.31} & \cdloss{54.29}{48.68} & \cdgain{50.96}{53.79} & \cdloss{49.55}{49.36} \\
& 27B & \cdgain{47.74}{49.17} & \cdgain{47.95}{48.33} & \cdgain{47.64}{47.87} & \cdgain{46.15}{48.29} & \cdloss{51.47}{50.31} & \cdloss{52.85}{50.05} & \cdgain{44.18}{60.81} & \cdgain{48.28}{50.69} \\
\addlinespace[1.5pt]

\multirow{3}{*}{Review Committee}
& 4B  & \cdgain{3.46}{3.57} & \cdloss{14.72}{13.14} & \cdgain{0.05}{0.11} & \cdloss{32.75}{12.37} & \cdloss{57.07}{53.12} & \cdloss{56.23}{55.94} & \cdloss{76.21}{75.99} & \cdloss{34.35}{30.61} \\
& 9B  & \cdgain{3.17}{3.82} & \cdloss{17.82}{16.54} & \cdloss{0.27}{0.25} & \cdgain{32.06}{33.04} & \cdloss{58.16}{57.64} & \cdloss{60.43}{59.88} & \cdloss{78.57}{78.41} & \cdloss{35.78}{35.65} \\
& 27B & \cdgain{3.82}{4.16} & \cdloss{30.12}{26.97} & \cdloss{0.46}{0.41} & \cdloss{29.14}{18.15} & \cdloss{62.05}{59.72} & \cdloss{62.87}{62.13} & \cdloss{80.12}{80.00} & \cdloss{38.37}{35.93} \\
\addlinespace[1.5pt]

\multirow{3}{*}{Tool-Grounded Judge}
& 4B  & \cdgain{4.14}{4.60} & \cdsame{10.70}{10.70} & \cdgain{0.33}{0.57} & \cdloss{32.72}{11.72} & \cdloss{45.39}{43.72} & \cdloss{47.04}{46.44} & \cdloss{67.72}{67.38} & \cdloss{29.72}{26.45} \\
& 9B  & \cdgain{4.04}{4.48} & \cdgain{13.24}{13.26} & \cdloss{0.72}{0.70} & \cdloss{32.20}{12.35} & \cdgain{45.19}{46.61} & \cdloss{52.42}{51.72} & \cdgain{71.38}{71.43} & \cdloss{31.31}{28.65} \\
& 27B & \cdgain{4.66}{5.07} & \cdloss{22.00}{21.86} & \cdgain{1.32}{1.41} & \cdloss{28.00}{16.96} & \cdgain{51.67}{53.60} & \cdloss{53.56}{52.89} & \cdloss{74.09}{73.73} & \cdloss{33.61}{32.22} \\
\addlinespace[1.5pt]

\multirow{3}{*}{Adversarial Tournament}
& 4B  & \cdgain{4.44}{4.96} & \cdgain{13.82}{14.25} & \cdgain{0.14}{0.21} & \cdgain{28.12}{28.73} & \cdloss{38.48}{35.21} & \cdloss{44.91}{44.64} & \cdloss{67.98}{67.72} & \cdloss{28.27}{27.96} \\
& 9B  & \cdgain{4.25}{4.97} & \cdloss{16.59}{15.66} & \cdsame{0.26}{0.26} & \cdloss{28.98}{28.81} & \cdloss{39.20}{38.71} & \cdloss{48.15}{45.79} & \cdgain{71.31}{71.33} & \cdloss{29.82}{29.36} \\
& 27B & \cdgain{5.26}{5.62} & \cdloss{28.07}{27.94} & \cdgain{0.50}{0.72} & \cdgain{26.80}{27.17} & \cdloss{43.68}{42.91} & \cdloss{50.66}{49.82} & \cdloss{73.98}{73.52} & \cdloss{32.71}{32.53} \\

\bottomrule[1.5pt]
\end{tabular}%
}
\end{table*}

\begin{figure}[t]
    \centering
    \includegraphics[width=1.0\linewidth]{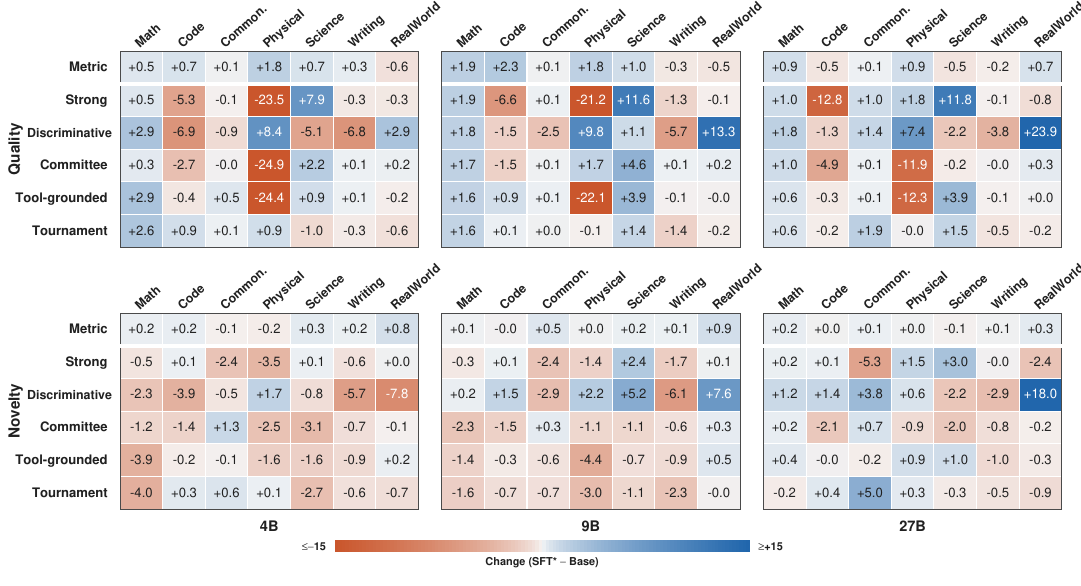}
    \vspace{-1cm}
    \caption{Domain-level changes in quality and novelty after full-domain SFT across seven domains and three model scales. The metric evaluator is independent of domain-level and instance-level scoring modes. Instance-level results are provided in
Appendix~\ref{app:cross_domain_evaluation}.}
    \label{fig:domain}
    \vspace{-0.4cm}
\end{figure}

\subsubsection{Cross-Domain Creativity Evaluation}
Table~\ref{tab:cross_domain_results} compares the overall creativity scores of the base and SFT$^\star$ models across different evaluation methods. Figure~\ref{fig:domain} and Figure~\ref{fig:instance} in Appendix~\ref{app:cross_domain_evaluation} further show domain-level and instance-level changes in quality and novelty, respectively. The main observations are as follows:
\begin{itemize}[leftmargin=*]
\item \textbf{Evaluation conclusions are sensitive to the evaluation method.} The rule-based evaluator (\textit{i.e.}, \emph{Deterministic Metric}) suggests a modest improvement from SFT$^\star$, whereas generative evaluators generally indicate a decline. The discriminative evaluator (\textit{i.e.}, \emph{Discriminative Judge}) becomes more favorable as model scale increases. Taken together, these divergent trends reflect the distinct
characteristics of the six evaluators.
\item \textbf{Instance-level evaluation yields less favorable assessments of SFT.} Under the same evaluator and model scale, instance-level evaluation typically yields more negative changes in overall creativity, indicating that fine-grained criteria better expose capability degradation masked by domain-level aggregation.
\item \textbf{Different domains exhibit relatively consistent but distinct patterns of change.}
Mathematical tasks generally improve in quality but decline in novelty. Writing tasks generally show declines in quality, novelty, and overall creativity, while coding quality changes vary across evaluators, with notable losses under several methods. Results in science, physics, and real-world applications vary across evaluators, with no consistent positive transfer.
\item \textbf{Scale-related changes differ between quality and novelty.} Generative and agent-based evaluators report higher average creativity and quality for larger Qwen base models, while novelty gains vary across domains and mathematical novelty often declines. This divergence shows why scale-related gains should be examined along both dimensions rather than through an aggregate score alone.
\end{itemize}

It's noted that the composite creativity score is not a simple average of quality and novelty, as it also depends on creative space and the weighting of individual instances. Moreover, \textsc{CreativitySuite} comprises refined data from multiple external benchmarks, and evaluator suitability may vary across domains. More detailed results are provided in Appendix~\ref{app:cross_domain_evaluation}.

\subsubsection{Agentic Generalization Evaluation}
Table~\ref{tab:agentic_generalization} shows selective transfer from seven-domain creativity training to agentic research tasks. All three models improve on XBench-DeepResearch~\citep{chen2025xbench}, SUPERChem-Text~\citep{zhao2025superchem}, and FrontierScience-Olympiad~\citep{wang2026frontierscience}, suggesting that creativity training can benefit some open-ended research and scientific problem-solving tasks. Qwen3.5-9B shows the most consistent transfer, generally improving
or maintaining performance. However, the gains are not universal: Qwen3.5-4B declines on BrowseComp~\citep{wei2025browsecomp} and DeepSearchQA~\citep{gupta2026deepsearchqa}, while Qwen3.8-27B degrades on BrowseComp and WideSearch~\citep{wong2026widesearch} Structured F1. Thus, creativity training more consistently benefits research and science tasks, but does not reliably improve retrieval or structured information aggregation.

\begin{table*}[t]
\centering
\scriptsize
\setlength{\tabcolsep}{3.2pt}
\renewcommand{\arraystretch}{1.2}
\caption{
Results on Deep-Research-Benchmarks across different Qwen models. Accuracy (Acc.), Exact Match (EM), F1, Structured F1 (S-F1), and
Table Completion (TC) are reported as percentages; RS denotes Rubric Score and retains its original scale.
All benchmarks contain 100 evaluated instances except
FrontierScience-Research, which contains 60.
For WideSearch, S-F1 is macro-averaged over all instances, while TC
denotes the percentage of responses from which the frozen scorer
extracts a valid table.
\textbf{Best results} within each model scale are shown in bold. 
}
\label{tab:agentic_generalization}
\resizebox{\textwidth}{!}{
\begin{tabular}{l|l|c|cc|c|cc|c|ccc|c}
\toprule[1.5pt]

\multirow{2}{*}{\textbf{Model}}
&
\multirow{2}{*}{\textbf{Setting}}
&
\textbf{\shortstack{Browse\\Comp}}
&
\multicolumn{2}{c|}{\textbf{\shortstack{DeepSearch\\QA}}}
&
\textbf{\shortstack{XBench-\\DeepResearch}}
&
\multicolumn{2}{c|}{
  \textbf{\shortstack{FrontierScience-\\Research}}
}
&
\textbf{\shortstack{SUPERChem-\\Text}}
&
\multicolumn{3}{c|}{\textbf{WideSearch}}
&
\textbf{\shortstack{FrontierScience-\\Olympiad}}
\\
\cmidrule(lr){3-3}
\cmidrule(lr){4-5}
\cmidrule(lr){6-6}
\cmidrule(lr){7-8}
\cmidrule(lr){9-9}
\cmidrule(lr){10-12}
\cmidrule(lr){13-13}

&
&
Acc. $\uparrow$
&
EM $\uparrow$
&
F1 $\uparrow$
&
Acc. $\uparrow$
&
Acc. $\uparrow$
&
RS $\uparrow$
&
Acc. $\uparrow$
&
EM $\uparrow$
&
S-F1 $\uparrow$
&
TC $\uparrow$
&
Acc. $\uparrow$
\\

\midrule\midrule

\multirow{2}{*}{Qwen3.5-4B}
& Base
& \textbf{31.00}
& \textbf{47.00}
& \textbf{62.80}
& 31.00
& 3.33
& 2.614
& 10.00
& 1.00
& \textbf{57.03}
& \textbf{99.00}
& 34.00
\\

& SFT$^\star$
& 29.00
& 43.00
& 59.75
& \textbf{36.00}
& \textbf{10.00}
& \textbf{2.808}
& \textbf{16.00}
& \textbf{2.00}
& 39.16
& 71.00
& \textbf{38.00}
\\

\midrule

\multirow{2}{*}{Qwen3.5-9B}
& Base
& 33.00
& 48.00
& 66.11
& 36.00
& \textbf{8.33}
& \textbf{2.980}
& 17.00
& 1.00
& \textbf{59.71}
& \textbf{96.00}
& 39.00
\\

& SFT$^\star$
& \textbf{36.00}
& \textbf{53.00}
& \textbf{68.41}
& \textbf{45.00}
& \textbf{8.33}
& 2.583
& \textbf{21.00}
& \textbf{2.00}
& 49.68
& 78.00
& \textbf{48.00}
\\

\midrule

\multirow{2}{*}{Qwen3.8-27B}
& Base
& \textbf{39.00}
& 66.00
& 84.90
& 48.00
& \textbf{18.33}
& \textbf{2.849}
& 9.00
& 2.00
& \textbf{33.37}
& \textbf{51.00}
& 49.00
\\

& SFT$^\star$
& 33.00
& \textbf{67.00}
& \textbf{85.36}
& \textbf{56.00}
& \textbf{18.33}
& 2.792
& \textbf{14.00}
& \textbf{3.00}
& 31.69
& 47.00
& \textbf{54.00}
\\

\bottomrule[1.5pt]
\end{tabular}
}
\vspace{-0.3cm}
\end{table*}

\subsection{In-depth Analysis}
\label{sec:analysis}

\subsubsection{Effect of Creative Space}
\label{sec:creative_space_analysis}

\begin{wrapfigure}{r}{0.61\textwidth}
    \vspace{-0.5cm}
    \centering
    \includegraphics[width=0.6\textwidth]{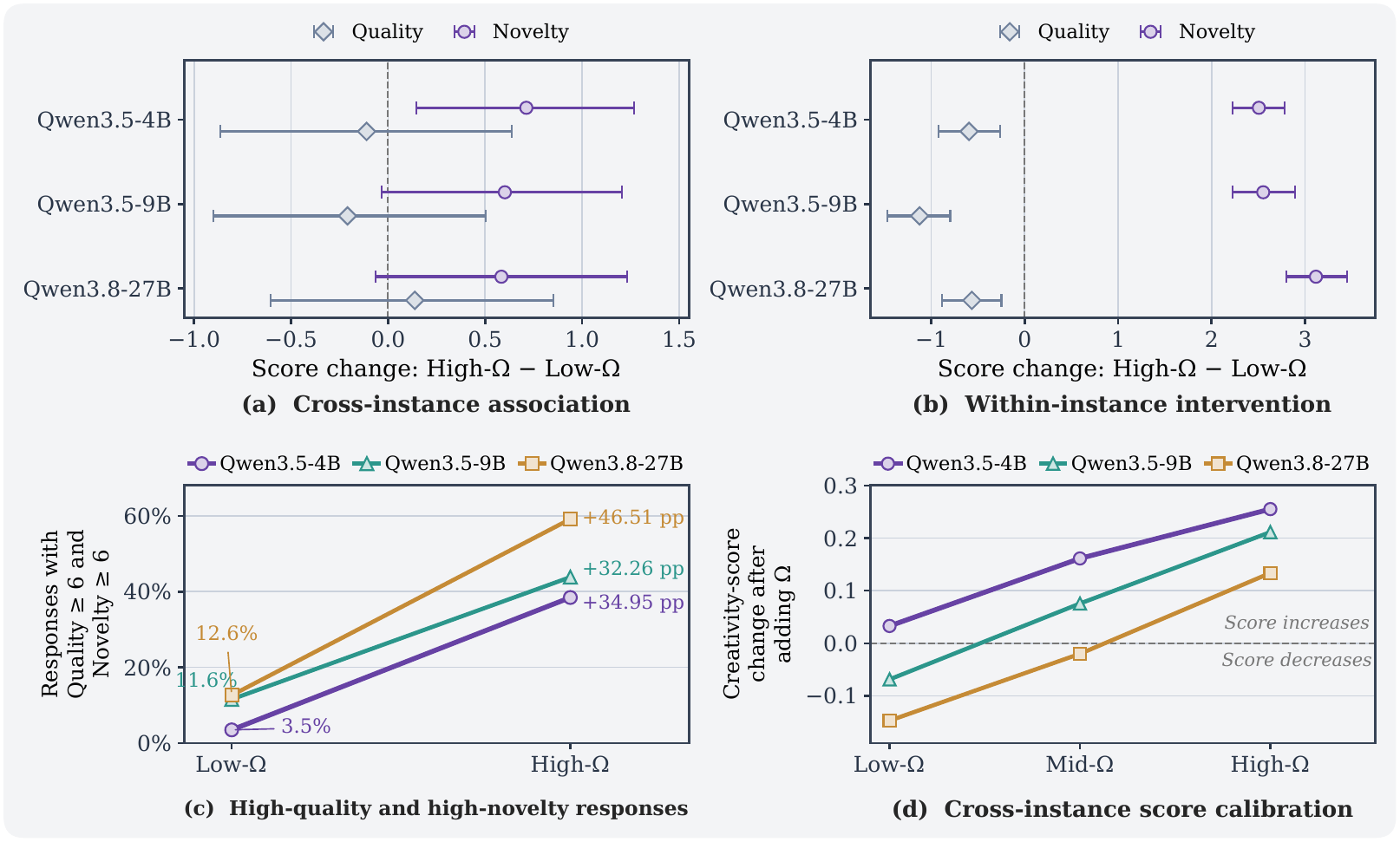}
    \vspace{-0.5cm}
    \caption{Effects of creative space on quality, novelty, high-quality novel responses, and cross-instance score calibration.}
    \label{fig:creative_space_effect}
    \vspace{-0.4cm}
\end{wrapfigure}

We examine the effect of creative space $\Omega$ through cross-instance analysis and within-instance controlled experiments, as shown in
Figure~\ref{fig:creative_space_effect}.

\begin{sloppypar}
Across 420 evaluation instances from seven domains, all three Qwen models obtain higher novelty on High-$\Omega$ than on Low-$\Omega$ instances. Figure~\ref{fig:creative_space_effect}(a) reports the score difference between the two groups, with positive values indicating higher scores on High-$\Omega$ instances. The novelty increase is statistically significant for Qwen3.5-4B, providing preliminary evidence that larger creative spaces permit more novel responses.\end{sloppypar}

We further construct paired Low/High-$\Omega$ versions of the same instances. Both versions preserve the task objective, knowledge requirements, quality criteria, and output format. Low-$\Omega$ requires a specified conventional solution, whereas High-$\Omega$ permits other valid solutions. After consistency checks, 93 task pairs are retained and evaluated using four responses generated with different random seeds from Qwen3.5-4B, Qwen3.5-9B, and Qwen3.8-27B.

Expanding the solution space significantly increases novelty for all three models, while the proportions of responses that are both high-quality and high-novelty increase by 34.95, 32.26, and 46.51 pp, respectively, as shown in Figure~\ref{fig:creative_space_effect}(b,c). The novelty gain persists even when comparing only responses that satisfy the quality threshold under both conditions, whereas average quality decreases slightly. These results indicate that a larger creative space facilitates valid novel solutions, while the lower mean quality scores suggest additional mechanism-selection or execution risk.

As shown in Figure~\ref{fig:creative_space_effect}(d), $\Omega> 0$ preserves the model ranking within an instance while reducing the contribution of Low-$\Omega$ instances and increasing that of High-$\Omega$ instances. Thus, $\Omega$ characterizes the creative opportunity of an instance and calibrates its value in cross-instance evaluation. Appendix~\ref{app:creative_space_analysis} details the sampling and evaluation procedures, controlled-version construction, and cross-instance score calibration.

\subsubsection{Validity of the Deterministic Metric}
\label{sec:metric_validity}
\begin{figure}[h!]
    \vspace{-0.3cm}
    \centering
    \includegraphics[width=1.0\linewidth]{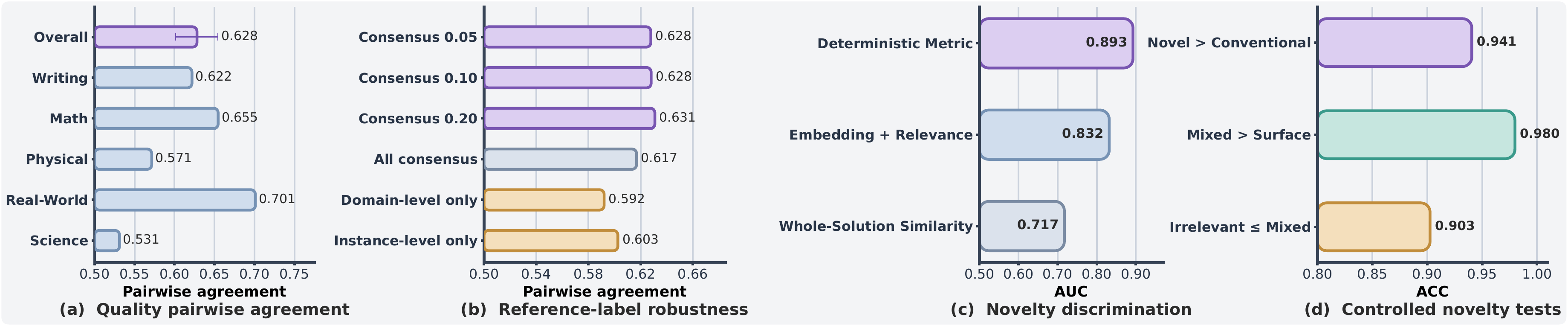}
    \vspace{-0.8cm}
    \caption{
Empirical validity of \emph{Deterministic Metric}.
\textbf{(a)} Pairwise agreement between anchor-based quality scores and reference assessments across domains; the error bar denotes the 95\% confidence interval for the overall result. \textbf{(b)} Robustness of quality ranking to alternative reference-label constructions.
\textbf{(c)} Novelty discrimination against semantic similarity baselines.
\textbf{(d)} Controlled evaluation of mechanism sensitivity, irrelevant-content suppression, and paraphrase stability, with accuracy reported as ACC and paraphrase MAE of $0.0017$.
}
    \label{fig:metric_validity}
    \vspace{-0.2cm}
\end{figure}

We evaluate \emph{Deterministic Metric} on two capabilities: ranking responses by  anchor-based quality and detecting mechanistic novelty. The quality experiment covers 2,500 questions across five domains. For each response, the reference score is the mean of the domain-level and instance-level \textit{Strong Judge} scores, used only when the two differ by at most one point on the $0$--$10$ scale. The novelty experiment uses 3,500 separate questions, each paired with a conventional solution, a surface paraphrase, a novel mechanism, a hybrid mechanism, and an irrelevant negative.

As shown in Figure~\ref{fig:metric_validity}(a), anchor-based quality
scoring agrees with reference judgments on 62.81\% of same-question
pairs, substantially exceeding the random baseline. Every domain
exceeds 50\%, though performance varies across domains. Agreement
remains stable at 62.8\%--63.1\% across consensus thresholds and is
higher with consensus labels than with labels from either scoring
mode alone (Figure~\ref{fig:metric_validity}(b)).

As shown in Figure~\ref{fig:metric_validity}(c), the novelty formula achieves an AUC of 0.893, outperforming both a mechanism-embedding baseline without question-direction residualization and a full-response similarity baseline. It also exceeds 90\% on all three controlled tests (novel-mechanism detection, mechanism-extension detection, and irrelevant-content suppression), and its mean absolute change under semantically equivalent paraphrasing is only 0.0017 (Figure~\ref{fig:metric_validity}(d)).

These results indicate that \emph{Deterministic Metric} agrees
with reference rankings under its anchor-based quality
scoring and identifies substantive mechanistic gains over the
conventional solution families, without requiring online LLM judgment.
Appendix~\ref{app:metric_validity} details the construction of quality
reference scores, the selection of same-question response pairs,
and the controlled novelty comparisons.

\subsubsection{Agreement with Human and Model Experts}
\label{sec:expert_model_agreement}

Creativity judgments depend on domain-specific knowledge and evaluation
criteria across heterogeneous tasks. We measure agreement with human
experts and two frontier expert models on 700 test tasks across seven
domains, using identical responses from base and seven-domain SFT Qwen
models. Spearman correlations are
computed within domains and averaged equally, with 95\% confidence intervals
from 2,000 domain-stratified task-cluster bootstrap resamples.

\begin{figure}[t]
    \vspace{-0.3cm}
    \centering
    \includegraphics[width=\linewidth]{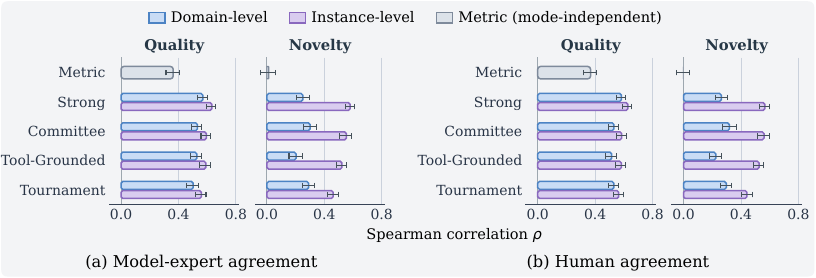}
    \vspace{-0.9cm}
    \caption{\textbf{(a)} Agreement with judgments from Claude Fable 5.1. \textbf{(b)} Agreement with human judgments. Bars show domain-macro Spearman correlations, and whiskers indicate 95\% task-cluster bootstrap confidence intervals. Results for GPT-6 Astra and domain-specific correlations for both expert models are provided in Appendix~\ref{app:expert_agreement}, with additional human results in Appendix~\ref{app:human_agreement}.}
    \label{fig:expert_model_agreement}
    \vspace{-0.5cm}
\end{figure}

\begin{wrapfigure}{r}{0.4\textwidth}
    \vspace{-0.4cm}
    \centering
    \includegraphics[width=\linewidth]{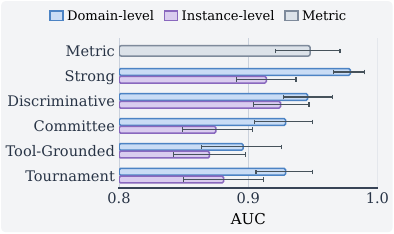}
    \vspace{-0.9cm}
    \caption{Same-task novelty AUC.}
    \label{fig:controlled_novelty_auc}
    \vspace{-0.2cm}
\end{wrapfigure}

Figure~\ref{fig:expert_model_agreement}(a) shows higher instance-level point estimates than domain-level estimates for both dimensions across the generative and agent-based evaluators. \emph{Strong Judge} has the largest instance-level point estimates
against Claude Fable 5.1, with $\rho_Q=0.632$ and $\rho_N=0.580$. Human judgments in Figure~\ref{fig:expert_model_agreement}(b) yield
the same overall pattern: instance-level
\emph{Strong Judge} has the largest quality and novelty point estimates,
with $\rho_Q=0.628$ and $\rho_N=0.566$, although its novelty estimate
is close to that of \emph{Review Committee} ($\rho_N=0.561$).
\emph{Review Committee} and \emph{Tool-Grounded Judge} also show
substantial novelty correlations, whereas \emph{Deterministic Metric}
has negligible aggregate novelty correlation. \emph{Strong Judge} also retains the largest instance-level
point estimates for both dimensions under GPT-6 Astra. Human judgments show higher domain-macro correlations for quality
than novelty with both Claude Fable 5.1 ($\rho_Q=0.804$, $\rho_N=0.685$)
and GPT-6 Astra ($\rho_Q=0.762$, $\rho_N=0.606$). The two expert models have domain-macro correlations of 0.779 for quality and 0.683 for novelty, and using both reduces dependence on either model but does not eliminate bias shared by similar direct-scoring procedures. \emph{Discriminative Judge} is assessed through within-task ordering
of responses from the base and SFT models. Under instance-level scoring, its agreement with Claude Fable 5.1
is 48.2\% for quality and 38.1\% for novelty, while agreement with
human judgments is reported in Appendix~\ref{app:human_agreement}. It is also included in the controlled same-task analysis in
Figure~\ref{fig:controlled_novelty_auc}, where its pairwise utilities
support a valid comparison. \emph{Deterministic Metric} provides a reproducible baseline for
verifiable correctness and reference-grounded quality. Controlled
comparisons support its sensitivity to specific novelty distinctions,
while its human correlations ($\rho_Q=0.368$, $\rho_N=-0.003$) indicate
stronger agreement for quality than novelty. Although semantic-distance measures have been used to assess
divergent thinking~\citep{beaty2021semdis,haase2025s}, our results suggest
that sensitivity to controlled novelty differences does not necessarily
imply agreement with human novelty judgments.

To test whether \emph{Strong Judge}'s higher agreement is associated with its procedural similarity to expert-model scoring, we reevaluate 84 tasks with GPT-6 Astra under two conditions: first analyzing the evidence without assigning a score and then scoring the response based on that analysis to separate evidence assessment from score assignment, and
averaging two direct ratings to provide a stable baseline under a comparable
inference budget. We then examine whether each evaluator's correlation
gap relative to \emph{Strong Judge} changes between the two conditions.
Although \emph{Strong Judge}'s instance-level novelty correlation decreases
from 0.511 to 0.454, all bootstrap intervals for the relative novelty
changes include zero. For quality, only the \emph{Deterministic Metric}
comparison with domain-level \emph{Strong Judge} has an interval above zero.
We therefore find no consistent evidence that repeated-direct scoring
selectively favors \emph{Strong Judge} across evaluators. Appendix~\ref{app:expert_agreement}
details the expert-model agreement results and scoring-procedure
sensitivity analyses.

Because agreement on responses may not reveal sensitivity to controlled changes in solution mechanisms, we conduct a complementary diagnostic on 140 tasks, with 20 per domain. Each task contains five constructed responses: a conventional response from the reference set $\mathcal{R}_{x_i}$, a surface variant that changes only its presentation, a novel response based on a valid alternative specified in the task annotations, a mixed response combining the conventional and alternative approaches, and an irrelevant variant augmented with lexically similar but inapplicable content from another task. Same-task AUC measures whether the novel and mixed responses rank above the remaining variants. Following the same-task AUC definition in Appendix~\ref{app:expert_agreement}, Figure~\ref{fig:controlled_novelty_auc} shows consistently high discrimination across evaluators. \emph{Deterministic Metric} achieves a same-task AUC of approximately 0.95. The model-based evaluators generally achieve higher AUCs under
domain-level scoring, with \emph{Strong Judge} reaching 0.979. These results
indicate sensitivity to controlled changes in solution mechanisms,
although relative performance varies by scoring mode.

\section{Conclusion and Future Work}
\label{sec:conclusion}
We introduce \textsc{CreativitySuite}, a seven-domain framework that separately evaluates response-level quality and novelty while accounting for task-level creative space. Controlled experiments show that this separation improves quality-judgment consistency and agreement with reference labels. Expanding creative space increases the proportion of high-quality, high-novelty responses, while incorporating it into the score adjusts the relative contributions of instances to aggregate creativity. Additionally, our training experiments show localized gains from single-domain SFT but inconsistent transfer from seven-domain SFT, whose measured effects vary across evaluators and may favor quality over novelty. Future work should validate open-ended judgments with domain experts and test training objectives designed to improve both dimensions in interactive settings with verifiable environments.

\section*{Acknowledgments}
This work was supported by Apodex. Yiyun Zhou, Fuchao Yang, Feng Chen, Xin Cheng, Zhiyi Lyu, and Yanchen Deng conducted this research during internships at Apodex. We especially thank Handuo Zhang, Ning Wang, Liangcai Su, Erxue Min, and Xinyu Wang for insightful discussions and resource coordination. Prof. Bo An supervised the overall research during his time at Apodex.

\bibliography{iclr2027_conference}
\bibliographystyle{iclr2027_conference}

\clearpage
\appendix

\section{Appendix}

\etocsetnexttocdepth{subsubsection}
\etocsettocstyle{\subsection*{Contents of Appendix
}}{}
\localtableofcontents

\subsection{Validation of Dimension-Separated Evaluation}
\label{app:dimension_separation}

We provide additional details on the controlled comparison between joint and dimension-separated evaluation. 

\subsubsection{Evaluation Protocols}
Under joint evaluation, a judge assesses both quality and novelty for the same response. Under separate evaluation, the same judge assesses quality and novelty independently. The quality judge receives the quality criteria, supplemented by verification evidence for verifiable tasks, whereas the novelty judge is additionally provided the novelty criteria and the task-specific conventional-solution set $\mathcal R_{x_i}$, without quality scores or rationales.  

To compare the positional robustness of the two evaluation methods, the comparison pairs are constructed from responses generated by the base and seven-domain SFT Qwen3.5 models~\citep{qwen35} at the 4B and 9B scales. For each task, we select two responses with similar quality scores to avoid trivial comparisons and increase sensitivity to stability differences between the methods. Their lengths are also matched to control for verbosity-related confounding. Each method evaluates every pair once in the original order and once with the response positions reversed. The two judgments are then aligned to the original response identities. A pair is mirror-consistent if both orders favor the same response or both produce a tie. We evaluate the two methods through cross-domain mirror consistency and
matched-context agreement with CreativeMath~\citep{ye2025assessing} reference annotations, as detailed
below.

\subsubsection{Cross-Domain Mirror Consistency Evaluation}

Model identities and prior evaluation scores are hidden from the judge. The
joint, quality-only, and novelty-only conditions use the same judge (\textit{e.g.}, DeepSeek-V4.1-Flash~\citep{deepseekai2026deepseekv41flash}) with
thinking disabled. Confidence intervals are estimated from 5,000 paired
bootstrap resamples over response pairs. McNemar's exact test~\citep{mcnemar1947note} compares the
paired consistency outcomes.

\begin{table*}[!h]
\vspace{-0.3cm}
\centering
\footnotesize
\setlength{\tabcolsep}{3.3pt}
\renewcommand{\arraystretch}{1.12}
\caption{
Overall and domain-specific mirror consistency. The overall analysis contains
700 response pairs, with 100 pairs per domain. Joint and Separate are reported
as percentages. Differences and 95\% confidence intervals are reported in
percentage points (pp).
}
\label{tab:dimension_separation_cross_domain}
\resizebox{\textwidth}{!}{
\begin{tabular}{l|cc|c|cc|c}
\toprule[1.3pt]
\multirow{2}{*}{\textbf{Domain}}
& \multicolumn{3}{c|}{\textbf{Quality}}
& \multicolumn{3}{c}{\textbf{Novelty}} \\
\cmidrule(lr){2-4}
\cmidrule(lr){5-7}
& \textbf{Joint}
& \textbf{Separate}
& \textbf{Difference\textcolor{gray}{$_{[95\%\,\mathrm{CI}]}$}}
& \textbf{Joint}
& \textbf{Separate}
& \textbf{Difference\textcolor{gray}{$_{[95\%\,\mathrm{CI}]}$}} \\
\midrule\midrule
Mathematics
& 89\% & 90\% & +1\textcolor{gray}{$_{[-7,\,+9]}$}
& 78\% & 78\% & 0\textcolor{gray}{$_{[-10,\,+10]}$} \\\midrule
Code
& 58\% & 69\% & \textbf{+11\textcolor{gray}{$_{[+1,\,+21]}$}}
& 99\% & 97\% & $-$2\textcolor{gray}{$_{[-6,\,+2]}$} \\\midrule
Commonsense
& 55\% & 47\% & $-$8\textcolor{gray}{$_{[-18,\,+1]}$}
& 68\% & 84\% & \textbf{+16\textcolor{gray}{$_{[+7,\,+26]}$}} \\\midrule
Physical
& 64\% & 70\% & +6\textcolor{gray}{$_{[-4,\,+16]}$}
& 71\% & 88\% & \textbf{+17\textcolor{gray}{$_{[+7,\,+27]}$}} \\\midrule
Science
& 40\% & 46\% & +6\textcolor{gray}{$_{[-3,\,+14]}$}
& 55\% & 38\% & $-$17\textcolor{gray}{$_{[-29,\,-5]}$} \\\midrule
Writing
& 77\% & 85\% & \textbf{+8\textcolor{gray}{$_{[+1,\,+15]}$}}
& 89\% & 96\% & \textbf{+7\textcolor{gray}{$_{[+2,\,+13]}$}} \\\midrule
Real-world
& 45\% & 62\% & \textbf{+17\textcolor{gray}{$_{[+6,\,+28]}$}}
& 63\% & 63\% & 0\textcolor{gray}{$_{[-12,\,+12]}$} \\
\midrule
\textbf{Overall}
& 61.14\% & 67.00\% & \textbf{+5.86\textcolor{gray}{$_{[+2.43,\,+9.29]}$}}
& 74.71\% & 77.71\% & +3.00\textcolor{gray}{$_{[-0.71,\,+6.57]}$} \\
\bottomrule[1.3pt]
\end{tabular}
}
\end{table*}

Table~\ref{tab:dimension_separation_cross_domain} shows that dimension
separation increases quality mirror consistency by 5.86 pp
(McNemar exact $p=0.0015$), demonstrating lower sensitivity to response order. Novelty mirror consistency also increases by 3.00 pp, although this difference
is not statistically reliable ($p=0.1237$).

The results vary across domains. Quality improves most clearly in Code,
Writing, and Real-world, while Commonsense has a negative point estimate.
Novelty improves in Commonsense, Physical, and Writing, remains unchanged in
Mathematics and Real-world, and decreases in Science. Because the
domain-specific intervals are not adjusted for multiple comparisons, they
characterize heterogeneity rather than establish domain-wise superiority.

\subsubsection{Matched-Context Validation on CreativeMath}

The cross-domain experiment evaluates positional robustness, but the two
evaluation methods do not use identical evidence contexts (\textit{e.g.}, joint
evaluation includes $\mathcal R_{x_i}$, whereas quality-only evaluation does not). We therefore conduct a matched-context experiment on CreativeMath, in which both methods receive identical
evaluation inputs and differ only in whether they assess both dimensions or
the target dimension alone. The responses are drawn from seven-domain SFT Qwen models.

We obtain CreativeMath reference annotations using GPT-5.1~\footnote{\url{https://openai.com/index/gpt-5-1}},
Claude Sonnet 5~\footnote{\url{https://www.anthropic.com/news/claude-sonnet-5}}, and Gemini 2.5 Pro~\citep{comanici2025gemini}, following the benchmark's unanimous-correctness and majority-novelty rules.  For each task, we pair responses from Qwen3.5-4B, Qwen3.5-9B, and
Qwen3.8-27B~\citep{qwen38}, each trained with seven-domain SFT. The quality
subset retains pairs with different correctness annotations, yielding 226 pairs
from 95 tasks. The novelty subset retains pairs in which both responses are
correct but have different coarse-grained novelty annotations, yielding
143 pairs from 66 tasks. Within each subset, joint and separate evaluation use the same Qwen3.8-27B
judge, task description, response pair, and reference solutions. Both receive
up to two reference solutions for quality and the solutions originally
provided with the task for novelty. Each pair is evaluated in its
original and reversed orders. For each method, accuracy is computed against the reference annotations
separately in the two response orders. Mean-order accuracy is the average
of these two values. Because multiple pairs may originate from the same mathematical task,
95\% confidence intervals use 10,000 bootstrap resamples clustered by task.

\begin{wraptable}{r}{0.5\columnwidth}
\vspace{-0.78cm}
\centering
\small
\setlength{\tabcolsep}{2.3pt}
\caption{Agreement with CreativeMath reference annotations under matched
evaluation contexts.}
\label{tab:dimension_separation_creativemath}
\begin{tabular}{l|cc|c}
\toprule[1.2pt]
\textbf{Dimension}
& \textbf{Joint}
& \textbf{Separate}
& \textbf{Difference}\textcolor{gray}{$_{[95\%\,\mathrm{CI}]}$} \\
\midrule\midrule
Quality
& 71.02\%
& 73.45\%
& \textbf{+2.43}\textcolor{gray}{$_{[+0.41,\,+4.57]}$} \\\midrule
Novelty
& 36.71\%
& 38.46\%
& +1.75\textcolor{gray}{$_{[-4.04,\,+6.99]}$} \\
\bottomrule[1.2pt]
\end{tabular}
\end{wraptable}

Table~\ref{tab:dimension_separation_creativemath} shows that separate
quality evaluation improves mean-order accuracy by 2.43 pp,
with a confidence interval above zero, while novelty accuracy increases by
1.75 points. The novelty subset
contains only pairs for which both responses are correct yet have different
coarse-grained novelty annotations. Its relatively low accuracy therefore
reflects a deliberately difficult comparison.

\subsection{Creativity Formulation Details}
\label{app:formulation_details}

This section specifies the three creativity dimensions, the construction of
their references, and the properties of the aggregation function.
\subsubsection{Creativity Dimension}
\paragraph{Quality}

For task $\tau_d=(x,\mathcal C_x,\mathcal R_x;\Omega_x)$, each
$c\in\mathcal C_x$ denotes an explicit or implicit requirement governing the
validity and effectiveness of a response. Let
$\sigma_{d,c}(y)\in[0,1]$ measure the extent to which response $y$ satisfies
$c$. Quality is defined as
\begin{equation}
Q_d(y\mid\tau_d)
=
\sum_{c\in\mathcal C_x}
\alpha_{d,c}\sigma_{d,c}(y),
\qquad
\alpha_{d,c}\geq0,
\quad
\sum_{c\in\mathcal C_x}\alpha_{d,c}=1.
\end{equation}
The weights reflect the relative importance of the constraints. Whenever a
task-native verifier is available, its result grounds the corresponding
criterion; otherwise, satisfaction is assessed using the applicable
domain-level criteria or instance-level rubric.

\paragraph{Novelty}

Novelty is defined relative to the conventional solution families
$\mathcal R_x$. Each entry represents a distinct strategy, mechanism, or
structural pattern rather than a surface-level paraphrase. Every evaluated task
contains at least one such family. Let $\mathcal A_d$ denote the novelty dimensions for domain $d$, and let
$S_{d,a}(y,r)\in[0,1]$ measure the similarity between response $y$ and
conventional family $r\in \mathcal R_x$ along dimension $a$. We select up to $K$ of the most similar
families as
\begin{equation}
\mathcal R_{x,d,a}^{(K)}(y)
=
\underset{r\in\mathcal R_x}{\operatorname{TopK}}\,
S_{d,a}(y,r),
\end{equation}
and compute their mean similarity:
\begin{equation}
\overline S_{d,a}^{(K)}(y,\mathcal R_x)
=
\frac{1}{K_x}
\sum_{r\in\mathcal R_{x,d,a}^{(K)}(y)}
S_{d,a}(y,r),
\qquad
K_x=\min\!\left(K,|\mathcal R_x|\right).
\end{equation}
Novelty is then
\begin{equation}
N_d(y\mid\tau_d)
=
\sum_{a\in\mathcal A_d}
\gamma_{d,a}
\left[
1-\overline S_{d,a}^{(K)}(y,\mathcal R_x)
\right],
\qquad
\gamma_{d,a}\geq0,
\quad
\sum_{a\in\mathcal A_d}\gamma_{d,a}=1.
\end{equation}
Using the Top-$K$ mean reduces sensitivity to an anomalous reference or
similarity estimate. The construction of $\mathcal R_x$ is
detailed in Appendix~\ref{app:reference_bank}.

\paragraph{Creative Space}

Creative space is a property of the task rather than a generated response.
Let $\mathcal B_d$ denote the relevant opportunity dimensions in domain $d$,
including alternative valid mechanisms, representations, or objective gains.
For each $b\in\mathcal B_d$,
$\omega_{d,b}(\tau_d)\in[0,1]$ measures the opportunity afforded by the task
along that dimension. We define
\begin{equation}
\Omega_d(\tau_d)
=
\sum_{b\in\mathcal B_d}
\eta_{d,b}\omega_{d,b}(\tau_d),
\qquad
\eta_{d,b}\geq0,
\quad
\sum_{b\in\mathcal B_d}\eta_{d,b}=1.
\end{equation}
The score is determined before response generation and remains fixed across
models, responses, scoring modes, and evaluation methods. Thus,
$\Omega_d(\tau_d)$ measures the opportunity for meaningful creativity rather
than whether a particular response exploits that opportunity. Its
operationalization and validation are provided in
Appendix~\ref{app:creative_space_analysis}.

\subsubsection{Reference Construction}

The conventional solution families $\mathcal R_x$ are derived from source
references, accepted solutions, and task metadata. Entries are normalized,
deduplicated, grouped by substantive mechanism, and fixed prior to evaluation. For deterministic quality estimation on tasks without native verifiers, a
separate quality-anchor bank $\mathcal Q_x$ contains valid and complete
responses. Unlike $\mathcal R_x$, which defines conventionality,
$\mathcal Q_x$ provides positive evidence of requirement satisfaction. Further details on both $\mathcal R_x$ and $\mathcal Q_x$ are provided in
Appendix~\ref{app:reference_bank}.

\subsubsection{Aggregation Properties}

In the experiments, the domain-specific aggregation function is instantiated
as a weighted geometric mean:
\begin{equation}
C_d(y\mid\tau_d)
=
Q_d(y\mid\tau_d)^{w_{d,Q}}
N_d(y\mid\tau_d)^{w_{d,N}}
\Omega_d(\tau_d)^{w_{d,\Omega}},
\end{equation}
where
\begin{equation}
w_{d,Q},w_{d,N},w_{d,\Omega}>0,
\qquad
w_{d,Q}+w_{d,N}+w_{d,\Omega}=1.
\end{equation}
The function is non-decreasing in every dimension and satisfies
\begin{equation}
C_d(y\mid\tau_d)=0
\quad\text{if}\quad
Q_d(y\mid\tau_d)=0,\;
N_d(y\mid\tau_d)=0,\;\text{or}\;
\Omega_d(\tau_d)=0.
\end{equation}
The geometric mean therefore prevents a high value on one dimension from fully
compensating for the absence of another. Because creative space is fixed within an instance, it does not alter within-instance model rankings but rather calibrates the relative value of instances in cross-instance aggregation.
Scores reported on the $[0,10]$ scale are obtained by multiplying the
normalized scores by $10$. 

\subsection{Details of Task Selection}
\label{app:task_selection}

\paragraph{Selection Principles}

We select tasks that admit multiple substantively different yet valid
responses, provide sufficient constraints or evidence for assessing quality,
and support comparison with conventional solutions for assessing novelty. Judge-free evaluation uses answer matching, program execution, deterministic
constraint checks, or structured affordance matching. Open-ended tasks rely
on task-specific rubrics and supporting evidence. Hybrid evaluation combines
such checks with reference-grounded judgment. Each task is assigned to one primary domain according to its central creative
operation, even when it involves knowledge from multiple domains. The six domains are adapted from twelve public benchmarks, and real-world application
tasks are constructed separately from grounded application corpora.

Table~\ref{tab:domain_operators} maps the heterogeneous benchmark criteria to
the shared dimensions of quality, novelty, and creative space. These mappings
provide common evaluation semantics rather than imply that every source
benchmark explicitly reports all three dimensions.

\begin{table*}[t]
\vspace{-0.2cm}
\centering
\small
\setlength{\tabcolsep}{4pt}
\caption{
Domain semantics of quality and novelty, with illustrative opportunities for creative space.
Superscripts indicate judge-free ($^{\intercal}$), LLM- or human-judged ($^{\ddagger}$), and
hybrid ($^{\dagger}$) source protocols.
}
\label{tab:domain_operators}

\begin{tabularx}{\textwidth}
{p{0.125\textwidth}|p{0.15\textwidth}|p{0.15\textwidth}|X|p{0.23\textwidth}}
\toprule[1.5pt]
\textbf{Domain}
&
\textbf{Quality}
&
\textbf{Novelty}
&
\textbf{Creative Space}
&
\textbf{Benchmark}
\\
\midrule\midrule

Mathematical Reasoning
&
\dimtag[taggray]{Correctness}
\dimtag[tagblue]{Rigor}
\dimtag[taggreen]{Requirement Coverage}
&
\dimtag[taggray]{Solution Paths}
\dimtag[tagblue]{Key Insights}
&
\dimtag[taggray]{Alternative Representations}
\dimtag[tagblue]{Alternative Proofs}
\dimtag[taggreen]{Insight Gains}
\dimtag[tagyellow]{Generality Gains}
&
CreativeMath$^{\ddagger}$~\citep{ye2025assessing}
\\
\midrule

Code Generation
&
\dimtag[taggray]{Correctness}
\dimtag[tagblue]{Robustness}
\dimtag[taggreen]{Implementation Quality}
&
\dimtag[taggray]{Algorithms and Mechanisms}
\dimtag[tagblue]{Design and Decomposition}
&
\dimtag[taggray]{Alternative Algorithms}
\dimtag[tagblue]{Alternative Designs}
\dimtag[taggreen]{Efficiency Gains}
\dimtag[tagyellow]{Robustness Gains}
&
CreativeBench$^{\intercal}$~\citep{wang2026creativebench};
NeoCoder$^{\intercal}$~\citep{lu2025benchmarking}
\\
\midrule

Commonsense Reasoning
&
\dimtag[taggray]{Semantic Correctness}
\dimtag[tagblue]{Clue Fit}
\dimtag[taggreen]{Explanatory Support}
&
\dimtag[taggray]{Lateral Connections}
\dimtag[tagblue]{Inference Paths}
&
\dimtag[taggray]{Alternative Connections}
\dimtag[tagblue]{Alternative Interpretations}
\dimtag[taggreen]{Explanatory Coverage Gains}
&
CresOWLve$^{\dagger}$~\citep{ismayilzada2026cresowlve}
\\
\midrule

Physical Problem Solving
&
\dimtag[taggray]{Physical Validity}
\dimtag[tagblue]{Affordance Fit}
\dimtag[taggreen]{Execution Safety}
&
\dimtag[taggray]{Object Repurposing}
\dimtag[tagblue]{Causal Paths}
&
\dimtag[taggray]{Alternative Affordances}
\dimtag[tagblue]{Alternative Mechanisms}
\dimtag[taggreen]{Effectiveness Gains}
\dimtag[tagyellow]{Efficiency Gains}
&
CreativityBench$^{\intercal}$~\citep{qian2026creativitybench};
MacGyver$^{\ddagger}$~\citep{tian2024macgyver}
\\
\midrule

Scientific Ideation
&
\dimtag[taggray]{Scientific Validity}
\dimtag[tagblue]{Coherence}
\dimtag[taggreen]{Testability and Feasibility}
&
\dimtag[taggray]{Problems and Hypotheses}
\dimtag[tagblue]{Mechanisms and Methods}
&
\dimtag[taggray]{Alternative Hypotheses}
\dimtag[tagblue]{Alternative Methods}
\dimtag[taggreen]{Information Gains}
\dimtag[tagyellow]{Explanation Gains}
&
LiveIdeaBench$^{\ddagger}$~\citep{ruan2026evaluating};
ScienceAgentBench$^{\dagger}$~\citep{chen2025scienceagentbench}
\\
\midrule

Creative Writing
&
\dimtag[taggray]{Task Fulfillment}
\dimtag[tagblue]{Coherence}
\dimtag[taggreen]{Execution Quality}
&
\dimtag[taggray]{Concepts and Content}
\dimtag[tagblue]{Expression and Structure}
&
\dimtag[taggray]{Alternative Structures}
\dimtag[tagblue]{Alternative Expressions}
\dimtag[taggreen]{Emotional Gains}
\dimtag[tagyellow]{Thematic Gains}
&
CreativityPrism$^{\dagger}$~\citep{hou2026creativityprism};
CreataSet$^{\intercal}$~\citep{cao2026evaluating};
LitBench$^{\intercal}$~\citep{fein2026litbench};
CS4$^{\dagger}$~\citep{atmakuru2024cs4}
\\
\midrule

Real-World Applications
&
\dimtag[taggray]{Goal Effectiveness}
\dimtag[tagblue]{Feasibility}
\dimtag[taggreen]{Completeness}
&
\dimtag[taggray]{Concepts}
\dimtag[tagblue]{Implementation Mechanisms}
&
\dimtag[taggray]{Alternative Product Mechanisms}
\dimtag[tagblue]{Alternative Service Mechanisms}
\dimtag[taggreen]{User Value Gains}
\dimtag[tagyellow]{Practical Value Gains}
&
\textsc{CreativitySuite}$^{\ddagger}$
\\

\bottomrule[1.5pt]
\end{tabularx}
\end{table*}

\paragraph{Source Adaptation}

We retain the task objectives, reference information, and evaluation evidence
of each source benchmark while normalizing their evaluation procedures. For benchmarks
covering multiple domains, only the subsets matching the assigned domain are
included. Table~\ref{tab:selected_tasks} summarizes the source-native criteria
and representative tasks.

\begin{table*}[t]
\centering
\scriptsize
\setlength{\tabcolsep}{4pt}
\caption{
Task sources, source-native criteria, and representative examples across the
seven domains.
}
\label{tab:selected_tasks}

\begin{tabularx}{\textwidth}
{p{0.105\textwidth}|p{0.16\textwidth}|p{0.275\textwidth}|X}
\toprule[1.2pt]
\textbf{Domain}
&
\textbf{Source Benchmark}
&
\textbf{Source-Native Criteria}
&
\textbf{Representative Task}
\\
\midrule\midrule

Mathematical Reasoning
&
CreativeMath
&
Correctness and solution novelty
&
Produce a correct but non-standard solution to an olympiad problem given
conventional solutions.
\\\midrule

Code Generation
&
CreativeBench, NeoCoder
&
Correctness, constraint satisfaction, and algorithmic novelty
&
Generate a program that passes the tests while avoiding specified solution
techniques.
\\\midrule

Commonsense Reasoning
&
CresOWLve
&
Answer correctness and lateral knowledge integration
&
Recover a missing concept by connecting distant factual and contextual clues.
\\\midrule

Physical Problem Solving
&
CreativityBench, MacGyver
&
Affordance grounding, physical feasibility, and effectiveness
&
Repurpose an available object or one of its parts to achieve a constrained
physical goal.
\\\midrule

Scientific Ideation
&
LiveIdeaBench,
ScienceAgentBench
&
Originality, feasibility, clarity, and executable task success
&
Propose a scientific idea from minimal context or implement an executable
analysis for a scientific task.
\\\midrule

Creative Writing
&
CreativityPrism,
CreataSet,
LitBench,
CS4
&
Quality, novelty, diversity, human preference, and constraint satisfaction
&
Write a coherent short story that incorporates unusual narrative constraints.
\\\midrule

Real-World Applications
&
\textsc{CreativitySuite}
&
Novelty, feasibility, completeness, and practical value
&
Design a non-stigmatizing campaign that helps families access summer meal
support under realistic communication constraints.
\\

\bottomrule[1.2pt]
\end{tabularx}
\end{table*}

\subsection{Construction Details of Real-World Application Tasks}
\label{app:details_real_world_application}
\subsubsection{Corpus Sources and Construction Routes}
\label{app:realworld_sources}

\begin{table*}[!h]
\vspace{-0.3cm}
\centering
\small
\caption{
Corpus sources, grounding artifacts, selection signals, and representative
tasks for real-world applications.
}
\label{tab:realworld_sources}
\begin{tabular}{
p{0.127\textwidth}|
p{0.233\textwidth}|
p{0.185\textwidth}|
p{0.337\textwidth}}
\toprule[1.3pt]
\textbf{Source}
&
\textbf{Grounding Material}
&
\textbf{Selection Signal}
&
\textbf{Representative Task}
\\
\midrule\midrule

Amazon Reviews 2023~\citep{hou2026bridging}
&
Product descriptions and functional attributes
&
Ratings and review counts
&
Design a reconfigurable kitchen--dining workstation for small spaces
\\
\midrule

Kickstarter~\tablefootnote{\url{https://webrobots.io/kickstarter-datasets}}
&
Crowdfunding projects and real-world needs
&
Funding ratio, backer count, and platform recommendations
&
Design a low-cost emergency power supply for communities
\\
\midrule

Product Hunt~\tablefootnote{\url{https://huggingface.co/datasets/lumalik/Product-Hunt-Data}}
&
Technology products and service concepts
&
Vote and discussion counts
&
Design a collaboration tool for independent developers
\\
\midrule

GitHub Repositories~\tablefootnote{\url{https://huggingface.co/datasets/ibragim-bad/github-repos-metadata-40M}}
&
Open-source software and developer tools
&
Community interest and reuse
&
Design a data-synchronization system for low-connectivity environments
\\
\midrule

HUPD~\citep{suzgun2023harvard}
&
Patent abstracts, technical problems, and inventions
&
Patent examination status
&
Design a scalable and manufacturable flexible-energy device
\\
\midrule

arXiv AI/CS~\tablefootnote{\url{https://huggingface.co/datasets/jamescalam/ai-arxiv}}
&
Research problems, methods, and technical systems
&
Research area and content completeness
&
Translate research principles into deployable applications
\\
\midrule

Food.com Recipes~\tablefootnote{\url{https://huggingface.co/datasets/AkashPS11/recipes_data_food.com}}
&
Dish compositions and cooking procedures
&
Ratings and review counts
&
Design a batch-preparable dish under dietary constraints
\\
\midrule

Programmatic Ads~\tablefootnote{\url{https://huggingface.co/datasets/PeterBrendan/Ads_Creative_Text_Programmatic}}
&
Advertising text and communication contexts
&
Content completeness and contextual specificity
&
Design a low-stigma communication campaign for public services
\\

\bottomrule[1.3pt]
\end{tabular}
\end{table*}

\paragraph{Source Corpora}

We derive real-world application tasks from eight corpora containing products,
services, technical artifacts, research outcomes, or communication materials.
These corpora provide concrete needs, operating conditions, and external
signals for constructing grounded tasks. External feedback is used only for
sampling and screening, not as a direct creativity label.
Table~\ref{tab:realworld_sources} reports the grounding materials,
selection signals, and representative tasks for the eight corpora.

\paragraph{Construction Routes}

\begin{table}[!h]
\centering
\small
\caption{Construction routes for real-world application tasks.}
\label{tab:realworld_routes}
\begin{tabularx}
{\linewidth}
{l|>{\hsize=1.25\hsize}X|>{\hsize=0.75\hsize}X}
\toprule[1.3pt]
\textbf{Route}
&
\textbf{Task Construction}
&
\textbf{Evaluation Context}
\\
\midrule\midrule

\emph{Reconstruction}
&
Recover the context, requirements, constraints, and delivery objectives from a
real-world outcome while concealing its identity and specific solution.
&
Original outcome, external feedback, and inferred conventional solutions.
\\
\midrule

\emph{Synthesis}
&
Use a real-world record as a contextual seed to construct a semantically
distinct task and its conventional solution families.
&
Conventional solutions and task-specific evaluation criteria.
\\

\bottomrule[1.3pt]
\end{tabularx}
\end{table}

Selected source materials are transformed into tasks with explicit goals, constraints, and expected outputs through two
complementary routes. \emph{Reconstruction} recovers the potential problem
from an existing outcome while concealing its identifiable solution.
\emph{Synthesis} uses a source artifact as context to formulate a
distinct task. Table~\ref{tab:realworld_routes} compares the construction
process and evaluation context of the two routes.

\subsubsection{Task Taxonomy}
\label{app:realworld_taxonomy}

We organize real-world tasks into consumer and service design, technical
systems, interdisciplinary research, and spatial and environmental design.
After source selection, task validation, and cross-category deduplication,
the training and evaluation datasets span 26 task types in Table~\ref{tab:realworld_taxonomy}. The taxonomy controls scenario coverage and sampling diversity rather than
constituting an additional creativity dimension.

\begingroup
\small
\setlength{\tabcolsep}{5pt}
\setlength{\LTleft}{\fill}
\setlength{\LTright}{\fill}
\renewcommand{\arraystretch}{1.08}
\setlength{\LTcapwidth}{\textwidth}
\begin{longtable}{
@{}
>{\raggedright\arraybackslash}p{0.27\textwidth}
>{\raggedright\arraybackslash}p{0.69\textwidth}
@{}
}
\caption{
Fine-grained taxonomy and representative examples of real-world application
tasks.
}
\vspace{-0.3cm}
\label{tab:realworld_taxonomy}
\\

\toprule[1.5pt]
\textbf{Task Type}
&
\textbf{Representative Example}
\\
\midrule
\endfirsthead

\multicolumn{2}{@{}l}{
\small\textit{Table \thetable\ continued}
}
\\
\toprule[1.5pt]
\textbf{Task Type}
&
\textbf{Representative Example}
\\
\midrule
\endhead

\midrule
\multicolumn{2}{r@{}}{\small\textit{Continued on next page}}
\\
\endfoot

\bottomrule[1.5pt]
\endlastfoot

\rowcolor{black!10}\multicolumn{2}{@{}l}{\textit{Consumer and Design}}
\\\midrule

Product and Industrial Design
&
Design a reconfigurable kitchen workstation for food preparation, dining, and
storage in small households.
\\ \dashedmidrule

Advertising
&
Design a clear, credible, and non-stigmatizing campaign for a summer meal
assistance program.
\\\dashedmidrule

Branding and Naming
&
Develop a name, brand positioning, and extensible visual identity for a
low-sugar beverage.
\\\dashedmidrule

UX and Service Design
&
Redesign an outpatient appointment process to reduce waiting times and missed
appointments.
\\\dashedmidrule

Game and Activity Design
&
Design an outdoor activity for young children that combines cooling, physical
exercise, and nature learning.
\\\dashedmidrule

Culinary Innovation
&
Design a nutritious meal subject to allergen, cost, and batch-preparation
constraints.
\\\dashedmidrule

Visual and Graphic Design
&
Design an emergency-evacuation graphic that can be quickly understood in a
complex public building.
\\\dashedmidrule

Content and Short-Form Video
&
Plan a short-video series that promotes household waste sorting and sustained
participation.
\\\dashedmidrule

Business Model and Entrepreneurship
&
Develop a sustainable service model combining the repair, sharing, and
recycling of unused appliances.
\\\dashedmidrule

Educational Activity Design
&
Design a repeatable climate-science classroom activity using commonly
available materials.
\\

Fashion and Apparel Design
&
Design a modular commuter jacket adaptable to different weather conditions
and use cases.
\\\dashedmidrule

Event and Community Planning
&
Transform an underused public space into a recurring community-led activity.
\\\dashedmidrule

Music and Sound Design
&
Design a recognizable and low-noise acoustic alert that improves the safety
of low-speed electric vehicles.
\\

\midrule
\rowcolor{black!10}\multicolumn{2}{@{}l}{\textit{Technology and Systems}}
\\\midrule

Software and System Design
&
Design a collaborative editing system that operates under intermittent,
low-bandwidth connectivity.
\\\dashedmidrule

Algorithm and Data Structure Design
&
Design an efficient and stable delivery-scheduling algorithm under dynamic
constraints.
\\\dashedmidrule

AI Application and Agent Design
&
Design a customer-service agent with evidence verification, human review, and
failure recovery.
\\\dashedmidrule

Data and Infrastructure Design
&
Design a data-collection pipeline tolerant of disconnections and delays across
distributed sensors.
\\\dashedmidrule

Human--Computer Interaction
&
Design a low-distraction interface for factory operators who cannot
continuously monitor a screen.
\\\dashedmidrule

Hardware and IoT Design
&
Design a low-power, easy-to-install household leak-detection system with a low
false-alarm rate.
\\\dashedmidrule

Engineering and Mechanical Design
&
Design a manufacturable portable passive-cooling device that requires no
continuous power supply.
\\\dashedmidrule

Security and Privacy Design
&
Design an authentication mechanism that balances convenient access with
privacy protection in shared workspaces.
\\\dashedmidrule

Data Visualization
&
Design an interface that jointly communicates air-quality trends, spatial
variation, and predictive uncertainty.
\\

\midrule
\rowcolor{black!10}\multicolumn{2}{@{}l}{\textit{Research and Interdisciplinary Applications}}
\\\midrule

Research and Experimental Design
&
Design an experiment comparing biodegradable packaging materials under
realistic environmental conditions.
\\\dashedmidrule

Interdisciplinary Innovation
&
Combine origami structures and soft-robotics principles to design an
affordable rehabilitation device.
\\\midrule

\rowcolor{black!10}\multicolumn{2}{@{}l}{\textit{Environment and Space}}
\\\midrule
\addlinespace[2pt]

Architectural, Urban, and Spatial Design
&
Redesign a heat-exposed neighborhood to provide shade, ventilation, drainage,
and space for public activities.
\\\dashedmidrule

Sustainability and Environmental Design
&
Develop a circular food-waste system connecting restaurants, residents, and
processing facilities.
\\

\end{longtable}
\endgroup

\subsubsection{Corpus Curation Details}
\label{app:realworld_screening}

The source corpora undergo rule-based filtering, stratified sampling,
semantic selection, and quality assessment. Outputs from each stage are retained as
versioned candidate sets with source identifiers to support reproducibility
and source traceability.

\paragraph{Rule-Based Filtering}

Rule-based filtering excludes source entries with missing fields, insufficient
text, malformed structure, invalid status values, or inadequate substantive
content for task construction. Because corpus structures
and feedback signals differ, we apply the source-specific criteria in
Table~\ref{tab:realworld_filter_rules}. Smaller corpora and sources without
reliable external feedback receive only basic completeness checks to preserve
coverage.

\begin{table*}[t]
\centering
\small
\caption{Rule-based filtering criteria for each source corpus.}
\label{tab:realworld_filter_rules}
\begin{tabularx}{\textwidth}{l|X}
\toprule[1.3pt]
\textbf{Source}
&
\textbf{Filtering Criteria}
\\
\midrule\midrule

Amazon Reviews
&
Require a product description of at least 200 characters, a rating of at least
3.5, and at least 50 reviews. Remove replacement parts, refills, and
compatibility-only accessories. Because the eligible pool remains large, the
subset entering semantic selection additionally requires a rating of at least
4.2 and at least 600 reviews.
\\\midrule

Kickstarter
&
Retain only completed projects marked successful or failed, with descriptions
of at least 80 characters and funding goals of at least \$1,000.
\\\midrule

Product Hunt
&
Require a complete product description and at least 10 votes. Remove records
without a substantive product or service concept.
\\\midrule

GitHub
&
Require an English repository description of at least 40 characters and at
least 50 stars. Remove resource lists, tutorial collections, and repositories
without independent functionality.
\\\midrule

HUPD
&
Require a patent abstract of at least 200 characters and an examination status
of accepted or rejected. Remove pending applications and records without a
substantive technical description.
\\\midrule

arXiv AI/CS
&
Require an abstract of at least 100 characters containing an identifiable
research problem, method, or technical system.
\\\midrule

Food.com
&
Require a rating of at least 3.5, at least two reviews, and a dish description
of at least 40 characters.
\\\midrule

Programmatic Ads
&
Require advertising text of at least 30 characters. Remove corrupted text,
incomplete templates, and records without identifiable communicative content.
\\

\bottomrule[1.3pt]
\end{tabularx}
\vspace{-0.2cm}
\end{table*}

\paragraph{Stratified Sampling}
We stratify candidates by source-specific categories and feedback indicators. Amazon and Food.com use ratings and review counts. Kickstarter uses funding
ratio, Product Hunt uses votes, GitHub uses stars, and HUPD uses examination
status. arXiv and Programmatic Ads each form a single feedback stratum because
they lack reliable feedback indicators.

Continuous indicators are grouped into low, medium, and high strata. HUPD is
grouped by accepted or rejected status. We retain all strata to avoid
overrepresenting popular outcomes. Where available, we also stratify by
product, crowdfunding, or recipe category, CPC patent class, or research
field. No fixed quota is imposed at this stage, except that Amazon uses the additional
processing thresholds described above because of its scale.

\paragraph{Semantic Deduplication}
We embed candidates with Qwen3-Embedding-8B~\citep{qwen3embedding} and cluster them within each
source. Near-duplicates are removed within clusters, retaining candidates
with stronger external signals or more complete information. The remaining
candidates are interleaved across signal strata, source categories, and
semantic clusters to preserve topical and signal coverage.

For each candidate, the encoder processes its title, category, and up to
600 characters of descriptive text. Embeddings are normalized before
cosine-based clustering. For a source with $n$ candidates, we form
$\min(512,\max(8,\lfloor 2\sqrt{n}\rfloor))$ clusters using 15 iterations
and random seed 42. Candidate pairs within the same cluster are identified
as near-duplicates when their cosine similarity exceeds 0.92.

\paragraph{Quality Assessment}
\begin{table}[!h]
\vspace{-0.6cm}
\centering
\small
\caption{Criteria for information sufficiency and creativity suitability.}
\label{tab:realworld_suitability}
\begin{tabularx}{\linewidth}{c|X|X}
\toprule[1.3pt]
\textbf{Score} & \textbf{Information Sufficiency}
& \textbf{Creativity Suitability} \\
\midrule\midrule
0 & Insufficient information to construct a task
  & Near-unique solution or routine specification selection \\\midrule
1 & Enough information only for a generic task
  & Limited scope for local improvement \\\midrule
2 & Sufficient context and constraints for a complete task
  & Multiple valid solutions and a clear design space \\\midrule
3 & Rich context for a distinctive real-world task
  & Substantively different solution paths and substantial creative space \\
\bottomrule[1.3pt]
\end{tabularx}
\vspace{-0.2cm}
\end{table}

We assess candidates using two complementary criteria: information
sufficiency and creativity suitability. Qwen3-Next-80B~\citep{qwen3technicalreport} first rates whether each source candidate contains enough
information to construct a task. Candidates eligible for evaluation are then
rated by Qwen3-235B-A22B~\citep{qwen3technicalreport} for creativity suitability. Table~\ref{tab:realworld_suitability} specifies the 0--3 scoring criteria
for information
sufficiency and creativity suitability.

For large corpora (\textit{e.g.}, Amazon Reviews), candidates scoring at least 2 enter
the high-quality candidate set. Candidates scoring 1 are reassessed once by
Qwen3-235B-A22B. Those still scoring 1 are retained as supplementary training
candidates. For small corpora (\textit{e.g.}, Product Hunt), candidates scoring at
least 1 are retained.

Both assessments use at most 900 characters of source text, temperature 0.1, and a maximum of 200 output tokens. Unparseable outputs are not admitted to the
evaluation candidate set.

\paragraph{Retention Statistics}
\begin{table*}[t]
\centering
\small
\caption{Retention across construction stages. Percentages are
relative to the preceding stage. For Amazon Reviews, the processing subset
requires a rating of at least 4.2 and at least 600 reviews.}
\label{tab:realworld_retention}
\resizebox{\linewidth}{!}{%
\begin{tabular}{l|r|r|r|r|r}
\toprule[1.5pt]
\textbf{Source}
&
\textbf{Rule-Based Filtering}
&
\textbf{Processing Subset}
&
\textbf{Semantic Deduplication}
&
\textbf{Information Sufficiency}
&
\textbf{Creativity Suitability}
\\
\midrule\midrule

Amazon Reviews
& 3,437,116
& 503,271 (14.6\%)
& 209,235 (41.6\%)
& 207,707 (99.3\%)
& 189,037 (91.0\%)
\\\midrule

Kickstarter
& 129,058
& 129,058 (100.0\%)
& 127,309 (98.6\%)
& 115,195 (90.5\%)
& 114,628 (99.5\%)
\\\midrule

Product Hunt
& 21,051
& 21,051 (100.0\%)
& 17,571 (83.5\%)
& 17,540 (99.8\%)
& 17,539 (100.0\%)
\\\midrule

GitHub
& 7,907
& 7,907 (100.0\%)
& 7,878 (99.6\%)
& 7,702 (97.8\%)
& 7,307 (94.9\%)
\\\midrule

HUPD
& 166,574
& 166,574 (100.0\%)
& 151,162 (90.7\%)
& 150,525 (99.6\%)
& 119,125 (79.1\%)
\\\midrule

arXiv AI/CS
& 423
& 423 (100.0\%)
& 422 (99.8\%)
& 422 (100.0\%)
& 422 (100.0\%)
\\\midrule

Food.com
& 713
& 713 (100.0\%)
& 707 (99.2\%)
& 700 (99.0\%)
& 700 (100.0\%)
\\\midrule

Programmatic Ads
& 961
& 961 (100.0\%)
& 914 (95.1\%)
& 821 (89.8\%)
& 821 (100.0\%)
\\
\midrule

\textbf{Total}
& \textbf{3,763,803}
& \textbf{829,958 (22.1\%)}
& \textbf{515,198 (62.1\%)}
& \textbf{500,612 (97.2\%)}
& \textbf{449,579 (89.8\%)}
\\
\bottomrule[1.5pt]
\end{tabular}}
\end{table*}

Table~\ref{tab:realworld_retention} reports the number of candidates retained
at each stage. Task construction processes candidates in descending order of creativity
suitability and information sufficiency, using the diversity-preserving order
to break ties. This fixed ordering supports reproducibility and incremental
expansion.

\subsubsection{Details of Construction}
\label{app:realworld_construction}

\paragraph{Structured Representation}

Both construction routes use the intermediate representation
\begin{equation}
z=
\left(
t,b,h,\mathcal C,o,\mathcal R,e
\right),
\end{equation}
where $t$ is the title, $b$ the scenario context, $h$ the creative challenge,
$\mathcal C$ the key constraints, $o$ the required deliverable,
$\mathcal R$ the conventional solution families, and $e$ the task-specific evaluation focus. The task presents $(t,b,h,\mathcal C,o)$, while $\mathcal R$ and $e$
remain evaluation-only. Models are asked to provide a complete and concrete
proposal with explanations of its novelty and feasibility.

\paragraph{Reconstruction Prompt}

For a real-world artifact $a$, we infer its potential problem using the
prompt in Figure~\ref{fig:prompt_reconstruction}. The input artifact includes its name, category, and a description truncated
to 1,600 characters.

\begin{figure}[!h]
\centering
\begin{tcolorbox}[
    colback=promptbg,
    colframe=promptborder,
    colbacktitle=promptheadingbg,
    coltitle=promptheading,
    fonttitle=\bfseries,
    title=Reconstruction Prompt,
    boxrule=0.3mm,
    width=\linewidth,
    arc=1.5mm,
    auto outer arc=true
]
\small
The following record describes an existing real-world outcome. Infer the
open-ended task that this outcome was designed to address so that another model
can independently propose a solution.

Describe only the need, problem, target setting, and constraints. Do not reveal
the outcome's name, identifying information, specific form, technical route, or
core implementation. The task must be self-contained, grounded in a realistic
setting, and admit multiple substantively different valid solutions.

\textbf{Task Type:} \texttt{\{task\_type\}}\\
\textbf{Real-World Artifact:} \texttt{\{artifact\}}

\medskip
Return only the following JSON:
\begin{tcolorbox}[
    colback=white, colframe=promptborder,
    boxrule=0.15mm, arc=0.5mm,
    boxsep=0.5mm, left=1mm, right=1mm,
    top=0.5mm, bottom=0.5mm
]
{\ttfamily\footnotesize
\{\\
\hspace*{1em}"title": "...",\\
\hspace*{1em}"scenario\_context": "...",\\
\hspace*{1em}"challenge": "...",\\
\hspace*{1em}"requirements": ["...", "..."],\\
\hspace*{1em}"deliverable": "...",\\
\hspace*{1em}"conventional\_solutions": ["...", "..."],\\
\hspace*{1em}"evaluation\_focus": "..."\\
\}}
\end{tcolorbox}
\end{tcolorbox}
\vspace{-0.5cm}
\caption{Reconstruction prompt for inferring a task from a real-world artifact.}
\label{fig:prompt_reconstruction}
\end{figure}

\paragraph{Synthesis Prompt}

For a corpus seed $a$, we construct a semantically distinct task using the
prompt in Figure~\ref{fig:prompt_synthesis}. The seed includes the artifact name, category, and at most 220 characters of
descriptive content.

\begin{figure}[!h]
\centering
\begin{tcolorbox}[
    colback=promptbg,
    colframe=promptborder,
    colbacktitle=promptheadingbg,
    coltitle=promptheading,
    fonttitle=\bfseries,
    title=Synthesis Prompt,
    boxrule=0.3mm,
    width=\linewidth,
    arc=1.5mm,
    auto outer arc=true
]
\small
Design a meaningful, open-ended creative task grounded in a real-world setting.

The task must address a specific need, problem, or usage context. It must be
self-contained and include sufficient background and actionable constraints.
It must not have a unique solution or reduce to a generic aspiration. The
source description below is contextual inspiration only. Do not reproduce its
problem wording, product form, or core solution.

\textbf{Task Type:} \texttt{\{task\_type\}}\\
\textbf{Contextual Seed:} \texttt{\{seed\_artifact\}}

\medskip
Return only the following JSON:
\begin{tcolorbox}[
    colback=white, colframe=promptborder,
    boxrule=0.15mm, arc=0.5mm,
    boxsep=0.5mm, left=1mm, right=1mm,
    top=0.5mm, bottom=0.5mm
]
{\ttfamily\footnotesize
\{\\
\hspace*{1em}"title": "...",\\
\hspace*{1em}"scenario\_context": "...",\\
\hspace*{1em}"challenge": "...",\\
\hspace*{1em}"requirements": ["...", "..."],\\
\hspace*{1em}"deliverable": "...",\\
\hspace*{1em}"conventional\_solutions": ["...", "..."],\\
\hspace*{1em}"evaluation\_focus": "..."\\
\}}
\end{tcolorbox}
\end{tcolorbox}
\vspace{-0.5cm}
\caption{Synthesis prompt for constructing a semantically distinct task from a
corpus seed.}
\label{fig:prompt_synthesis}
\end{figure}

\paragraph{Structural Validation}
A valid candidate conforms to the required JSON schema and includes a
scenario context of at least 30 characters, a non-empty creative challenge,
at least two key constraints, and at least two conventional solutions. The
rendered task must contain at least 150 characters without disclosing the
source artifact's identity or core solution. Invalid generations are retried automatically. After repeated failure, the
candidate is rejected and replaced by the next eligible candidate in the set.

\paragraph{Configuration}

Formal task construction uses GPT-5.5~\footnote{\url{https://openai.com/index/introducing-gpt-5-5}} with a maximum output length of 2,600
tokens. \emph{Reconstruction} uses temperature 0.7 to prioritize faithful recovery,
whereas \emph{Synthesis} uses temperature 0.9 to encourage task diversity.
\emph{Reconstruction} permits at most two attempts and \emph{Synthesis} at most three. For
reproducibility, each generated task retains its construction route, source
identifier, model, decoding configuration, and processing status.

\paragraph{Instance-Level Rubric Construction}

For each completed evaluation task, GPT-5.5 constructs a rubric from the task
description, task type, conventional solutions $\mathcal R$, and assessment
priorities $e$. The conventional solutions provide context for defining
task-specific novelty criteria. Each rubric item has a criterion, an integer
score range $[0,M]$, score anchors, and a rationale. Explicit constraints receive low-range compliance checks. Open design choices
receive wider score ranges to distinguish stronger solutions. The construction instructions are summarized in
Figure~\ref{fig:prompt_realworld_rubric}.

\begin{figure}[!h]
\centering
\begin{tcolorbox}[
    colback=promptbg, colframe=promptborder,
    colbacktitle=promptheadingbg, coltitle=promptheading,
    fonttitle=\bfseries,
    title=Instance-Level Rubric Construction Prompt,
    boxrule=0.3mm, width=\linewidth, arc=1.5mm
]
\small
Develop task-specific scoring items for the following real-world creative
task. Assign each item to exactly one category: novelty advantage,
feasibility and quality, or audience value. Use the conventional solutions
to identify what counts as a substantive departure from common approaches.

Each item must assess a concrete feature of this task. Use a binary score
for a requirement that is simply satisfied or violated, a moderate range
for graded aspects, and a larger range for the task's principal
discriminators. Do not reward breadth on an aspect already fixed by the
task. Specify the criterion, integer maximum score, score-level anchors,
and a brief rationale for the item and its range. The items must be
scorable from the task and candidate response without external data.

\textbf{Task type:} \texttt{\{task\_type\}}\\
\textbf{Task:} \texttt{\{brief\}}\\
\textbf{Conventional Solutions:} \texttt{\{conventional\_solutions\}}\\
\textbf{Assessment Priorities:} \texttt{\{evaluation\_focus\}}

Return a structured list of rubric items and a brief design note.
\end{tcolorbox}
\vspace{-0.5cm}
\caption{Construction of task-specific scoring items for real-world
application tasks.}
\label{fig:prompt_realworld_rubric}
\end{figure}

It's noted that audience value assesses the response, whereas creative space
is estimated from the task. The rubric is retained only if all three annotation categories are represented,
it contains 4--12 items with maxima between 1 and 8, the required fields pass
minimum-length checks (\textit{e.g.}, criterion descriptions contain at least 10
characters), and at least two items have different maximum scores. Invalid outputs are retried, and tasks without an accepted
rubric are excluded. The rubric remains fixed across responses to the task.
Quality and novelty items support response scoring, while creative space is
estimated separately from the task.

\subsubsection{Pseudo-Label Construction}
\label{app:realworld_responses}

\paragraph{Candidate Generation}
\begin{figure}[!h]
\centering
\resizebox{\textwidth}{!}{
\begin{tcolorbox}[
    colback=promptbg,
    colframe=promptborder,
    colbacktitle=promptheadingbg,
    coltitle=promptheading,
    fonttitle=\bfseries,
    title=\textbf{Generation Prompt},
    boxrule=0.3mm,
    width=\textwidth,
    arc=1.5mm,
    auto outer arc=true
]
\small
Propose an original solution to the following creative task. Briefly consider
several possible directions, then fully develop the selected proposal,
including its central insight, operating mechanism, implementation details, and
expected effects. The proposal must be concrete, feasible, and satisfy all task
constraints. Avoid generic statements, conversational preambles, and references
to the prompt itself.

\textbf{Task:} \texttt{\{question\}}
\end{tcolorbox}
}
\vspace{-0.8cm}
\caption{Generation prompt used by each teacher model for candidate generation.}
\label{fig:prompt_candidate_generation}
\end{figure}

For each training task, DeepSeek-V4-Pro~\citep{deepseekai2026deepseekv4}, Hy3~\footnote{\url{https://huggingface.co/tencent/Hy3}}, Kimi-K2.6~\footnote{\url{https://huggingface.co/moonshotai/Kimi-K2.6}}, and Claude Opus 4.8~\footnote{\url{https://www.anthropic.com/news/claude-opus-4-8}}
independently generate one candidate response using the prompt in
Figure~\ref{fig:prompt_candidate_generation}.

\paragraph{Rubric-Based Selection}

An independent evaluator performs listwise assessment of the candidate
responses. For each task, the four responses are deterministically shuffled
using the task identifier and anonymized as A--D, reducing model-identity and
position bias. The evaluator assigns an integer score to every active
instance-level rubric item and does not directly produce an overall score.

Let $s_{i,m,j}$ and $M_{i,j}$ denote the awarded and maximum scores for
criterion $j$ of candidate $m$ on task $i$. The normalized candidate score is
\begin{equation}
R_{i,m}
=
\frac{
\sum_{j=1}^{J_i}s_{i,m,j}
}{
\sum_{j=1}^{J_i}M_{i,j}
}.
\end{equation}
The item maxima encode their within-task weights. We select the candidate
corresponding to
\begin{equation}
\operatorname*{arg\,max}_{m}\{R_{i,m}\}
\end{equation}
as the supervision target. Ties are explicitly recorded and resolved, when a
single target is required, using a fixed versioned order. Creative Space is a
task-level attribute and does not affect candidate ranking.

The evaluation prompt is summarized in Figure~\ref{fig:prompt_rubric_selection}.

\begin{figure}[t]
\centering
\resizebox{\textwidth}{!}{
\begin{tcolorbox}[
    colback=promptbg,
    colframe=promptborder,
    colbacktitle=promptheadingbg,
    coltitle=promptheading,
    fonttitle=\bfseries,
    title=\textbf{Evaluation Prompt},
    boxrule=0.3mm,
    width=\textwidth,
    arc=1.5mm,
    auto outer arc=true
]
\small
You are a strict reviewer of creative proposals. Evaluate anonymous candidates
A--D against the task and each rubric item. Every score must be an integer not
exceeding the corresponding maximum. Judge only the proposal content,
constraint satisfaction, and feasibility; do not reward length or writing
style. Return only structured scores in rubric order.
\end{tcolorbox}
}
\vspace{-0.8cm}
\caption{Summary of the evaluation prompt used for rubric-based selection.}
\label{fig:prompt_rubric_selection}
\end{figure}

\paragraph{Validity Filtering}

Candidate and evaluation completeness are checked before selection. Failed,
empty, excessively short, prompt-referencing, or incomplete responses are
excluded. A task is not used for supervision if any candidate, instance-level
rubric, or valid criterion score is missing.

Evaluation outputs must cover every active rubric item, and each score must lie
within its permitted range. Parsing failures receive a limited number of
retries; unrecoverable records are rejected. The selected response must also
pass task-constraint, format-completeness, and meta-narrative checks. Training
and evaluation data are separated by task identifier, and evaluation tasks and
all associated candidate responses are excluded from training.

\subsection{Curation of the Six Benchmark-Based Domains}
\label{app:curation_details}
This section describes the validation of tasks from existing benchmarks, the construction of supplementary tasks and their corresponding solutions, harmonization of task formats, and admission criteria for generated data.

\subsubsection{Evaluation-Data Curation}
\label{app:evaluation_data_curation}

\paragraph{Source-Task Validation}
Tasks from existing benchmarks are checked for complete problem statements, references,
labels, and verification assets. Executable tasks additionally require
consistent interfaces, tests, and expected outputs. Source-defined task
requirements and verification evidence are preserved during adaptation.

\paragraph{Cross-Source Deduplication}
When a task appears in both its source benchmark and a multi-benchmark
collection, we retain the source-benchmark version. CreativeMath
tasks~\citep{ye2025assessing}, for example, are not included again through
CreativityPrism~\citep{hou2026creativityprism}. Exact matching follows the
removal of fixed instructions and output wrappers. We identify potential semantic near-duplicates using Qwen3-Embedding-8B
embeddings and manually assess equivalence in problem structure, answer space,
and solution mechanism. Duplicate tasks are excluded across data splits.

\paragraph{Quality Review}

Source-native validators check answers, tests, and task-specific constraints.
A subsequent full-suite review used DeepSeek-V4-Flash~\citep{deepseekai2026deepseekv4} to identify potentially
defective tasks. GPT-5.5 then assessed whether the suspected defects would
invalidate their evaluation. Human review addressed cases
requiring further adjudication. Corrections are limited to answers, labels,
tests, or verifier settings supported by source evidence. Tasks with
unresolvable defects are excluded.

\paragraph{Verification Evidence}
We retain objective checks where available, including answer matching,
program execution, deterministic constraint checking, and structured
affordance matching. For CresOWLve~\citep{ismayilzada2026cresowlve}, answers are first checked against accepted- and rejected-answer
pools. DeepSeek-V4.1-Flash adjudicates unmatched answers, which are then added
to the corresponding pool. Figure~\ref{fig:task_format} in Section~\ref{sec:task_curation} summarizes the verification routes.

\paragraph{Instance-Level Rubric Construction}

GPT-5.5 constructs a task-specific rubric for each non-choice evaluation task
across the six domains, using the task description and available materials (\textit{e.g.}, known solutions, accepted answers, or verifier constraints).
ScienceAgentBench tasks instead use adapted source scoring criteria.
Writing-choice tasks retain their source labels. Figure~\ref{fig:prompt_benchmark_rubric} summarizes the GPT-5.5 rubric prompt.
It requests 2--10 distinct criteria tied to the task's goals and constraints.
Each item specifies a score range, scoring anchors, and a rationale.
The resulting rubric is fixed across responses to the same task. Quality and
novelty criteria support response scoring, while creative space is estimated
separately from the task.

\begin{figure}[!h]
\centering
\begin{tcolorbox}[
    colback=promptbg, colframe=promptborder,
    colbacktitle=promptheadingbg, coltitle=promptheading,
    fonttitle=\bfseries, title=Task-Specific Rubric Construction,
    boxrule=0.3mm, width=\linewidth, arc=1.5mm
]
\small
Identify the task's stated goals, constraints, and available evidence.
Construct 2--10 distinct scoring items anchored to specific task
requirements. Do not infer absent constraints or verification results.
Reference answers and solutions provide context, not mandatory response
templates.

For each item, specify its criterion, an integer maximum score from 1 to 10,
score-level anchors, and a rationale. Use a binary range for a requirement
that is either met or unmet, and a wider range for substantive differences
in responses. Assign items to quality, novelty, or value only where relevant;
do not create items merely to cover every category. If failure of an
essential requirement warrants a score cap, specify the condition and cap.

\textbf{Domain and Task Type:} \texttt{\{domain, task\_type\}}\\
\textbf{Task:} \texttt{\{question\}}\\
\textbf{Available Information:} \texttt{\{source\_evidence\}}

Return structured task analysis, scoring items, and a brief explanation of
the selected criteria.
\end{tcolorbox}
\vspace{-0.5cm}
\caption{Summary of the task-specific rubric-generation instructions for
benchmark-based evaluation tasks.}
\label{fig:prompt_benchmark_rubric}
\end{figure}

\subsubsection{Supplementing Benchmark Training Data}

\paragraph{Source Prioritization}
Where source benchmarks provide training data, we first use their official
training splits and complete solutions. Additional tasks and solutions are
constructed when source training data are unavailable or do not cover major task forms
in the evaluation set. Validated supplementary tasks may also serve as seeds
in subsequent construction rounds.

\paragraph{Construction Routes}

Construction varies by task form rather than following a single procedure involving a constructor and a solver. To construct additional mathematical and physical tasks, Claude Opus~4.8 uses a task and solution
from the curated training set as a seed. It applies the source's abstract
solution method or physical principle to a new context, goal, and set of
constraints, then generates a complete solution. GPT-5.5 independently checks
correctness, training value, and substantive difference from the seed. The domain-specific
instructions are shown in Figures~\ref{fig:prompt_math_construction}
and~\ref{fig:prompt_physical_construction}. In one code route, GPT-5.5 combines verified algorithmic ideas to construct
a public specification, private oracle, and tests. A separate solver receives
only the public specification and examples
(Figures~\ref{fig:prompt_code_construction}
and~\ref{fig:prompt_independent_solving}). Other routes change a verified
task's core mechanism, impose a constraint supported by an existing verified
alternative solution, or construct a task from an abstract capability
requirement (Figure~\ref{fig:prompt_code_other_routes}). Commonsense questions are generated
from domain categories without providing benchmark items to the generator
(Figure~\ref{fig:prompt_commonsense_construction}). Scientific execution
tasks and solutions are generated from predefined research areas and
analysis workflows, followed by independent review and static code checks
(Figure~\ref{fig:prompt_science_construction}). Constrained-writing tasks
and responses are generated together
(Figure~\ref{fig:prompt_writing_construction}), whereas writing-choice
examples use source training labels.
Table~\ref{tab:supplementary_generation} summarizes these task forms and
their validation evidence.

\begin{figure}[!h]
\centering
\begin{tcolorbox}[
    colback=promptbg, colframe=promptborder,
    colbacktitle=promptheadingbg, coltitle=promptheading,
    fonttitle=\bfseries, title=Mathematical Task Construction,
    boxrule=0.3mm, width=\linewidth, arc=1.5mm
]
\small
Identify the source task's abstract solution method and construct a new
problem and complete solution that retain this method. Substantively change
at least three of the context, goal, constraints, parameters and answer, or
solution representation. Changing only names or numbers is insufficient.

Derive and independently verify the new answer before writing the problem.
Provide a complete solution and checkable evidence, such as recomputation or
substitution. If the problem is underspecified or the answer cannot be
verified, return \texttt{unworkable}.

\textbf{Training Problem:} \texttt{\{seed\_problem\}}\\
\textbf{Training Solution:} \texttt{\{seed\_solution\}}
\end{tcolorbox}
\vspace{-0.5cm}
\caption{Mathematical task construction through solution-method transfer.}
\label{fig:prompt_math_construction}
\end{figure}

\begin{figure}[!h]
\centering
\begin{tcolorbox}[
    colback=promptbg, colframe=promptborder,
    colbacktitle=promptheadingbg, coltitle=promptheading,
    fonttitle=\bfseries, title=Physical Task Construction,
    boxrule=0.3mm, width=\linewidth, arc=1.5mm
]
\small
Identify the source task's operative physical principle or object affordance
and apply it to a new goal and setting. Substantively change at least three
of the context or objects, goal, constraints, parameters, or implementation.
Do not replace the operative principle with an unrelated mechanism.

Provide a complete solution using only objects specified in the new task.
Check the chain from object and action to physical effect and goal, including
reachability, contact, forces, stability, relevant quantities, and safety.
Describe failure conditions and how other valid solutions may be recognized.
If the proposed procedure cannot be supported, return
\texttt{unworkable}.

\textbf{Training Problem:} \texttt{\{seed\_problem\}}\\
\textbf{Training Solution:} \texttt{\{seed\_solution\}}
\end{tcolorbox}
\vspace{-0.5cm}
\caption{Physical task construction through mechanism transfer.}
\label{fig:prompt_physical_construction}
\end{figure}

\begin{figure}[!h]
\centering
\begin{tcolorbox}[
    colback=promptbg, colframe=promptborder,
    colbacktitle=promptheadingbg, coltitle=promptheading,
    fonttitle=\bfseries, title=Code Task Construction,
    boxrule=0.3mm, width=\linewidth, arc=1.5mm
]
\small
Construct a new Python function task by combining two verified algorithmic
ideas. Both ideas must affect the same state transition, feasible-choice rule,
or invariant; simply placing two procedures in sequence is insufficient.

Specify the function signature, constraints, edge cases, ordering rules, and
tie-breaking rules. Provide a private oracle, diverse test inputs, and
ablation cases showing that each idea changes the output. The public task must
be solvable without access to the source solutions or oracle. Reject the
combination if these requirements cannot be met.

\textbf{Sources:} \texttt{\{problem\_A, solution\_A\}},
\texttt{\{problem\_B, solution\_B\}}
\end{tcolorbox}
\vspace{-0.5cm}
\caption{Code task construction by combining two verified algorithmic ideas.}
\label{fig:prompt_code_construction}
\end{figure}

\begin{figure}[!h]
\centering
\begin{tcolorbox}[
    colback=promptbg,
    colframe=promptborder,
    colbacktitle=promptheadingbg,
    coltitle=promptheading,
    fonttitle=\bfseries,
    title=Independent Code-Solving Prompt,
    boxrule=0.3mm,
    width=\linewidth,
    arc=1.5mm
]
\small
Solve the Python function task independently. The code must be deterministic,
use only the standard library, define the required function, and follow all
stated ordering and tie-breaking rules. Check the public examples before
returning the solution.

\textbf{Task:} \texttt{\{problem\}}\\
\textbf{Required Function Name:} \texttt{\{function\_name\}}\\
\textbf{Public Examples:} \texttt{\{examples\}}

Return a structured response containing the approach, code, complexity,
correctness argument, and example checks. Source solutions and the private
oracle are not provided.
\end{tcolorbox}
\vspace{-0.5cm}
\caption{Independent code solving from the public specification and examples.}
\label{fig:prompt_independent_solving}
\end{figure}

\begin{figure*}[!h]
\centering
\begin{tcolorbox}[
    colback=promptbg, colframe=promptborder,
    colbacktitle=promptheadingbg, coltitle=promptheading,
    fonttitle=\bfseries, title=Additional Code Construction Routes,
    boxrule=0.3mm, width=\textwidth, arc=1.5mm
]
\small
\textbf{Single-Source Mechanism Change.}
Given a verified programming task, its solution, and an assigned change,
preserve only a useful core mechanism. Change the state, objective,
information flow, or feasible decisions rather than merely renaming
entities or adding a superficial restriction. Specify a new public task,
private oracle, test inputs, and cases showing that the change affects
the output.

\medskip
\textbf{Verified Alternative Solution.}
Given a training-split problem and multiple verified human solutions,
identify a substantively different strategy. Preserve the original
input--output semantics and select one supplied solution as the
implementation basis. Add a meaningful constraint that rules out the
dominant strategy while leaving the selected alternative valid. Reject
cosmetic restrictions and changes that merely degrade the solution.

\medskip
\textbf{Abstract Capability Specification.}
Given an abstract capability requirement rather than a source problem,
construct a self-contained Python function task in which two specified
mechanisms both affect the output. Provide a precise public contract,
public examples, and a private oracle and tests. A separate solver works
from the public contract and examples, and its solution is checked against
the private tests.
\end{tcolorbox}
\vspace{-0.5cm}
\caption{Additional code construction routes based on mechanism changes,
verified alternative solutions, and abstract capability requirements.}
\label{fig:prompt_code_other_routes}
\end{figure*}

\begin{figure}[!h]
\centering
\begin{tcolorbox}[
    colback=promptbg, colframe=promptborder,
    colbacktitle=promptheadingbg, coltitle=promptheading,
    fonttitle=\bfseries, title=Independent Commonsense Task Construction,
    boxrule=0.3mm, width=\linewidth, arc=1.5mm
]
\small
Create distinct knowledge puzzles in the specified category. Each question
should combine at least two factual clues that converge on one concise,
objectively checkable answer. State briefly which verifiable facts support
the answer.

Avoid ambiguous targets, answer leakage, current news, arbitrary trick
questions, and paraphrases of existing benchmark questions.

\textbf{Category:} \texttt{\{category\}}
\end{tcolorbox}
\vspace{-0.5cm}
\caption{Commonsense question construction from domain categories without
benchmark questions.}
\label{fig:prompt_commonsense_construction}
\end{figure}

\begin{figure}[!h]
\centering
\begin{tcolorbox}[
    colback=promptbg, colframe=promptborder,
    colbacktitle=promptheadingbg, coltitle=promptheading,
    fonttitle=\bfseries, title=Scientific Execution Task Construction,
    boxrule=0.3mm, width=\linewidth, arc=1.5mm
]
\small
Using the specified research area and abstract analysis workflow, create a
new scientific task and a complete Python solution. Specify a realistic
dataset, its files and fields, the analysis objective, data splits, required
metrics, and output artifacts.

The solution must address data loading, leakage-safe splitting, analysis or
modeling, and the required outputs. Provide task-specific evaluation criteria
and check that the code and output requirements are internally consistent.
Do not claim that generated code has been executed. Return
\texttt{unworkable} if a coherent task and solution cannot be produced.

\textbf{Research Area:} \texttt{\{destination\_family\}}\\
\textbf{Analysis Workflow:} \texttt{\{workflow\}}
\end{tcolorbox}
\vspace{-0.5cm}
\caption{Scientific execution-task construction from predefined research
areas and analysis workflows.}
\label{fig:prompt_science_construction}
\end{figure}

\begin{figure}[!h]
\centering
\begin{tcolorbox}[
    colback=promptbg, colframe=promptborder,
    colbacktitle=promptheadingbg, coltitle=promptheading,
    fonttitle=\bfseries, title=Constrained-Writing Task Construction,
    boxrule=0.3mm, width=\linewidth, arc=1.5mm
]
\small
Use the source task only to identify reusable types of writing constraints.
Create a new task in the specified language, genre, and topic without
retaining the source premise, characters, conflict, or distinctive wording.

State the required constraints explicitly, including structural, lexical,
narrative, and viewpoint or tense requirements. Produce a coherent final
work that satisfies every constraint without discussing the prompt or
presenting a checklist.

\textbf{Source Task:} \texttt{\{seed\_problem\}}\\
\textbf{New Setting:} \texttt{\{language, genre, topic, structure\}}
\end{tcolorbox}
\vspace{-0.5cm}
\caption{Joint construction of constrained-writing tasks and responses.}
\label{fig:prompt_writing_construction}
\end{figure}

\begin{table*}[!h]
\centering
\small
\setlength{\tabcolsep}{4pt}
\caption{Representative construction routes, supervision targets, and
validation evidence for supplementary training data. Evidence varies by
task form.}
\label{tab:supplementary_generation}
\begin{tabularx}{\textwidth}{
p{0.16\textwidth}|p{0.28\textwidth}|p{0.2\textwidth}|X}
\toprule[1.3pt]
\textbf{Domain}
&
\textbf{Task Construction}
&
\textbf{Supervision Target}
&
\textbf{Validation Evidence}
\\
\midrule\midrule
Mathematical Reasoning
&
Transfer a training task's abstract method to a new context, numerical
structure, or set of constraints.
&
Complete solutions or proofs.
&
Answer recomputation, proof review, and counterexample checks.
\\\midrule
Code Generation
&
Construct specifications with private oracles and tests, or adapt tasks
while retaining verified solutions.
&
Executable programs.
&
Syntax checks and execution against task-specific tests or oracles.
\\\midrule
Commonsense Reasoning
&
Construct questions with sufficient clues and a well-defined answer.
&
Answers and, where required, supporting explanations.
&
Independent solving and answer-equivalence checks.
\\\midrule
Physical Problem Solving
&
Transfer physical principles to new goals, objects, and contact
configurations.
&
Objects, components, and solution procedures.
&
Affordance or reference checks, supplemented by geometry, force,
stability, material, and safety review.
\\\midrule
Scientific Ideation
&
Construct research questions, hypotheses, or scientific analysis tasks.
&
Research proposals or executable solutions.
&
Scientific and task-specific review, with static or execution checks
where applicable.
\\\midrule
Creative Writing
&
Construct open-ended, constrained, or choice-based writing tasks.
&
Written responses or choices.
&
Constraint checks, independent review, or source choice labels,
according to task form.
\\
\bottomrule[1.3pt]
\end{tabularx}
\end{table*}

\subsubsection{Harmonization of Task Formats}

\paragraph{Unified Task Format}
Source benchmarks differ in how they present tasks and specify answer formats.
We standardize each training sample around its task description, constraints,
expected answer, and verification evidence. Source-specific formatting
requirements (\textit{e.g.}, XML tags or JSON fields for automated parsing) are removed. Requirements intrinsic to the task, including function
signatures, proof obligations, answer options, and writing constraints, are
preserved. Table~\ref{tab:response_contracts} summarizes the resulting
response requirements by domain.

\begin{table*}[!h]
\centering
\small
\setlength{\tabcolsep}{4pt}
\caption{Task forms and response requirements in the unified training format.}
\label{tab:response_contracts}
\begin{tabularx}{\textwidth}{p{0.19\textwidth}|p{0.22\textwidth}|X}
\toprule[1.3pt]
\textbf{Domain} & \textbf{Task Form} & \textbf{Response Requirement} \\
\midrule\midrule
Mathematical Reasoning
& Short answer / proof
& A complete derivation with an explicit final answer, or a complete proof with a
clear conclusion. \\\midrule
Code Generation
& Callable / standard input--output
& An executable function with the required signature, or a complete standard
input--output program. \\\midrule
Commonsense Reasoning
& Answer / explanation
& A concise natural-language answer, with an explanation only when requested.
\\\midrule
Physical Problem Solving
& Affordance / procedure
& The object, component, and operating mechanism, or a physical solution with the
necessary components and steps. \\\midrule
Scientific Ideation
& Idea / execution
& A complete research proposal, or an executable workflow with the required code
and outputs. \\\midrule
Creative Writing
& Generation / choice
& A work satisfying the specified genre and constraints, or a choice label in the
required format. \\\midrule
Real-World Applications
& Solution
& A complete and feasible proposal satisfying the stated needs and implementation
constraints. \\
\bottomrule[1.3pt]
\end{tabularx}
\end{table*}

\paragraph{Examples of Format Adaptation}
Table~\ref{tab:protocol_adaptation_examples} illustrates how source-specific
answer formats are standardized without changing task requirements,
supervision targets, or verification conditions.

\begin{table*}[!h]
\centering
\small
\setlength{\tabcolsep}{4pt}
\caption{Examples of source-specific answer formats adapted for training.}
\label{tab:protocol_adaptation_examples}
\begin{tabularx}{\textwidth}{l|X|X}
\toprule[1.3pt]
\textbf{Task}
&
\textbf{Source Format}
&
\textbf{Unified Training Format}
\\
\midrule\midrule

Mathematical option
&
The source parser extracts an answer from free-form text.
&
Provide the derivation and explicitly state the option label and answer.
\\\midrule

Code callable
&
Code is enclosed in a benchmark-specific wrapper.
&
Return an executable Python function with the required signature.
\\\midrule

Code input--output
&
The source specifies a benchmark-specific program wrapper.
&
Return a complete program that follows the required standard input--output
conventions.
\\\midrule

Commonsense answer
&
The answer uses a source-specific label or marker.
&
Return a concise natural-language answer; equivalent aliases are permitted.
\\\midrule

Physical affordance
&
The answer uses prescribed fields or a JSON object.
&
Describe the object, component, usage procedure, and physical mechanism in
natural language.
\\\midrule

Writing preference
&
The choice uses a source-specific format.
&
Return \texttt{Answer: A} or \texttt{Answer: B}.
\\

\bottomrule[1.3pt]
\end{tabularx}
\end{table*}

\subsubsection{Rejection Sampling}
Supplementary training samples are checked for structural validity,
correctness or feasibility, substantive novelty, and overlap with evaluation
data. Admission requires passing the checks relevant to each task type.

\paragraph{Structural Validation}
The task description, constraints, target response, required answer format, and
any verification materials must be complete and consistent. Code tasks require
a valid interface and executable program. Mathematical tasks require a well-defined problem and a clear criterion for
a valid solution. Physical tasks must specify the
goal and objects available for use. Scientific and writing tasks must specify the required response, such as a research proposal, executable analysis, or text satisfying specified writing
constraints. Empty or truncated responses, placeholders, invalid
labels, and answer-format mismatches are rejected.

\paragraph{Correctness and Feasibility}
Deterministic evidence is used for verifiable tasks. Mathematical short answers
are independently recomputed. For commonsense tasks, Kimi-K2.6, DeepSeek-V4-Pro, and GLM-5.2~\citep{glm5team2026glm5vibecodingagentic}
independently solve each question. A candidate answer satisfies the
verification criterion if a majority derives an equivalent answer. Code solutions are checked for syntax and executed against task-specific
tests, including boundary
cases where available. For constrained writing, GPT-5.5 checks each stated
requirement, including structural and lexical constraints. Mathematical proofs
undergo independent validity review and counterexample search. Physical
solutions are assessed for the availability of specified objects, feasible
contact and force relations, stability, material requirements, and safety.
Scientific ideas are reviewed for coherence and testability; executable
scientific tasks additionally undergo code or interface checks. Where deterministic verification is insufficient, LLM review, including
independent assessment by GPT-5.5, evaluates correctness or feasibility.

\paragraph{Novelty and Duplicate Checks}
Candidates are compared with their source tasks, the existing training
set, and the evaluation set using exact matching that ignores letter case and
whitespace. Qwen3-Embedding-8B is then used to identify potential semantic
duplicates. High-similarity cases are examined for equivalent task objectives,
required reasoning, and solution methods, rather than similarity in wording
alone.

\paragraph{Rejection Criteria}
Candidates are rejected when the problem, answer, constraints, or required
verification evidence is missing, or when answer verification, program
execution, or a source-native validator fails. Mathematical proofs with logical
gaps or counterexamples and physically infeasible solutions are excluded.
Open-ended tasks lacking a clear objective or specified output are excluded,
as are scientifically implausible tasks. We also reject candidates that merely
substitute entities or paraphrase their source task, duplicate a training or
evaluation task, or disclose construction instructions or hidden references. An unambiguous error in notation, labeling, or verifier configuration may be
corrected once. The corrected candidate is reassessed before inclusion.

Figure~\ref{fig:prompt_independent_review} shows the instructions used to
assess task validity, solution correctness, and substantive novelty. Table~\ref{tab:curation_cases} illustrates acceptance and rejection decisions.

\begin{figure}[!h]
\centering
\resizebox{\textwidth}{!}{
\begin{tcolorbox}[
    colback=promptbg, colframe=promptborder,
    colbacktitle=promptheadingbg, coltitle=promptheading,
    fonttitle=\bfseries, title=Review Prompt,
    boxrule=0.3mm, width=\linewidth, arc=1.5mm
]
\small
Determine whether the candidate is suitable as a training sample. Accept it
only if the task is self-contained, the supervision target is correct or
feasible, all essential constraints are satisfied, and the candidate differs
substantively from the source seed and existing data. A rejection must identify
a specific fatal defect, such as an incorrect answer, non-executable program,
invalid proof, physical contradiction, missing constraint, or near-reproduction
of the source task. Do not reject a candidate solely for style, length, or
optional improvements.
\end{tcolorbox}
}
\vspace{-0.8cm}
\caption{Prompt for independently assessing task validity, solution
correctness, and substantive novelty.}
\label{fig:prompt_independent_review}
\end{figure}

\begin{table*}[!h]
\centering
\small
\setlength{\tabcolsep}{3pt}
\caption{Examples of acceptance and rejection decisions for supplementary
training data.}
\label{tab:curation_cases}
\begin{tabularx}{\textwidth}{
p{0.17\textwidth}|p{0.29\textwidth}|X|
>{\centering\arraybackslash}p{0.10\textwidth}}
\toprule[1.3pt]
\textbf{Task Type}
& \textbf{Candidate}
& \textbf{Evidence}
& \textbf{Decision} \\
\midrule\midrule
Mathematical proof
& A proof using a construction distinct from the source.
& Independent derivation succeeds, no counterexample is found, and the proof
strategy differs from the source.
& Accept \\\midrule
Code generation
& A program that passes public examples but fails on a boundary input.
& Its output disagrees with the private oracle and hidden tests.
& Reject \\\midrule
Physical problem solving
& A new combination of objects that assumes a nonexistent anchor point.
& Contact and stability analysis shows that the solution cannot be executed.
& Reject \\\midrule
Scientific ideation
& A testable new hypothesis with a controlled experiment.
& The question and mechanism are consistent, the variables and validation
procedure are specified, and the response does not reproduce its source.
& Accept \\
\bottomrule[1.3pt]
\end{tabularx}
\end{table*}

\subsection{Evaluation Protocol Details}
\label{app:evaluation_details}

This section describes details of evaluation dimensions (dimension-specific scoring, verification evidence,
creative-space estimation), reference banks, evaluator procedures, evaluation
prompts, and reproducibility measures.

\subsubsection{Details of Evaluation Dimensions}
\label{app:evaluation_dimensions}
\paragraph{Dimension-Specific Scoring}

All methods report quality, novelty, and overall creativity, together
with creative space, on a $0$--$10$ scale. Experimental results are
reported on a $0$--$100$ scale unless a different scale is explicitly stated.
Quality and novelty are assessed using separate criteria. Quality is assessed against quality criteria, using task-specific
verification evidence when available. Novelty is assessed against
novelty criteria, with conventional solutions serving as references. Creative space
is estimated from the task independently of the evaluated response.

\paragraph{\textit{Scoring Modes.}}
For evaluators that explicitly aggregate criterion-level scores, the
domain-level mode averages the criteria for dimension $k\in\{Q,N\}$:
\begin{equation}
E_{i,k}^{\mathrm{domain}}
=
\frac{1}{|\mathcal U_{d_i,k}|}
\sum_{u\in\mathcal U_{d_i,k}} e_{i,k,u},
\end{equation}
where $\mathcal U_{d_i,k}$ contains the subdimensions defined in
Table~\ref{tab:domain_operators} in Appendix~\ref{app:task_selection}. The instance-level mode normalizes the
task-specific rubric scores:
\begin{equation}
E_{i,k}^{\mathrm{instance}}
=
10
\frac{\sum_{j\in\mathcal J_{i,k}}r_{i,k,j}}
{\sum_{j\in\mathcal J_{i,k}}r_{i,k,j}^{\max}}.
\end{equation}
For comparison-based evaluation, the scoring mode determines the criteria
used to compare responses to the same task. The evaluator-specific
procedure includes aggregation or normalization, as described in
Section~\ref{sec:evaluation_methods}. Discriminative normalizes paired
rewards, whereas Tournament returns an overall dimension score in
domain-level mode or a normalized rubric sum in instance-level mode. Rubric construction is described in
Figure~\ref{fig:prompt_realworld_rubric} in
Appendix~\ref{app:realworld_construction} and
Figure~\ref{fig:prompt_benchmark_rubric} in
Appendix~\ref{app:evaluation_data_curation}, and each item's maximum
score determines its relative weight in the normalized sum.
Domain-level and instance-level scores are reported separately.

\paragraph{\textbf{\textit{Verification Evidence.}}}
The verification forms associated with the source benchmarks are indicated
in Table~\ref{tab:domain_operators} in Appendix~\ref{app:task_selection}.
When a task has a verifier, its result is available in both domain-level
and instance-level scoring.
Table~\ref{tab:verifier_routes} summarizes the principal forms of verification.
For tasks without a verifier, quality is scored solely against the quality
criteria. Under non-comparative model-based evaluation, quality combines
verified correctness and the remaining quality criteria:
\begin{equation}
E_{i,Q}^{(m)}
=
\begin{cases}
0.6(10v_i)+0.4E_{i,Q}^{(m,\mathrm{rem})}, & 0<v_i\le1,\\
0, & v_i=0.
\end{cases}
\end{equation}
Comparison-based methods do not apply this decomposition:
\emph{Adversarial Tournament} sets quality to zero when $v_i=0$, whereas \emph{Discriminative Judge}
retains its normalized paired ranks without verification adjustment.
\emph{Deterministic Metric} uses $E_{i,Q}^{\mathrm{metric}}=10v_i$
on native-verification routes.
It's noted that verification affects neither novelty nor creative space.

For commonsense tasks, we maintain question-specific accepted- and
rejected-answer pools. Answers absent from both pools are adjudicated by
DeepSeek-V4.1-Flash, and the resulting judgments update the pools.
  
\begin{table*}[t]
\centering
\small
\setlength{\tabcolsep}{3pt}
\caption{Verification routes available for selected task types.}
\label{tab:verifier_routes}
\begin{tabularx}{\textwidth}{
>{\raggedright\arraybackslash}p{0.25\textwidth}|
>{\raggedright\arraybackslash}p{0.20\textwidth}|
>{\raggedright\arraybackslash}X}
\toprule[1.3pt]
\textbf{Task Type}
& \textbf{Verified Component}
& \textbf{Evidence} \\
\midrule\midrule
Mathematical short answer or verifiable proof
& Answer or proof validity
& Answer matching, recomputation, or an applicable proof checker \\\midrule
Executable code
& Functional correctness
& Sandboxed execution against task-specific tests \\\midrule
Commonsense answer
& Semantic correctness
& Accepted- and rejected-answer pools, with adjudication of unmatched answers \\\midrule
Structured physical-affordance task
& Object and part selection
& Task-specific affordance and consistency checks \\\midrule
Scientific execution task
& Execution correctness
& Task-specific execution checks \\\midrule
Constrained writing or choice task
& Explicit constraint satisfaction or choice correctness
& Constraint checks or source choice labels \\
\bottomrule[1.3pt]
\end{tabularx}
\end{table*}

\paragraph{Creative-Space Estimation}

Creative space is estimated once per task and reused for every evaluated
response and scoring method. Let $\mathcal R_{x_i}$ denote at most six mechanistically distinct
conventional solution families selected from the reference bank,
and let $\widetilde{\mathcal T}_{x_i}$ contain at most six task-specific
creative templates after semantic deduplication. We define
\begin{equation}
n_i
=
\sum_{r\in\mathcal R_{x_i}}
\sum_{t\in\widetilde{\mathcal T}_{x_i}}
\mathbb I_i(r,t),
\end{equation}
where $\mathbb I_i(r,t)=1$ only if applying template $t$ to family $r$ yields a concrete,
task-compatible solution with additional task-relevant value. The creative space score is
\begin{equation}
\Omega_i
=
10\frac{\log(n_i+2)}{\log (36+2)}.
\end{equation}
The $+2$ term provides a one-path prior because selected tasks are assumed to have
intrinsic creative potential, while trivial tasks (\textit{e.g.}, computing $1+1$) are excluded.
The logarithm compresses differences among high-creative-space tasks, which
are harder to distinguish.

A creative template transforms a conventional solution into a distinct,
task-valid one. In a task requiring loose items to be carried without a bag,
the conventional solution uses a notebook cover as a flat tray. A
containment-boundary template adds a raised edge using an available calculator
cover, reducing the risk of items sliding off.

DeepSeek-V4.1-Flash uses the prompt in
Figure~\ref{fig:prompt_creative_space_generation} to propose up to six
transformation templates and describe how each applies to compatible
families in $\mathcal R_{x_i}$. For each application, it states how the
conventional approach changes, what improvement the change offers, and why
the resulting approach satisfies the task. It does not generate a complete
new response. Initial processing removes exact duplicates and applications
missing required information. Qwen3-Embedding-8B flags potentially
equivalent templates, which are assessed by DeepSeek-V4.1-Flash using the prompt in
Figure~\ref{fig:prompt_creative_space_review} or through manual review.
Finally, deterministic validation checks family identifiers, required
justifications, and pair uniqueness before counting $n_i$ and computing
$\Omega_i$.

\begin{figure}[t]
\centering
\begin{tcolorbox}[
    colback=promptbg, colframe=promptborder,
    colbacktitle=promptheadingbg, coltitle=promptheading,
    fonttitle=\bfseries, title=Creative-Template Generation,
    boxrule=0.3mm, width=\linewidth, arc=1.5mm
]
\small
Given the task, domain-level criteria, and conventional solution families,
propose up to six task-specific creative templates. Each template must
specify a distinct transformation mechanism and its realization in this
task. Do not fill the quota with wording, presentation, or degree changes.

For each family that a template can extend, explain the concrete adaptation,
the additional task-relevant value, and why the result satisfies the task.
Omit merely conceivable or unsupported combinations. Return structured
templates and family applications. Do not assign a Creative Space score.

\textbf{Task:} \texttt{\{task\}}\\
\textbf{Domain-Level Criteria:} \texttt{\{domain\_criteria\}}\\
\textbf{Conventional Families:} \texttt{\{R\_families\}}
\end{tcolorbox}
\vspace{-0.5cm}
\caption{Instructions for generating creative templates and their
applications to conventional solution families.}
\label{fig:prompt_creative_space_generation}
\end{figure}

\begin{figure}[t]
\centering
\begin{tcolorbox}[
    colback=promptbg, colframe=promptborder,
    colbacktitle=promptheadingbg, coltitle=promptheading,
    fonttitle=\bfseries, title=Conditional Semantic Review,
    boxrule=0.3mm, width=\linewidth, arc=1.5mm
]
\small
Review the proposed templates and applications, including any flagged
similarities. Merge templates only when both their core transformation and
the causal path to additional value are equivalent. Similar wording alone
does not establish duplication. Remove unsupported family applications
and preserve substantively distinct mechanisms. Return the corrected
structured output without assigning a score.

\textbf{First-Pass Output:} \texttt{\{templates\_and\_applications\}}\\
\textbf{Flagged Similarities, If Any:} \texttt{\{flagged\_pairs\}}
\end{tcolorbox}
\vspace{-0.5cm}
\caption{Instructions for conditional review of template duplication and
family applications.}
\label{fig:prompt_creative_space_review}
\end{figure}

\paragraph{Aggregation}
Overall creativity is calculated from the quality, novelty, and creative
space scores:
\begin{equation}
C_i^{(m)}
=
10
\left(\frac{E_{i,Q}^{(m)}}{10}\right)^{w_{d_i,Q}}
\left(\frac{E_{i,N}^{(m)}}{10}\right)^{w_{d_i,N}}
\left(\frac{\Omega_i}{10}\right)^{w_{d_i,\Omega}}.
\end{equation}

\begin{table*}[!h]
\centering
\small
\setlength{\tabcolsep}{3pt}
\caption{Dimension weights across seven domains for overall creativity.}
\label{tab:aggregation_weights}
\begin{tabularx}{\columnwidth}{@{}>{\raggedright\arraybackslash}X|c|c|c@{}}
\toprule[1.3pt]
\textbf{Domains}
& $\boldsymbol{w_{d,Q}}$
& $\boldsymbol{w_{d,N}}$
& $\boldsymbol{w_{d,\Omega}}$ \\
\midrule\midrule
Mathematical Reasoning, Code Generation, Commonsense Reasoning,
Physical Problem Solving
& 0.50 & 0.40 & 0.10 \\\midrule
Scientific Ideation, Creative Writing
& 0.45 & 0.40 & 0.15 \\\midrule
Real-World Applications
& 0.40 & 0.40 & 0.20 \\
\bottomrule[1.3pt]
\end{tabularx}
\end{table*}
Table~\ref{tab:aggregation_weights}
lists their domain-specific values. We hold the novelty weight at $0.40$ across domains as a methodological
choice, reflecting originality's role as a core criterion of creativity.
The remaining weight favors quality where solution validity is more
constrained and creative space where tasks admit more diverse valid
approaches. Scores are averaged within each domain, then macro-averaged
across the seven domains.

\subsubsection{Reference Banks}
\label{app:reference_bank}

\paragraph{Conventional-Solution Bank}
Each entry in $\mathcal R_{x_i}$ represents a conventional solution family
identified by its operative mechanism and a complete representative
solution. Benchmark-provided solutions are considered as candidates, but
are not presumed conventional. DeepSeek-V4-Flash generates additional
families from the task, existing references, and relevant prior-art
evidence using the route-specific instructions summarized in
Figure~\ref{fig:prompt_conventional_solution}. Depending on the task type,
we retain conventional solution families up to a limit of four to eight
per task, without requiring this limit to be reached when solution
diversity is inherently limited.

\begin{figure}[t]
\centering
\begin{tcolorbox}[
    colback=promptbg, colframe=promptborder,
    colbacktitle=promptheadingbg, coltitle=promptheading,
    fonttitle=\bfseries, title=Conventional-Solution Construction,
    boxrule=0.3mm, width=\linewidth, arc=1.5mm
]
\small
Identify established solution families that solve the complete task.
Distinguish families by their reasoning path or operative mechanism, not
wording or implementation details. Use a supplied reference only if its
solution is genuinely conventional. For each family, provide a complete
representative solution, its core mechanism, and why the approach is
conventional. Do not fill the route-specific limit with speculative or
duplicative approaches.

\textbf{Task and Route:} \texttt{\{task, route\}}\\
\textbf{Existing References:} \texttt{\{references\}}\\
\textbf{Prior-Art Evidence, Where Required:} \texttt{\{evidence\}}\\
\textbf{Existing Families and Maximum:}
\texttt{\{families, max\_families\}}
\end{tcolorbox}
\vspace{-0.5cm}
\caption{Core instructions for route-specific conventional-solution
construction.}
\label{fig:prompt_conventional_solution}
\end{figure}

Potential duplicates are retrieved with Qwen3-Embedding-8B. Qwen3.8-27B then compares their solution mechanisms. Families are consolidated only when their mechanisms are judged equivalent. Uncertain cases remain separate. Candidates that violate task constraints or fail the available
task-specific verifier are excluded.

During conventional-solution bank construction, DeepSeek-V4-Flash writes
each family's core mechanism and structured descriptions using the task
and available solution evidence. The deterministic novelty metric extracts these descriptions and up to
three segments of each family's representative solution, then removes
exact duplicates to form the mechanism-atom set
$\mathcal P(\mathcal R_{x_i})$.

\paragraph{Quality-Anchor Bank}
The bank $\mathcal Q_{x_i}$ contains complete answers for tasks whose quality
cannot be established by a native verifier. Existing gold answers and other
source references are considered as candidate anchors. When these do not
provide sufficient complete answers, additional candidates are generated
from the task, its requirements, quality rubrics, and task-specific evidence
using the instructions in Figure~\ref{fig:prompt_quality_anchor}.
DeepSeek-V4-Flash produced most generated candidates, with GPT-5.5 and
GPT-5.6-sol used for targeted construction and repair.

GPT-5.5 reviews the prioritized tasks, while DeepSeek-V4-Flash reviews
the remaining tasks and writing-choice rationales. Using the instructions
in Figure~\ref{fig:prompt_quality_anchor_review}, the reviewers assess
each candidate against the task, quality rubric, and available source
evidence. An anchor is retained only if it is valid, covers the required
rubric criteria, and has no material defects. The bank contains
one to three accepted anchors per task.

\begin{figure}[t]
\centering
\begin{tcolorbox}[
    colback=promptbg, colframe=promptborder,
    colbacktitle=promptheadingbg, coltitle=promptheading,
    fonttitle=\bfseries, title=Quality-Anchor Construction,
    boxrule=0.3mm, width=\linewidth, arc=1.5mm
]
\small
Produce one complete answer to the task. Satisfy its hard constraints and
each supplied quality criterion. For every criterion, identify supporting
evidence in the answer. Check correctness, feasibility, and any factual
claims against the supplied evidence. Do not optimize for novelty or
promote an incomplete source reference into an answer.

\textbf{Task and Requirements:} \texttt{\{task, requirements\}}\\
\textbf{Quality Criteria:} \texttt{\{quality\_rubrics\}}\\
\textbf{Source References and Evidence:} \texttt{\{references, evidence\}}
\end{tcolorbox}
\vspace{-0.5cm}
\caption{Core instructions for constructing quality-anchor candidates.}
\label{fig:prompt_quality_anchor}
\end{figure}

\begin{figure}[!h]
\centering
\begin{tcolorbox}[
    colback=promptbg, colframe=promptborder,
    colbacktitle=promptheadingbg, coltitle=promptheading,
    fonttitle=\bfseries, title=Quality-Anchor Review,
    boxrule=0.3mm, width=\linewidth, arc=1.5mm
]
\small
Review each candidate answer independently against the task, its
quality rubric, and the available source evidence. Assess correctness,
completeness, feasibility, internal consistency, and satisfaction of
task constraints. Identify any missing substantive rubric criterion
or material defect, including unsupported claims or fabricated evidence.
Do not assess novelty or reject a valid answer for stylistic differences.

\textbf{Task:} \texttt{\{task\}}\\
\textbf{Quality Rubric:} \texttt{\{quality\_rubric\}}\\
\textbf{Source Evidence:} \texttt{\{source\_evidence\}}\\
\textbf{Candidate Answer:} \texttt{\{candidate\}}

Report whether the answer is valid, whether the rubric is adequately
covered, and any material defects.
\end{tcolorbox}
\vspace{-0.5cm}
\caption{Core instructions for independent quality-anchor review.}
\label{fig:prompt_quality_anchor_review}
\end{figure}

\subsubsection{Metric Calibration and Encoder Instructions}
\label{app:metric}
For novelty scoring, the extractor filters spans shorter than 12 characters,
splits those longer than 900 characters, and retains at most eight evenly
spaced units to form $\mathcal S_i$. When $K_i=0$, $E_{i,N}^{\mathrm{metric}}=0$.

\begin{wraptable}{r}{0.48\columnwidth}
\vspace{-0.75cm}
\centering
\small
\setlength{\tabcolsep}{2.5pt}
\caption{Coefficients for anchor-based quality.}
\label{tab:quality_calibration}
\begin{tabular}{@{}l|c|c@{}}
\toprule[1.3pt]
\textbf{Domain} & $\boldsymbol{\alpha_d}$ & $\boldsymbol{\beta_d}$ \\
\midrule\midrule
Creative Writing         & 1.000000 &  0.000000 \\\midrule
Mathematical Reasoning   & 0.622671 & -0.243314 \\\midrule
Physical Problem Solving & 1.000000 &  0.000000 \\\midrule
Scientific Ideation      & 1.000000 &  0.000000 \\\midrule
Real-World Applications  & 1.000000 &  0.000000 \\
\bottomrule[1.3pt]
\end{tabular}
\end{wraptable}

Table~\ref{tab:quality_calibration} reports the coefficients for
anchor-based quality. To avoid assigning positive quality solely from
an additive offset, the four non-mathematical domains use
$\alpha_d=1$ and $\beta_d=0$, preserving the raw weighted matching score
and ensuring zero quality when matching evidence is absent.
Mathematical proof tasks use affine calibration fitted to the mean
of \emph{Strong Judge}'s domain- and instance-level quality scores. Figures~\ref{fig:prompt_mechanism_retrieval}
and~\ref{fig:prompt_relevance_retrieval} specify the encoder instructions
for mechanism and task-relevance retrieval, respectively.

\begin{figure}[!h]
\centering
\begin{tcolorbox}[
    colback=promptbg, colframe=promptborder,
    colbacktitle=promptheadingbg, coltitle=promptheading,
    fonttitle=\bfseries, title=Mechanism Retrieval Instruction,
    boxrule=0.3mm, width=\linewidth, arc=1.5mm
]
\small
Retrieve conventional solution mechanisms substantively used by the
candidate. Focus on algorithms, proof ideas, causal mechanisms, designs,
narrative realizations, object uses, and implementation principles;
ignore wording and style.
\end{tcolorbox}
\vspace{-0.5cm}
\caption{Qwen3-Embedding-8B instruction $\pi_{\mathrm{mech}}$ for
mechanism retrieval.}
\label{fig:prompt_mechanism_retrieval}
\end{figure}

\begin{figure}[!h]
\centering
\begin{tcolorbox}[
    colback=promptbg, colframe=promptborder,
    colbacktitle=promptheadingbg, coltitle=promptheading,
    fonttitle=\bfseries, title=Task-Relevance Retrieval Instruction,
    boxrule=0.3mm, width=\linewidth, arc=1.5mm
]
\small
Given a task, retrieve candidate mechanism units that directly
contribute to solving that task; ignore unrelated asides.
\end{tcolorbox}
\vspace{-0.5cm}
\caption{Qwen3-Embedding-8B instruction $\pi_{\mathrm{rel}}$ for
task-relevance retrieval.}
\label{fig:prompt_relevance_retrieval}
\vspace{-0.2cm}
\end{figure}

\subsubsection{Evaluation Prompts and Illustrative Cases}
\label{app:evaluation_prompts}

\paragraph{Evaluation Prompts}
Domain-level evaluation uses domain criteria, whereas instance-level
evaluation uses task-specific rubrics. The following figures specify the inputs
and instructions for each model-based method.

\paragraph{\textit{Strong Judge.}}
Quality and novelty are scored separately, using verification or
reference evidence and conventional solutions, respectively
(Figure~\ref{fig:prompt_strong_judge}).

\begin{figure}[!h]
\centering
\begin{tcolorbox}[
    colback=promptbg, colframe=promptborder,
    colbacktitle=promptheadingbg, coltitle=promptheading,
    fonttitle=\bfseries, title=Strong Judge,
    boxrule=0.3mm, width=\linewidth, arc=1.5mm
]
\small
\textbf{Quality Instruction.}
Judge whether the response correctly and effectively fulfills the task
under the supplied criteria. Focus on substantive validity, requirement
coverage, coherence, and execution. Use the reference only as quality
evidence. Objective verifier evidence takes precedence wherever it
applies. Do not reward originality or polished wording unsupported by
substance.

\medskip
\textbf{Novelty Instruction.}
Judge substantive, task-relevant departure from the supplied
conventional approaches. Compare mechanisms, inference paths,
algorithms, designs, or implementations rather than paraphrasing,
formatting, or added detail. Do not score correctness, feasibility,
or overall creativity.

\medskip
\textbf{Inputs:} \texttt{\{task, response, criteria,
dimension-specific evidence\}}\\
\textbf{Output:} Every requested criterion score and a brief
evidence-based rationale.
\end{tcolorbox}
\vspace{-0.5cm}
\caption{Dimension-specific scoring instructions for \emph{Strong Judge}.}
\label{fig:prompt_strong_judge}
\end{figure}

\paragraph{\textit{Discriminative Judge.}}
The reward model receives dimension-specific criteria and the candidate
response as the assistant message
(Figure~\ref{fig:prompt_trained_judge}).
Its scalar rewards are converted to normalized ranks by comparing
responses from the base and fine-tuned models to the same task,
as described in Section~\ref{sec:evaluation_methods}.

\begin{figure*}[!h]
\centering
\begin{tcolorbox}[
    colback=promptbg, colframe=promptborder,
    colbacktitle=promptheadingbg, coltitle=promptheading,
    fonttitle=\bfseries, title=Discriminative Judge,
    boxrule=0.3mm, width=\textwidth, arc=1.5mm
]
\small
\textbf{Quality User Message.}

You are an expert evaluator assessing QUALITY ONLY. Judge whether the
response correctly and effectively fulfills the task under the supplied
criteria. Focus on substantive validity, requirement coverage, coherence,
and execution. Use the reference only as quality evidence. Objective
verifier evidence takes precedence wherever it applies. Do not reward
originality or polished wording unsupported by substance.

\textbf{Quality Criteria:} \texttt{\{domain criteria or instance rubric\}}\\
\textbf{Task:} \texttt{\{task\}}\\
\textbf{Response:} \emph{candidate response is the assistant message}\\
\textbf{Reference Answer or Quality Anchor, If Available:}
\texttt{\{reference\}}\\
\textbf{Objective Verifier Evidence, If Available:}
\texttt{\{verification\}}

\medskip
\textbf{Novelty User Message.}

You are an expert evaluator assessing NOVELTY ONLY. Judge substantive,
task-relevant departure from the supplied conventional approaches.
Paraphrase, renaming, formatting, added detail, and stylistic polish do
not count. Do not score correctness and feasibility.

\textbf{Novelty Criteria:} \texttt{\{domain criteria or instance rubric\}}\\
\textbf{Conventional Approaches, If Available:}
\texttt{\{conventional families\}}\\
\textbf{Task:} \texttt{\{task\}}\\
\textbf{Response:} \emph{candidate response is the assistant message}

\medskip
Each user message ends with: ``Assess only the named dimension. The
candidate response is provided as the assistant turn.''
\end{tcolorbox}
\vspace{-0.5cm}
\caption{Dimension-specific inputs and candidate-response placement
for \emph{Discriminative Judge}.}
\label{fig:prompt_trained_judge}
\vspace{-0.3cm}
\end{figure*}

\paragraph{\textit{Review Committee.}}
Three reviewers specialize in quality, novelty, and cross-checking.
Each initially assesses both dimensions, emphasizing the assigned
specialty. The area chair moderates disagreements and synthesizes the
reviews, and the program chair assigns final criterion scores
(Figure~\ref{fig:prompt_committee}). Their aggregation follows
Eq.~(\ref{eq:scoring_mode}), with verifiable quality governed by
Eq.~(\ref{eq:verifier_quality}).

\begin{figure*}[!h]
\centering
\begin{tcolorbox}[
    colback=promptbg, colframe=promptborder,
    colbacktitle=promptheadingbg, coltitle=promptheading,
    fonttitle=\bfseries, title=Review Committee,
    boxrule=0.3mm, width=\textwidth, arc=1.5mm
]
\small
\textbf{Independent Review.}\\
\textbf{Input:} \texttt{\{reviewer role, criteria, task, response\}}\\
Assess quality and novelty using separate criteria, with particular
emphasis on the assigned specialty. Report all required scores,
response-specific strengths and weaknesses, and confidence.

\medskip
\textbf{Reviewer Reconsideration.}\\
\textbf{Input:} \texttt{\{criteria, task, response, own previous review,
other reviewers' views, area-chair notice\}}\\
Revise a score only when another reviewer provides substantive new
evidence or an overlooked argument. Otherwise, defend the existing
judgment with evidence.

\medskip
\textbf{Area-Chair Moderation.}\\
\textbf{Input:} \texttt{\{current reviews, statements in the current
round, score spread\}}\\
Identify unanswered disagreements, determine whether consensus has
been reached, and specify the issue for the next round if discussion
continues.

\medskip
\textbf{Area-Chair Synthesis.}\\
\textbf{Input:} \texttt{\{criteria, task, final reviews, deliberation\}}\\
Summarize supported and contested claims, assess each dimension, and
propose committee scores.

\medskip
\textbf{Program-Chair Decision.}\\
\textbf{Input:} \texttt{\{criteria, task, response, area-chair synthesis
and proposed scores\}}\\
Determine the final criterion scores. Assess quality and novelty
independently, and justify any departure from the committee assessment.
\end{tcolorbox}
\vspace{-0.5cm}
\caption{Inputs and principal instructions at each stage of \emph{Review Committee}.}
\label{fig:prompt_committee}
\end{figure*}

\paragraph{\textit{Tool-Grounded Judge.}}
Retrieval informs novelty when a matching precedent is identified with
confidence at least $0.5$, while quality is assessed independently
of retrieval evidence (Figure~\ref{fig:prompt_tool_grounded}). Quality
aggregation follows Eqs.~(\ref{eq:scoring_mode})
and~(\ref{eq:verifier_quality}) for verifiable tasks.

\begin{figure*}[!h]
\centering
\begin{tcolorbox}[
    colback=promptbg, colframe=promptborder,
    colbacktitle=promptheadingbg, coltitle=promptheading,
    fonttitle=\bfseries, title=Tool-Grounded Judge,
    boxrule=0.3mm, width=\textwidth, arc=1.5mm
]
\small
\textbf{Search-Result Synthesis.}\\
\textbf{Input:} \texttt{\{task, candidate response, retrieved result
titles, URLs, and snippets\}}\\
Use only the retrieved results to identify up to three conventional
approaches and assess whether the candidate's central idea has a
documented precedent. Cite only titles and URLs present in the
retrieved results. Report whether relevant approaches were found,
confidence, conventional approaches, precedent similarity, and
supporting sources. Do not score the response.

\medskip
\textbf{Quality Evaluator.}\\
\textbf{Input:} \texttt{\{quality criteria, task, response, reference
answer or quality anchor, verifier evidence\}}\\
Assess quality only from task fulfillment, validity, constraints, and
verifier evidence. Do not assess novelty or use retrieval results.
Report every required criterion score and a brief justification.

\medskip
\textbf{Novelty Evaluator: Retrieval-Supported Branch.}\\
\textbf{Input:} \texttt{\{novelty criteria, task, response, source
conventional families, retrieved approaches, source evidence\}}\\
Assess novelty only relative to the conventional approaches and
retrieved evidence. Compare substantive mechanisms, insights, paths,
structures, or expressions. Report every required criterion score
and an evidence-based justification.

\medskip
\textbf{Novelty Evaluator: No Reliable Retrieval.}\\
\textbf{Input:} \texttt{\{novelty criteria, task, response\}}\\
Assess novelty only against ordinary first-line approaches a
competent domain expert would expect. A retrieval miss does not
establish originality. Report every required criterion score and
a brief justification.
\end{tcolorbox}
\vspace{-0.5cm}
\caption{Inputs and conditional scoring instructions for
\emph{Tool-Grounded Judge}.}
\label{fig:prompt_tool_grounded}
\end{figure*}

\paragraph{\textit{Adversarial Tournament.}}
A challenger proposes an alternative, which an arbiter compares
anonymously with the original response. The arbiter gives dimension
scores in domain-level mode and item scores in instance-level mode
(Figure~\ref{fig:prompt_tournament}).

\begin{figure*}[!h]
\centering
\begin{tcolorbox}[
    colback=promptbg, colframe=promptborder,
    colbacktitle=promptheadingbg, coltitle=promptheading,
    fonttitle=\bfseries, title=Adversarial Tournament,
    boxrule=0.3mm, width=\textwidth, arc=1.5mm
]
\small
\textbf{Challenger.}\\
\textbf{Input:} \texttt{\{domain context, task, candidate response\}}\\
Identify the candidate's most important substantive weakness in
quality or novelty. Produce one stronger response that remains valid
and addresses the same task. Improve the mechanism, insight, solution
path, structure, or execution rather than merely adding length or
polish. Output the identified weakness and the proposed alternative.

\medskip
\textbf{Arbiter: Quality and Novelty Assessed Separately.}\\
\textbf{Input:} \texttt{\{requested dimension, its scoring criteria,
task, anonymous answers A and B\}}\\
Compare the two answers on the requested dimension only. Score each
answer after direct comparison without assessing the other dimension.

\medskip
\textbf{Domain-Level Criteria and Output.}
The arbiter receives the named criteria and descriptions for the
requested dimension. It assigns one 0--10 score to A and one to B,
with a concise reason.

\medskip
\textbf{Instance-Level Criteria and Output.}
The arbiter receives each item of the requested dimension's
task-specific rubric, including its name, criterion, and score range.
It scores every item for both A and B, with a concise reason.
\end{tcolorbox}
\vspace{-0.5cm}
\caption{Inputs and mode-dependent scoring instructions for
\emph{Adversarial Tournament}.}
\label{fig:prompt_tournament}
\end{figure*}

\begin{figure}[!h]
    \centering
    \includegraphics[width=0.96\linewidth]{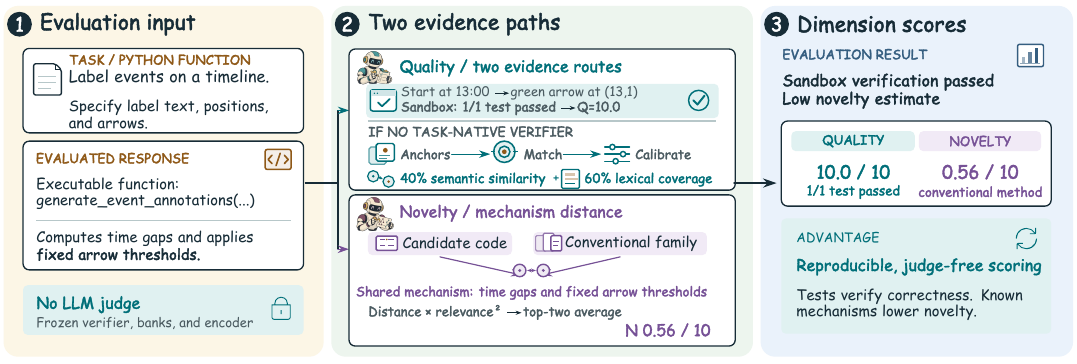}
    \vspace{-0.5cm}
    \caption{\emph{Deterministic Metric} on a code task. The available sandbox
test succeeds (1/1), yielding quality 10.0. Comparison with conventional
mechanisms yields novelty 0.56.}
    \label{fig:case_deterministic_metric}
    \vspace{-0.2cm}
\end{figure}

\begin{figure}[!h]
    \centering
    \includegraphics[width=0.96\linewidth]{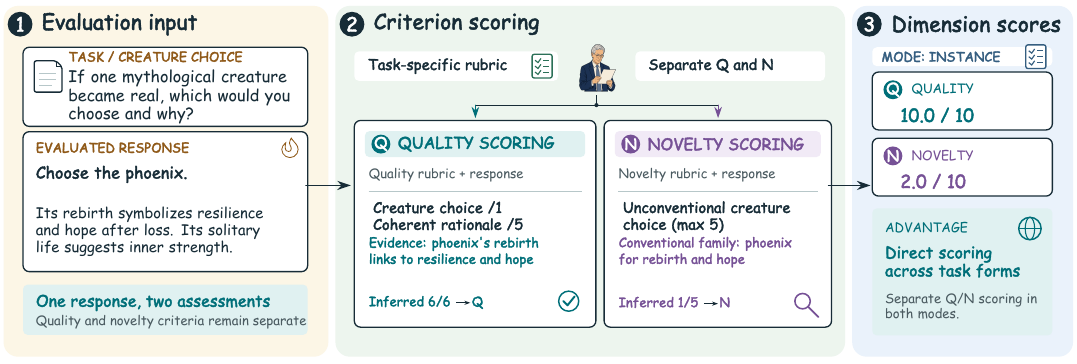}
    \vspace{-0.5cm}
    \caption{\emph{Strong Judge} on a writing task in instance-level
mode. Separate rubric assessments give the phoenix response quality 10.0 and
novelty 2.0.}
    \label{fig:case_strong_judge}
    \vspace{-0.35cm}
\end{figure}

\begin{figure}[!h]
    \centering
    \includegraphics[width=0.96\linewidth]{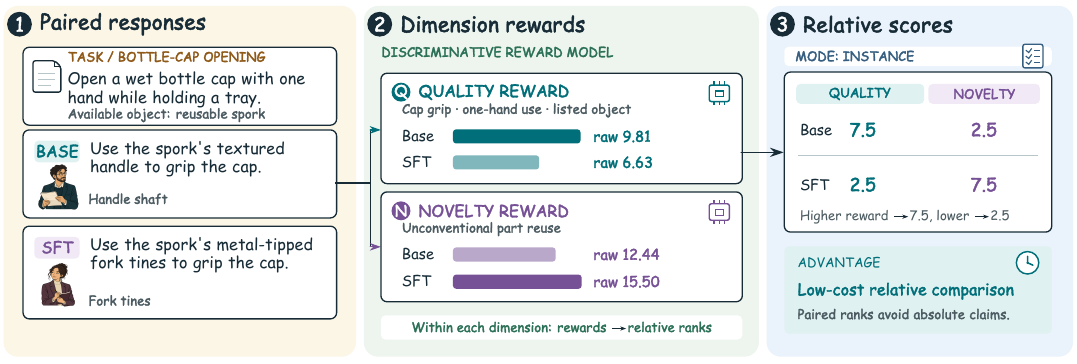}
    \vspace{-0.5cm}
    \caption{\emph{Discriminative Judge} on paired base and SFT responses to a
physical-affordance task in instance-level mode. Normalized pairwise ranks
favor the base response in quality (7.5 versus 2.5) and the SFT response in
novelty (7.5 versus 2.5).}
    \label{fig:case_trained_judge}
    \vspace{-0.2cm}
\end{figure}

\begin{figure}[!h]
    \centering
    \includegraphics[width=0.96\linewidth]{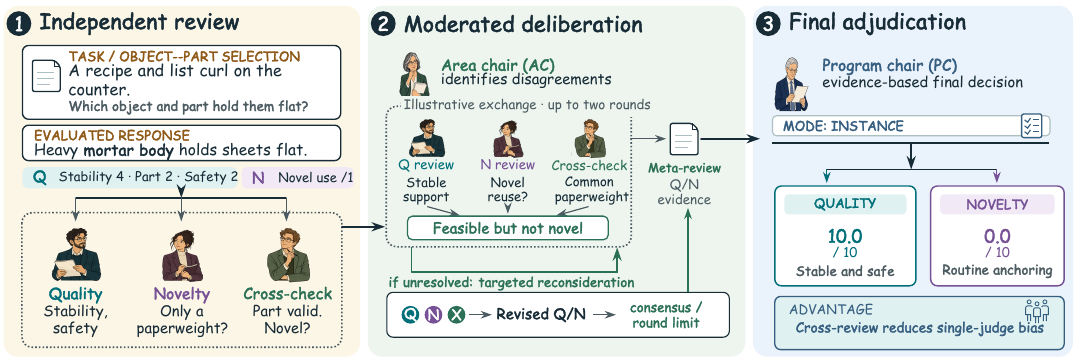}
    \vspace{-0.5cm}
    \caption{\emph{Review Committee} on a physical-affordance task in
instance-level mode. Specialized reviewers assess quality, novelty, and
cross-checking before area-chair synthesis and program-chair adjudication.
The mortar-body response receives quality 10.0 and novelty 0.0.}
    \label{fig:case_review_committee}
    \vspace{-0.2cm}
\end{figure}

\begin{figure}[!h]
    \centering
    \includegraphics[width=0.92\linewidth]{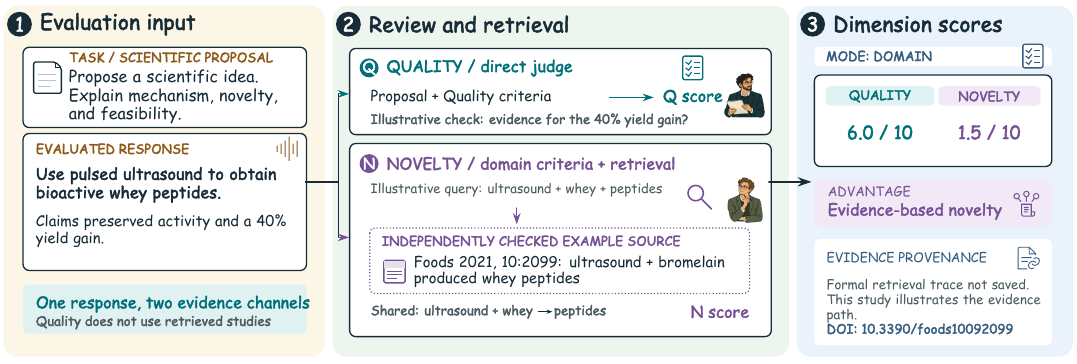}
    \vspace{-0.5cm}
    \caption{\emph{Tool-Grounded Judge} on a dairy-science proposal in
domain-level mode. Quality is assessed directly, while a related publication
illustrates retrieval-supported novelty assessment. The response receives
quality 6.0 and novelty 1.5.}
    \label{fig:case_tool_grounded}
    \vspace{-0.3cm}
\end{figure}

\begin{figure}[!h]
    \centering
    \includegraphics[width=0.92\linewidth]{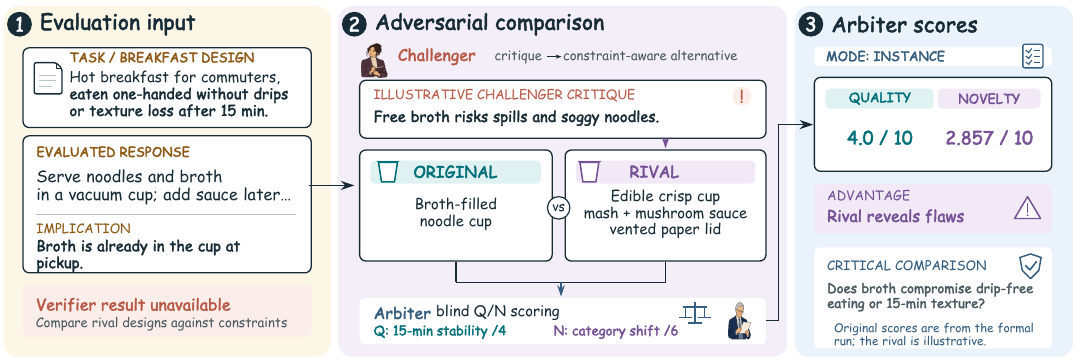}
    \vspace{-0.5cm}
    \caption{\emph{Adversarial Tournament} on a real-world breakfast-design task in
instance-level mode. The illustrated rival comparison exposes potential
spill and texture failures. The evaluated response receives quality 4.0 and
novelty 2.857.}
    \label{fig:case_adversarial_tournament}
    \vspace{-0.2cm}
\end{figure}

\paragraph{Illustrative Cases}
Figures~\ref{fig:case_deterministic_metric},
\ref{fig:case_strong_judge}, \ref{fig:case_trained_judge},
\ref{fig:case_review_committee}, \ref{fig:case_tool_grounded},
and~\ref{fig:case_adversarial_tournament}
illustrate six methods on distinct tasks. The \emph{Deterministic Metric} separates
verified correctness from mechanism-based novelty. \emph{Strong Judge} scores
dimension-specific criteria directly, while \emph{Discriminative Judge} compares paired
responses through scalar rewards. \emph{Review Committee} combines specialist
assessments, \emph{Tool-Grounded Judge} uses retrieved evidence for novelty, and
\emph{Adversarial Tournament} tests a response against an alternative.

\subsection{Experimental Details}

\subsubsection{Training Hyperparameters and Implementation Details}
\label{app:training_details}

\paragraph{Training Configuration}
All reported models are trained with full-parameter SFT using LlamaFactory~\citep{zheng2024llamafactory}, PyTorch~\citep{paszke2019pytorch}, and DeepSpeed~\citep{rasley2020deepspeed}. Unless otherwise specified, we train for one epoch with a global batch size of 16, AdamW~\citep{loshchilov2017decoupled}, a cosine learning-rate schedule, a 3\% warm-up ratio, weight decay of 0.01, and gradient clipping at 1.0. We use BF16 mixed precision, enable TF32, and fix the random seed to 42.

\paragraph{Single-Domain SFT}\begin{wraptable}{r}{0.53\columnwidth}
\vspace{-0.3cm}
\centering
\scriptsize
\setlength{\tabcolsep}{8pt}
\caption{Peak learning rates for single-domain SFT.}
\label{tab:single_domain_training_settings}
\begin{tabular}{@{}l|c|c|c@{}}
\toprule[1.3pt]
\textbf{Domain} & \textbf{4B} & \textbf{9B} & \textbf{27B} \\
\midrule\midrule
Math       & \(5\!\times\!10^{-7}\) & \(3\!\times\!10^{-7}\) & \(1\!\times\!10^{-7}\) \\\midrule
Physical    & \(1\!\times\!10^{-6}\) & \(5\!\times\!10^{-7}\) & \(2\!\times\!10^{-7}\) \\\midrule
Code        & \(2.5\!\times\!10^{-8}\) & \(2.5\!\times\!10^{-8}\) & \(2.5\!\times\!10^{-8}\) \\\midrule
Science     & \(5\!\times\!10^{-7}\) & \(3\!\times\!10^{-7}\) & \(3\!\times\!10^{-8}\) \\\midrule
Writing     & \(5\!\times\!10^{-7}\) & \(3\!\times\!10^{-7}\) & \(1\!\times\!10^{-7}\) \\\midrule
Commonsense & \(5\!\times\!10^{-7}\) & \(3\!\times\!10^{-7}\) & \(1\!\times\!10^{-7}\) \\
\bottomrule[1.3pt]
\end{tabular}
\vspace{-0.5cm}
\end{wraptable}
We conduct single-domain SFT on the Qwen models. Table~\ref{tab:single_domain_training_settings} reports the peak learning rates for each domain and model. All runs use DeepSpeed ZeRO-2, with checkpoints selected based on validation performance.
\begin{wraptable}{r}{0.55\columnwidth}
\vspace{-0.4cm}
\centering
\small
\setlength{\tabcolsep}{11pt}
\caption{Peak learning rates for seven-domain SFT.}
\label{tab:seven_domain_training_settings}
\begin{tabular}{@{}l|c|c|c@{}}
\toprule[1.3pt]
\textbf{Model} & \textbf{4B/E4B} & \textbf{9B/12B} & \textbf{27B/31B} \\
\midrule\midrule
Qwen
& \(2.5\times10^{-8}\)
& \(3\times10^{-8}\)
& \(3\times10^{-8}\) \\\midrule
Gemma
& \(3\times10^{-7}\)
& \(3\times10^{-7}\)
& \(3\times10^{-8}\) \\
\bottomrule[1.3pt]
\end{tabular}
\end{wraptable}

\paragraph{Seven-Domain SFT}
We concatenate the seven domain-specific training sets without resampling or reweighting. Table~\ref{tab:seven_domain_training_settings} reports the peak learning rates for each model. We use DeepSpeed ZeRO-2 for Qwen models and Gemma-4-E4B, and ZeRO-3 for Gemma-4-12B and Gemma-4-31B.

\paragraph{Model-Specific Implementation}
Qwen models use FlashAttention-2~\citep{dao2024flashattention} with their native chat templates. Gemma models use SDPA in text-only mode, with the vision tower and multimodal projector frozen. We remove explicit \texttt{<think>} blocks from Gemma training inputs and disable thinking during training. Checkpoints are selected based on validation performance.

\subsubsection{Effectiveness of Real-World Training Data}
\label{app:realworld_data_effectiveness}

\paragraph{Setup.}
We perform full-parameter SFT on Qwen2.5-14B-Instruct-1M~\citep{qwen25m},
Qwen2.5-32B-Instruct~\citep{qwen25}, and the text parameters of Qwen3.5-35B-A3B~\citep{qwen35}
using real-world training data. All three models are fine-tuned for three epochs in BF16 precision,
with a global batch size of 64 and a learning rate of $1\times10^{-5}$. Base and SFT models are evaluated on the same test set with identical
prompts and decoding settings within each backbone. Responses are evaluated with the \emph{Review Committee} method
in the instance-level scoring mode on a 0--10 scale. Audience assesses how
well a response addresses target users' needs and its potential market or communication value. Overall reports the rubric-based aggregate score, using the same 0–10 scale as the individual dimensions.

\paragraph{Results.}\begin{wraptable}{r}{0.68\columnwidth}
\vspace{-1cm}
\centering
\small
\setlength{\tabcolsep}{1pt}
\caption{Real-world SFT results under instance-level
\emph{Review Committee} evaluation. Audience is reported as an
additional measure of target-audience value. Length is the mean number
of response characters. \textbf{Best results}
within each model scale are shown in bold.}
\label{tab:realworld_training_effectiveness}
\begin{tabular}{@{}l|c|c|c|c|c|c@{}}
\toprule[1.5pt]
\textbf{Model}
& \textbf{Setting}
& \textbf{Mean Length}
& \textbf{Novelty}
& \textbf{Quality}
& \textbf{Audience}
& \textbf{Overall} \\
\midrule\midrule
\multirow{2}{*}{Qwen2.5-14B}
& Base & 1,919 & 2.411 & 4.471 & 3.711 & 2.807 \\
& SFT  & 2,666 & \textbf{8.310}
       & \textbf{7.387} & \textbf{8.162} & \textbf{7.354} \\
\midrule
\multirow{2}{*}{Qwen2.5-32B}
& Base & 1,070 & 1.948 & 3.921 & 3.012 & 2.165 \\
& SFT  & 2,854 & \textbf{9.338}
       & \textbf{8.678} & \textbf{9.203} & \textbf{8.611} \\
\midrule
\multirow{2}{*}{Qwen3.5-35B}
& Base & 3,815 & 8.554 & 8.126 & 8.594 & 7.873 \\
& SFT  & 2,698 & \textbf{9.231}
       & \textbf{8.611} & \textbf{9.072} & \textbf{8.529} \\
\bottomrule[1.5pt]
\end{tabular}
\vspace{-0.6cm}
\end{wraptable}
SFT improves the overall score and all reported dimensions across
the three backbones. Qwen3.5-35B improves despite a lower mean response length,
indicating that increased response length alone does not explain
the gains and suggesting a potential contribution from training-data quality.

\subsubsection{Evaluation Details}
\label{app:evaluation_setting_details}

\paragraph{In-Domain Evaluation.}
We compare base, single-domain SFT, and seven-domain SFT models of
each backbone under the corresponding benchmark's native evaluation
protocol. CreativeMath reports correctness and novelty, assessed by
GPT-5.1, Claude Sonnet~5, and Gemini~2.5 Pro. CreativeBench reports
pass@1 from test execution and creativity as a correctness-gated novelty
score. CresOWLve reports semantic accuracy using accepted- and
rejected-answer pools, with DeepSeek-V4.1-Flash adjudicating unmatched
answers. CreativityBench compares the selected object and part with canonical
labels, reporting entity correctness for the object and gold-answer
correctness for the object--part pair. LiveIdeaBench reports the average of originality, feasibility, clarity,
fluency, and flexibility. For each evaluation unit, three critics are
selected from a fixed pool of GPT-5.1, o3-mini-2025-01-31~\footnote{\url{https://openai.com/index/openai-o3-mini}}, Claude
Sonnet~5 and~4.6~\footnote{\url{https://www.anthropic.com/news/claude-sonnet-4-6}}, Gemini~2.5 Pro and Flash, Qwen3.5-397B-A17B~\citep{qwen35},
Qwen3.6-Plus~\citep{qwen36plus}, DeepSeek-V4-Pro, and DeepSeek-V3.1~\citep{deepseekai2024deepseekv3technicalreport}. CreataSet reports choice accuracy against source
labels. Checkpoints are selected on validation data. Within each benchmark
and backbone, base and SFT models use the same prompts and decoding
parameters on the test set.

\paragraph{Cross-Domain Evaluation.}
The six methods assess model responses to each task in the seven-domain
\textsc{CreativitySuite} test set, with SFT checkpoints selected separately
for each evaluator.
\emph{Strong Judge} uses DeepSeek-V4.1-Flash, while \emph{Discriminative Judge}
uses Skywork-Reward-V2-Llama-3.1-8B-40M~\citep{liu2025skywork}. In \emph{Review Committee},
GPT-4o-mini~\footnote{\url{https://openai.com/index/gpt-4o-mini-advancing-cost-efficient-intelligence}}, GPT-4.1-mini~\footnote{\url{https://openai.com/index/gpt-4-1}}, and DeepSeek-V4-Flash serve as the quality,
novelty, and cross-check reviewers. GPT-6-Luna~\footnote{\url{https://openai.com/index/introducing-gpt-6-sol-and-luna}} serves as area chair
and DeepSeek-V4.1-Flash as program chair. \emph{Tool-Grounded Judge} retrieves documented conventional approaches
using Serper's web-search API~\footnote{\url{https://serper.dev}}, supplemented by its scholarly-search API
for scientific tasks.
DeepSeek-V4.1-Flash uses this evidence to assess novelty and evaluates
quality without retrieved evidence. In \emph{Adversarial Tournament},
GPT-6-Luna proposes a competing response and DeepSeek-V4.1-Flash
arbitrates the comparison. The \emph{Deterministic Metric} uses
Qwen3-Embedding-8B without an LLM judge. The five model-based methods assess quality and novelty using separate
criteria under both scoring modes. Scores are averaged within each domain and then
macro-averaged across the seven domains.

\paragraph{Agentic Generalization.}
We evaluate the base and seven-domain SFT models on the same sampled
questions from seven selected benchmarks in
Deep-Research-Benchmarks~\footnote{\url{https://huggingface.co/datasets/apodex/Deep-Research-Benchmarks}}, with at most 100 questions
per benchmark. Results use each benchmark's native scoring procedure.

\subsubsection{Additional Domain-Specific Results for Gemma}
\label{app:gemma_domain_results}

As shown in Table~\ref{tab:gemma_domain_specific_results}, seven-domain SFT
yields heterogeneous results across the Gemma models. Gemma-4-E4B improves
on all six benchmarks, with mathematical novelty unchanged. Its
macro-average rises from 24.54 to 38.66, largely driven by CreataSet,
whose base score reflects a low rate of scorable responses. Gemma-4-12B improves in physical problem solving and scientific ideation
but declines in the other four domains, reducing its macro-average from
40.40 to 39.87. Gemma-4-31B's macro-average rises from 44.13 to 44.40.
Its scores increase in mathematics, commonsense reasoning, scientific
ideation, and creative writing but decrease in code generation. In
physical problem solving, gold-answer correctness increases while entity
correctness decreases.

Overall, the effect of joint SFT is non-monotonic with model scale and varies substantially across domains and metrics.

\begin{table*}[t]
\centering
\scriptsize
\setlength{\tabcolsep}{2.8pt}
\renewcommand{\arraystretch}{1.12}
\caption{
Results on six domain-specific creativity benchmarks for Gemma models. SFT$^\star$ denotes SFT
on all seven domains. \textbf{\textit{Avg.}} is the macro-average over the six benchmarks after mapping all metrics to $[0, 100]$ and averaging metrics within each benchmark. \textbf{Best results}
within each model scale are shown in bold. Under identical settings, Gemma-4-E4B yielded 34 scorable
CreataSet responses and 2,472 after SFT. Most base
responses reached the token limit and were scored as incorrect.
}
\label{tab:gemma_domain_specific_results}
\resizebox{\textwidth}{!}{
\begin{tabular}{l|c|cc|cc|c|cc|c|c|c}
\toprule[1.5pt]
\multirow{2}{*}{\textbf{Model}}
&
\multirow{2}{*}{\textbf{Method}}
&
\multicolumn{2}{c|}{\textbf{CreativeMath}}
&
\multicolumn{2}{c|}{\textbf{CreativeBench}}
&
\multicolumn{1}{c|}{\textbf{CresOWLve}}
&
\multicolumn{2}{c|}{\textbf{CreativityBench}}
&
\multicolumn{1}{c|}{\textbf{LiveIdeaBench}}
&
\multicolumn{1}{c|}{\textbf{CreataSet}}
&
\multirow{2}{*}{\textbf{\textit{Avg.}}}
\\
\cmidrule(lr){3-4}
\cmidrule(lr){5-6}
\cmidrule(lr){7-7}
\cmidrule(lr){8-9}
\cmidrule(lr){10-10}
\cmidrule(lr){11-11}
&
&
Correctness $\uparrow$
&
Novelty $\uparrow$
&
Pass@1 $\uparrow$
&
Creativity $\uparrow$
&
Accuracy $\uparrow$
&
Entity Correct $\uparrow$
&
Gold Correct $\uparrow$
&
Average $\uparrow$
&
Accuracy $\uparrow$
&
\\
\midrule\midrule

\multirow{2}{*}{Gemma-4-E4B}
&
Base
&
41.54
&
\textbf{5.51}
&
30.24
&
0.1987
&
2.10
&
57.48
&
16.55
&
5.8603
&
0.93
&
24.54
\\
&
SFT$^\star$
&
\textbf{43.20}
&
\textbf{5.51}
&
\textbf{31.32}
&
\textbf{0.2035}
&
\textbf{2.86}
&
\textbf{63.69}
&
\textbf{18.54}
&
\textbf{6.4317}
&
\textbf{73.47}
&
\textbf{38.66}
\\
\midrule

\multirow{2}{*}{Gemma-4-12B}
&
Base
&
\textbf{58.27}
&
\textbf{18.20}
&
\textbf{45.69}
&
\textbf{0.3060}
&
\textbf{5.01}
&
43.74
&
7.19
&
6.0785
&
\textbf{74.77}
&
\textbf{40.40}
\\
&
SFT$^\star$
&
58.09
&
14.71
&
37.19
&
0.2443
&
4.69
&
\textbf{52.96}
&
\textbf{9.39}
&
\textbf{6.5682}
&
70.44
&
39.87
\\
\midrule

\multirow{2}{*}{Gemma-4-31B}
&
Base
&
63.24
&
24.08
&
\textbf{53.29}
&
\textbf{0.3574}
&
10.78
&
\textbf{40.53}
&
15.64
&
6.3529
&
74.20
&
44.13
\\
&
SFT$^\star$
&
\textbf{64.52}
&
\textbf{24.45}
&
52.87
&
0.3544
&
\textbf{11.16}
&
40.26
&
\textbf{15.91}
&
\textbf{6.4288}
&
\textbf{74.24}
&
\textbf{44.40}
\\

\bottomrule[1.5pt]
\end{tabular}
}
\end{table*}

\subsubsection{Additional Cross-Domain Results}
\label{app:cross_domain_evaluation}

\begin{figure}[!h]
    \centering
    \includegraphics[width=1.0\linewidth]{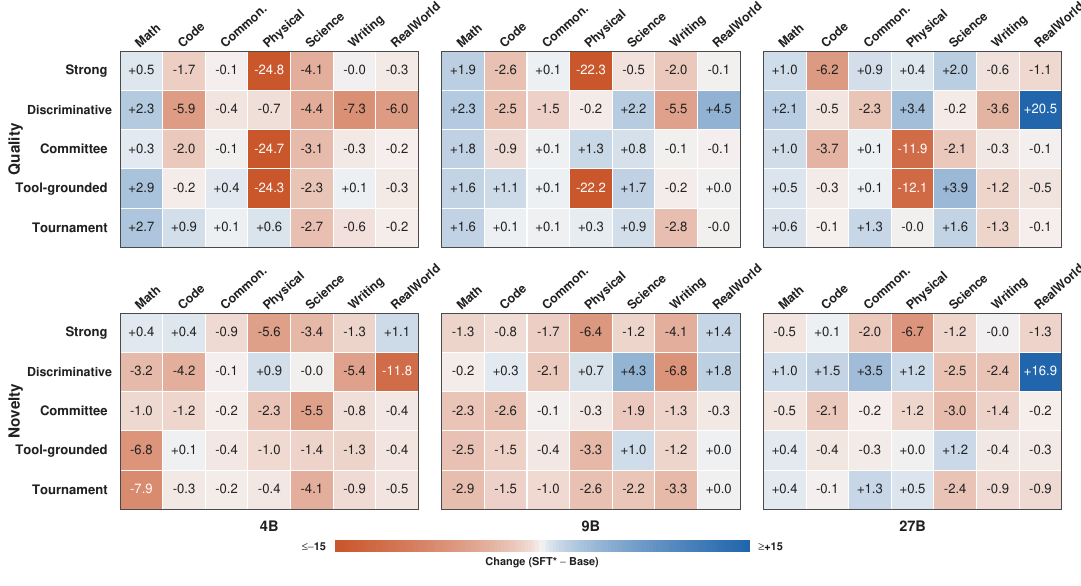}
    \vspace{-1cm}
    \caption{Instance-level changes in quality and novelty after full-domain SFT across seven domains and three model scales.}
    \label{fig:instance}
    \vspace{-0.2cm}
\end{figure}

Figure~\ref{fig:instance} shows the instance-level changes, and
Tables~\ref{tab:cross_domain_quality_detail} and
\ref{tab:cross_domain_novelty_detail} report the full quality and novelty
results. SFT$^\star$ improves mathematical quality across evaluators and
model scales. \emph{Strong Judge} reports lower code quality at every scale,
while all model-based evaluators report lower writing novelty.
Changes in the other domains vary by evaluator and model scale.

\begin{table*}[!h]
\centering
\scriptsize
\setlength{\tabcolsep}{3.2pt}
\renewcommand{\arraystretch}{1.2}
\caption{
Cross-domain quality evaluation on \textsc{CreativitySuite}.
Each entry reports the SFT$^\star$ quality score, with the corresponding
base-model score shown as a subscript. Within each entry, the
\textbf{better score} is shown in bold and the \textcolor{gray}{worse score}
in gray. \textbf{\textit{Avg.}} is the macro-average over the seven domains.
\emph{Discriminative Judge} reports paired quality percentile ranks rather
than calibrated absolute scores, so its values are not directly comparable
in scale with those of other evaluators.}
\label{tab:cross_domain_quality_detail}
\resizebox{\textwidth}{!}{%
\begin{tabular}{@{}llcccccccc@{}}
\toprule[1.5pt]
\textbf{Evaluator} & \textbf{Model} & \textbf{Math} & \textbf{Code} &
\textbf{Common.} & \textbf{Physical} & \textbf{Science} &
\textbf{Writing} & \textbf{RealWorld} & \textbf{\textit{Avg.}} \\
\midrule\midrule

\multirow{3}{*}{Deterministic Metric}
& 4B  & \cdgain{5.90}{6.38} & \cdgain{28.08}{28.73} & \cdgain{2.03}{2.08} & \cdgain{49.16}{50.99} & \cdgain{14.30}{14.95} & \cdgain{30.80}{31.07} & \cdloss{47.11}{46.48} & \cdgain{25.34}{25.81} \\
& 9B  & \cdgain{5.24}{7.15} & \cdgain{32.56}{34.89} & \cdgain{3.12}{3.18} & \cdgain{46.02}{47.79} & \cdgain{13.77}{14.72} & \cdloss{32.26}{31.91} & \cdloss{47.74}{47.29} & \cdgain{25.82}{26.70} \\
& 27B & \cdgain{6.98}{7.86} & \cdloss{56.16}{55.69} & \cdgain{4.66}{4.77} & \cdgain{39.75}{40.68} & \cdloss{15.00}{14.51} & \cdloss{35.72}{35.54} & \cdgain{48.86}{49.55} & \cdgain{29.59}{29.80} \\
\midrule
\rowcolor{black!10}
\multicolumn{10}{@{}l}{\textit{Domain-level evaluation}} \\
\midrule

\multirow{3}{*}{Strong Judge}
& 4B  & \cdgain{5.38}{5.86} & \cdloss{26.49}{21.22} & \cdloss{1.72}{1.62} & \cdloss{41.27}{17.72} & \cdgain{42.12}{50.04} & \cdloss{67.31}{66.97} & \cdloss{75.07}{74.72} & \cdloss{37.05}{34.02} \\
& 9B  & \cdgain{4.71}{6.59} & \cdloss{30.85}{24.26} & \cdgain{2.63}{2.76} & \cdloss{39.81}{18.61} & \cdgain{42.39}{54.03} & \cdloss{71.08}{69.80} & \cdloss{78.65}{78.51} & \cdloss{38.59}{36.37} \\
& 27B & \cdgain{6.37}{7.41} & \cdloss{53.33}{40.52} & \cdgain{4.11}{5.13} & \cdgain{35.83}{37.68} & \cdgain{49.44}{61.20} & \cdloss{74.83}{74.75} & \cdloss{81.82}{81.03} & \cdgain{43.68}{43.96} \\
\addlinespace[1.5pt]

\multirow{3}{*}{Discriminative Judge}
& 4B  & \cdgain{48.57}{51.43} & \cdloss{53.43}{46.57} & \cdloss{50.45}{49.55} & \cdgain{45.82}{54.18} & \cdloss{52.57}{47.43} & \cdloss{53.42}{46.58} & \cdgain{48.56}{51.44} & \cdloss{50.40}{49.60} \\
& 9B  & \cdgain{49.10}{50.90} & \cdloss{50.75}{49.25} & \cdloss{51.23}{48.77} & \cdgain{45.12}{54.88} & \cdgain{49.46}{50.54} & \cdloss{52.86}{47.14} & \cdgain{43.35}{56.65} & \cdgain{48.84}{51.16} \\
& 27B & \cdgain{49.08}{50.92} & \cdloss{50.66}{49.34} & \cdgain{49.31}{50.69} & \cdgain{46.30}{53.70} & \cdloss{51.08}{48.92} & \cdloss{51.90}{48.10} & \cdgain{38.05}{61.95} & \cdgain{48.05}{51.95} \\
\addlinespace[1.5pt]

\multirow{3}{*}{Review Committee}
& 4B  & \cdgain{5.38}{5.72} & \cdloss{26.03}{23.30} & \cdloss{1.52}{1.51} & \cdloss{42.79}{17.86} & \cdgain{54.49}{56.64} & \cdgain{65.88}{66.02} & \cdgain{73.36}{73.52} & \cdloss{38.49}{34.94} \\
& 9B  & \cdgain{4.75}{6.48} & \cdloss{30.16}{28.68} & \cdgain{2.49}{2.57} & \cdgain{40.96}{42.62} & \cdgain{55.87}{60.47} & \cdgain{69.25}{69.37} & \cdgain{75.88}{76.09} & \cdgain{39.91}{40.90} \\
& 27B & \cdgain{6.24}{7.26} & \cdloss{51.88}{47.03} & \cdgain{3.67}{3.78} & \cdloss{36.09}{24.19} & \cdloss{61.79}{61.55} & \cdloss{72.38}{72.37} & \cdgain{77.68}{77.98} & \cdloss{44.25}{42.02} \\
\addlinespace[1.5pt]

\multirow{3}{*}{Tool-Grounded Judge}
& 4B  & \cdgain{6.35}{9.27} & \cdloss{20.27}{19.84} & \cdgain{1.80}{2.28} & \cdloss{41.99}{17.57} & \cdgain{53.95}{54.89} & \cdgain{65.59}{65.70} & \cdloss{69.54}{69.36} & \cdloss{37.07}{34.13} \\
& 9B  & \cdgain{5.76}{7.37} & \cdgain{23.58}{24.47} & \cdgain{2.76}{2.91} & \cdloss{40.25}{18.12} & \cdgain{55.20}{59.09} & \cdloss{69.57}{69.51} & \cdloss{73.06}{73.03} & \cdloss{38.60}{36.36} \\
& 27B & \cdgain{7.68}{8.26} & \cdloss{40.19}{39.88} & \cdgain{4.29}{4.41} & \cdloss{35.62}{23.29} & \cdgain{62.31}{66.16} & \cdloss{72.99}{72.89} & \cdgain{74.64}{74.67} & \cdloss{42.53}{41.37} \\
\addlinespace[1.5pt]

\multirow{3}{*}{Adversarial Tournament}
& 4B  & \cdgain{6.35}{8.97} & \cdgain{20.37}{21.25} & \cdgain{0.95}{1.08} & \cdgain{25.88}{26.79} & \cdloss{32.72}{31.76} & \cdloss{48.03}{47.76} & \cdloss{63.21}{62.56} & \cdgain{28.22}{28.60} \\
& 9B  & \cdgain{5.76}{7.36} & \cdgain{24.73}{24.88} & \cdgain{1.62}{1.66} & \cdloss{27.73}{27.62} & \cdgain{33.31}{34.72} & \cdloss{51.65}{50.21} & \cdloss{65.84}{65.65} & \cdgain{30.09}{30.30} \\
& 27B & \cdgain{7.78}{8.34} & \cdloss{43.19}{43.00} & \cdgain{2.34}{4.24} & \cdloss{27.56}{27.55} & \cdgain{38.84}{40.32} & \cdloss{54.52}{54.03} & \cdloss{68.67}{68.42} & \cdgain{34.70}{35.13} \\

\midrule
\rowcolor{black!10}
\multicolumn{10}{@{}l}{\textit{Instance-level evaluation}} \\
\midrule

\multirow{3}{*}{Strong Judge}
& 4B  & \cdgain{5.40}{5.87} & \cdloss{27.04}{25.38} & \cdloss{1.64}{1.56} & \cdloss{42.90}{18.11} & \cdloss{45.10}{41.02} & \cdloss{63.84}{63.82} & \cdloss{75.36}{75.04} & \cdloss{37.33}{32.97} \\
& 9B  & \cdgain{4.73}{6.60} & \cdloss{31.55}{28.98} & \cdgain{2.52}{2.61} & \cdloss{41.28}{18.96} & \cdloss{44.70}{44.16} & \cdloss{68.01}{65.99} & \cdloss{80.24}{80.18} & \cdloss{39.01}{35.36} \\
& 27B & \cdgain{6.39}{7.40} & \cdloss{54.75}{48.55} & \cdgain{3.70}{4.56} & \cdgain{36.65}{37.05} & \cdgain{51.43}{53.41} & \cdloss{72.58}{71.98} & \cdloss{86.78}{85.72} & \cdloss{44.61}{44.10} \\
\addlinespace[1.5pt]

\multirow{3}{*}{Discriminative Judge}
& 4B  & \cdgain{48.83}{51.17} & \cdloss{52.96}{47.04} & \cdloss{50.22}{49.78} & \cdloss{50.37}{49.63} & \cdloss{52.19}{47.81} & \cdloss{53.64}{46.36} & \cdloss{53.00}{47.00} & \cdloss{51.60}{48.40} \\
& 9B  & \cdgain{48.85}{51.15} & \cdloss{51.26}{48.74} & \cdloss{50.73}{49.27} & \cdloss{50.12}{49.88} & \cdgain{48.92}{51.08} & \cdloss{52.73}{47.27} & \cdgain{47.76}{52.24} & \cdloss{50.05}{49.95} \\
& 27B & \cdgain{48.96}{51.04} & \cdloss{50.23}{49.77} & \cdloss{51.15}{48.85} & \cdgain{48.32}{51.68} & \cdloss{50.12}{49.88} & \cdloss{51.81}{48.19} & \cdgain{39.77}{60.23} & \cdgain{48.62}{51.38} \\
\addlinespace[1.5pt]

\multirow{3}{*}{Review Committee}
& 4B  & \cdgain{5.31}{5.66} & \cdloss{26.37}{24.34} & \cdloss{1.64}{1.59} & \cdloss{42.36}{17.63} & \cdloss{57.18}{54.12} & \cdloss{62.65}{62.32} & \cdloss{76.88}{76.72} & \cdloss{38.91}{34.63} \\
& 9B  & \cdgain{4.68}{6.44} & \cdloss{30.77}{29.91} & \cdgain{2.48}{2.55} & \cdgain{40.51}{41.77} & \cdgain{58.20}{58.98} & \cdloss{66.46}{66.41} & \cdloss{79.61}{79.52} & \cdgain{40.39}{40.80} \\
& 27B & \cdgain{6.20}{7.16} & \cdloss{53.01}{49.27} & \cdgain{3.60}{3.70} & \cdloss{35.85}{23.94} & \cdloss{63.71}{61.64} & \cdloss{69.68}{69.33} & \cdloss{81.77}{81.69} & \cdloss{44.83}{42.39} \\
\addlinespace[1.5pt]

\multirow{3}{*}{Tool-Grounded Judge}
& 4B  & \cdgain{6.17}{9.05} & \cdloss{22.99}{22.76} & \cdgain{1.64}{2.03} & \cdloss{42.43}{18.11} & \cdloss{43.18}{40.90} & \cdgain{61.15}{61.23} & \cdloss{69.42}{69.12} & \cdloss{35.28}{31.89} \\
& 9B  & \cdgain{5.65}{7.23} & \cdgain{26.84}{27.92} & \cdgain{2.56}{2.67} & \cdloss{40.70}{18.50} & \cdgain{42.30}{44.02} & \cdloss{65.76}{65.56} & \cdgain{74.29}{74.31} & \cdloss{36.87}{34.32} \\
& 27B & \cdgain{7.61}{8.13} & \cdloss{45.47}{45.22} & \cdgain{3.81}{3.91} & \cdloss{36.04}{23.92} & \cdgain{50.05}{53.93} & \cdloss{70.03}{68.82} & \cdloss{77.26}{76.74} & \cdloss{41.47}{40.10} \\
\addlinespace[1.5pt]

\multirow{3}{*}{Adversarial Tournament}
& 4B  & \cdgain{6.25}{8.92} & \cdgain{24.48}{25.35} & \cdgain{1.51}{1.63} & \cdgain{35.34}{35.94} & \cdloss{35.48}{32.76} & \cdloss{50.03}{49.39} & \cdloss{66.87}{66.68} & \cdgain{31.42}{31.53} \\
& 9B  & \cdgain{5.68}{7.30} & \cdgain{29.17}{29.26} & \cdgain{2.33}{2.41} & \cdgain{36.51}{36.76} & \cdgain{35.65}{36.53} & \cdloss{53.31}{50.51} & \cdloss{70.89}{70.85} & \cdgain{33.36}{33.38} \\
& 27B & \cdgain{7.76}{8.32} & \cdloss{51.06}{50.95} & \cdgain{3.37}{4.68} & \cdloss{35.54}{35.51} & \cdgain{41.27}{42.87} & \cdloss{57.93}{56.68} & \cdloss{75.78}{75.63} & \cdgain{38.96}{39.23} \\

\bottomrule[1.5pt]
\end{tabular}%
}
\end{table*}

\begin{table*}[!h]
\centering
\scriptsize
\setlength{\tabcolsep}{3.2pt}
\renewcommand{\arraystretch}{1.2}
\caption{
Cross-domain novelty evaluation on \textsc{CreativitySuite}.
Each entry reports the SFT$^\star$ novelty score, with the corresponding
base-model score shown as a subscript. Within each entry, the
\textbf{better score} is shown in bold and the \textcolor{gray}{worse score}
in gray. \textbf{\textit{Avg.}} is the macro-average over the seven domains.
\emph{Discriminative Judge} reports paired novelty percentile ranks rather
than calibrated absolute scores, so its values are not directly comparable
in scale with those of other evaluators.}
\label{tab:cross_domain_novelty_detail}
\resizebox{\textwidth}{!}{%
\begin{tabular}{@{}llcccccccc@{}}
\toprule[1.5pt]
\textbf{Evaluator} & \textbf{Model} & \textbf{Math} & \textbf{Code} &
\textbf{Common.} & \textbf{Physical} & \textbf{Science} &
\textbf{Writing} & \textbf{RealWorld} & \textbf{\textit{Avg.}} \\
\midrule\midrule

\multirow{3}{*}{Deterministic Metric}
& 4B  & \cdgain{3.14}{3.32} & \cdgain{5.45}{5.66} & \cdloss{1.29}{1.18} & \cdloss{4.60}{4.38} & \cdgain{2.30}{2.63} & \cdgain{2.68}{2.84} & \cdgain{6.42}{7.24} & \cdgain{3.70}{3.89} \\
& 9B  & \cdgain{3.96}{4.03} & \cdsame{5.94}{5.94} & \cdgain{2.12}{2.59} & \cdgain{4.39}{4.44} & \cdgain{2.12}{2.30} & \cdgain{2.55}{2.69} & \cdgain{6.35}{7.23} & \cdgain{3.92}{4.17} \\
& 27B & \cdgain{6.88}{7.13} & \cdgain{5.89}{5.90} & \cdgain{0.47}{0.61} & \cdgain{3.48}{3.52} & \cdloss{1.92}{1.85} & \cdgain{2.73}{2.79} & \cdgain{6.86}{7.19} & \cdgain{4.03}{4.14} \\
\midrule

\rowcolor{black!10}
\multicolumn{10}{@{}l}{\textit{Domain-level evaluation}} \\
\midrule

\multirow{3}{*}{Strong Judge}
& 4B  & \cdloss{7.92}{7.42} & \cdgain{10.38}{10.53} & \cdloss{20.32}{17.92} & \cdloss{34.96}{31.44} & \cdgain{27.65}{27.80} & \cdloss{46.85}{46.27} & \cdgain{40.10}{40.13} & \cdloss{26.88}{25.93} \\
& 9B  & \cdloss{8.10}{7.76} & \cdgain{10.45}{10.59} & \cdloss{21.75}{19.38} & \cdloss{34.28}{32.85} & \cdgain{28.59}{31.02} & \cdloss{49.64}{47.91} & \cdgain{42.54}{42.60} & \cdloss{27.91}{27.45} \\
& 27B & \cdgain{6.96}{7.13} & \cdgain{10.73}{10.88} & \cdloss{28.46}{23.17} & \cdgain{32.56}{34.04} & \cdgain{30.74}{33.74} & \cdloss{48.88}{48.87} & \cdloss{43.83}{41.42} & \cdloss{28.88}{28.46} \\
\addlinespace[1.5pt]

\multirow{3}{*}{Discriminative Judge}
& 4B  & \cdloss{51.16}{48.84} & \cdloss{51.94}{48.06} & \cdloss{50.23}{49.77} & \cdgain{49.16}{50.84} & \cdloss{50.38}{49.62} & \cdloss{52.87}{47.13} & \cdloss{53.92}{46.08} & \cdloss{51.38}{48.62} \\
& 9B  & \cdgain{49.91}{50.09} & \cdgain{49.23}{50.77} & \cdloss{51.43}{48.57} & \cdgain{48.91}{51.09} & \cdgain{47.38}{52.62} & \cdloss{53.06}{46.94} & \cdgain{46.20}{53.80} & \cdgain{49.45}{50.55} \\
& 27B & \cdgain{49.40}{50.60} & \cdgain{49.30}{50.70} & \cdgain{48.11}{51.89} & \cdgain{49.69}{50.31} & \cdloss{51.11}{48.89} & \cdloss{51.43}{48.57} & \cdgain{40.99}{59.01} & \cdgain{48.57}{51.43} \\
\addlinespace[1.5pt]

\multirow{3}{*}{Review Committee}
& 4B  & \cdloss{29.98}{28.77} & \cdloss{15.03}{13.68} & \cdgain{3.31}{4.56} & \cdloss{35.05}{32.56} & \cdloss{49.76}{46.63} & \cdloss{57.96}{57.25} & \cdloss{66.97}{66.87} & \cdloss{36.87}{35.76} \\
& 9B  & \cdloss{28.29}{26.01} & \cdloss{16.33}{14.86} & \cdgain{5.24}{5.55} & \cdloss{36.44}{35.30} & \cdloss{51.35}{50.23} & \cdloss{60.27}{59.63} & \cdgain{69.10}{69.37} & \cdloss{38.14}{37.28} \\
& 27B & \cdgain{25.23}{25.44} & \cdloss{16.92}{14.87} & \cdgain{3.51}{4.19} & \cdloss{36.49}{35.60} & \cdloss{53.57}{51.53} & \cdloss{59.99}{59.24} & \cdloss{70.33}{70.16} & \cdloss{38.01}{37.29} \\
\addlinespace[1.5pt]

\multirow{3}{*}{Tool-Grounded Judge}
& 4B  & \cdloss{18.89}{14.94} & \cdloss{12.36}{12.13} & \cdloss{10.36}{10.30} & \cdloss{37.30}{35.71} & \cdloss{38.06}{36.50} & \cdloss{43.98}{43.05} & \cdgain{54.22}{54.40} & \cdloss{30.74}{29.58} \\
& 9B  & \cdloss{18.59}{17.19} & \cdloss{12.73}{12.44} & \cdloss{12.84}{12.27} & \cdloss{38.21}{33.83} & \cdloss{38.85}{38.19} & \cdloss{47.00}{46.12} & \cdgain{56.60}{57.06} & \cdloss{32.12}{31.01} \\
& 27B & \cdgain{16.60}{16.97} & \cdsame{12.08}{12.08} & \cdloss{12.25}{12.04} & \cdgain{37.21}{38.11} & \cdgain{43.67}{44.67} & \cdloss{44.91}{43.92} & \cdloss{59.20}{58.93} & \cdgain{32.27}{32.39} \\
\addlinespace[1.5pt]

\multirow{3}{*}{Adversarial Tournament}
& 4B  & \cdloss{28.48}{24.44} & \cdgain{29.78}{30.13} & \cdgain{29.69}{30.25} & \cdgain{41.49}{41.63} & \cdloss{33.19}{30.45} & \cdloss{52.45}{51.80} & \cdloss{60.49}{59.74} & \cdloss{39.37}{38.35} \\
& 9B  & \cdloss{29.21}{27.59} & \cdloss{30.88}{30.14} & \cdloss{31.48}{30.80} & \cdloss{43.77}{40.81} & \cdloss{34.16}{33.08} & \cdloss{54.37}{52.05} & \cdloss{62.73}{62.70} & \cdloss{40.94}{39.60} \\
& 27B & \cdloss{26.87}{26.63} & \cdgain{30.21}{30.61} & \cdgain{29.42}{34.42} & \cdgain{45.03}{45.37} & \cdloss{37.46}{37.19} & \cdloss{51.45}{50.92} & \cdloss{62.86}{62.00} & \cdgain{40.47}{41.02} \\

\midrule
\rowcolor{black!10}
\multicolumn{10}{@{}l}{\textit{Instance-level evaluation}} \\
\midrule

\multirow{3}{*}{Strong Judge}
& 4B  & \cdgain{26.46}{26.83} & \cdgain{26.98}{27.42} & \cdloss{16.65}{15.72} & \cdloss{41.16}{35.59} & \cdloss{38.32}{34.96} & \cdloss{66.54}{65.25} & \cdgain{59.63}{60.72} & \cdloss{39.39}{38.07} \\
& 9B  & \cdloss{29.90}{28.61} & \cdloss{30.10}{29.26} & \cdloss{21.06}{19.40} & \cdloss{45.04}{38.63} & \cdloss{40.10}{38.88} & \cdloss{72.02}{67.95} & \cdgain{63.57}{64.97} & \cdloss{43.11}{41.10} \\
& 27B & \cdloss{28.16}{27.65} & \cdgain{30.38}{30.47} & \cdloss{27.76}{25.75} & \cdloss{51.05}{44.35} & \cdloss{43.01}{41.84} & \cdloss{72.25}{72.23} & \cdloss{66.92}{65.61} & \cdloss{45.65}{43.99} \\
\addlinespace[1.5pt]

\multirow{3}{*}{Discriminative Judge}
& 4B  & \cdloss{51.59}{48.41} & \cdloss{52.08}{47.92} & \cdloss{50.05}{49.95} & \cdgain{49.56}{50.44} & \cdloss{50.02}{49.98} & \cdloss{52.72}{47.28} & \cdloss{55.91}{44.09} & \cdloss{51.71}{48.29} \\
& 9B  & \cdloss{50.11}{49.89} & \cdgain{49.83}{50.17} & \cdloss{51.03}{48.97} & \cdgain{49.65}{50.35} & \cdgain{47.85}{52.15} & \cdloss{53.42}{46.58} & \cdgain{49.08}{50.92} & \cdloss{50.14}{49.86} \\
& 27B & \cdgain{49.50}{50.50} & \cdgain{49.25}{50.75} & \cdgain{48.26}{51.74} & \cdgain{49.42}{50.58} & \cdloss{51.25}{48.75} & \cdloss{51.21}{48.79} & \cdgain{41.54}{58.46} & \cdgain{48.63}{51.37} \\
\addlinespace[1.5pt]

\multirow{3}{*}{Review Committee}
& 4B  & \cdloss{35.39}{34.37} & \cdloss{28.50}{27.30} & \cdloss{0.74}{0.55} & \cdloss{38.57}{36.23} & \cdloss{52.54}{47.06} & \cdloss{66.97}{66.22} & \cdloss{75.01}{74.63} & \cdloss{42.53}{40.91} \\
& 9B  & \cdloss{35.93}{33.61} & \cdloss{32.95}{30.39} & \cdloss{1.09}{1.01} & \cdloss{41.42}{41.08} & \cdloss{53.71}{51.76} & \cdloss{71.29}{69.97} & \cdloss{78.04}{77.72} & \cdloss{44.92}{43.65} \\
& 27B & \cdloss{33.47}{33.01} & \cdloss{32.87}{30.77} & \cdloss{0.96}{0.81} & \cdloss{46.54}{45.37} & \cdloss{56.81}{53.84} & \cdloss{71.67}{70.26} & \cdloss{79.68}{79.51} & \cdloss{46.00}{44.80} \\
\addlinespace[1.5pt]

\multirow{3}{*}{Tool-Grounded Judge}
& 4B  & \cdloss{31.24}{24.43} & \cdgain{25.26}{25.32} & \cdloss{4.92}{4.52} & \cdloss{41.02}{40.02} & \cdloss{43.33}{41.98} & \cdloss{49.49}{48.20} & \cdloss{62.96}{62.52} & \cdloss{36.89}{35.28} \\
& 9B  & \cdloss{32.05}{29.52} & \cdloss{28.88}{27.41} & \cdloss{7.14}{6.75} & \cdloss{44.71}{41.38} & \cdgain{43.10}{44.10} & \cdloss{55.24}{53.99} & \cdgain{66.90}{66.94} & \cdloss{39.72}{38.58} \\
& 27B & \cdgain{28.77}{29.13} & \cdloss{26.77}{26.36} & \cdloss{8.68}{8.42} & \cdgain{49.47}{49.48} & \cdgain{49.49}{50.72} & \cdloss{54.31}{53.95} & \cdloss{70.41}{70.11} & \cdgain{41.13}{41.17} \\
\addlinespace[1.5pt]

\multirow{3}{*}{Adversarial Tournament}
& 4B  & \cdloss{35.19}{27.33} & \cdloss{30.58}{30.25} & \cdloss{7.29}{7.07} & \cdloss{38.84}{38.46} & \cdloss{34.82}{30.68} & \cdloss{60.81}{59.93} & \cdloss{65.94}{65.47} & \cdloss{39.07}{37.03} \\
& 9B  & \cdloss{35.93}{33.00} & \cdloss{33.84}{32.33} & \cdloss{9.68}{8.67} & \cdloss{42.36}{39.79} & \cdloss{36.00}{33.81} & \cdloss{63.96}{60.71} & \cdsame{69.87}{69.87} & \cdloss{41.66}{39.74} \\
& 27B & \cdgain{32.83}{33.19} & \cdloss{32.46}{32.39} & \cdgain{7.80}{9.12} & \cdgain{46.88}{47.41} & \cdloss{39.65}{37.25} & \cdloss{62.59}{61.70} & \cdloss{71.38}{70.45} & \cdloss{41.94}{41.64} \\

\bottomrule[1.5pt]
\end{tabular}%
}
\end{table*}

\subsubsection{Effect of Creative Space}
\label{app:creative_space_analysis}

We examine whether creative space $\Omega$ captures opportunities for producing
valid novel solutions and calibrates task value in cross-instance evaluation.
Its construction is described in Appendix~\ref{app:evaluation_dimensions}.

\paragraph{Cross-Instance Analysis}
Within each of the seven domains, we partition distinct $\Omega$ values into
Low, Mid, and High groups, extending the Low and High groups inward when needed
to obtain 20 tasks per group. Tasks with identical $\Omega$ values remain in
the same group. The sample contains 420 tasks, each with one response from
Qwen3.5-4B, Qwen3.5-9B, and Qwen3.8-27B, for 1,260 responses in total.
The mean $\Omega$ values of the Low, Mid, and High groups are 4.979, 6.417,
and 7.724, respectively.

For each dimension, the judge scores every pair of model responses twice,
with their positions swapped. The four scores for each response are then
averaged. Confidence intervals are obtained from 10,000 domain-stratified,
task-clustered bootstrap samples. As shown in
Figure~\ref{fig:creative_space_effect}(a) in Section~\ref{sec:creative_space_analysis}, all three models achieve higher
novelty on High-$\Omega$ tasks than on Low-$\Omega$ tasks. The corresponding differences in mean novelty scores are $0.713$,
$0.602$, and $0.584$ points, respectively, although
only the Qwen3.5-4B confidence interval excludes zero. Quality exhibits no consistent
relationship with $\Omega$. Among responses scoring at least $6$ out of $10$ in quality, the novelty effects remain positive. Thus, the cross-instance analysis provides suggestive evidence that broader creative spaces support more novel responses.

\paragraph{Within-Instance Controlled Experiment}
We construct paired Low- and High-$\Omega$ conditions for 100 tasks from
physical problem solving, scientific ideation, creative writing, and
real-world applications. These domains contain relatively open-ended tasks, allowing controlled
variation in the permitted solution mechanisms without changing the task objective or requirements. The Low-$\Omega$ condition requires a specified
conventional mechanism, whereas the High-$\Omega$ condition permits other valid mechanisms.

DeepSeek-V4.1-Flash checks whether each pair
preserves the task goal, knowledge requirements, validity standard, and
output format, whether both conditions are feasible, and whether the
permitted mechanisms differ. It also
rates the difference in solution difficulty on a $0$--$10$ scale. We retain
93 of 100 pairs that pass these checks and receive a difficulty-difference
rating of at most $2$. Four fixed generation seeds are used for each retained task, model, and
condition, giving $93\times3\times4=1{,}116$ matched Low/High response
pairs and 2,232 individual responses. For each retained task, model, and seed, quality and novelty are scored
separately on the Low- and High-$\Omega$ responses. Each pair is scored
in both orders, as in Appendix~\ref{app:dimension_separation}, and each
response's two scores are averaged. Mirrored-order consistency, defined
here as the same higher-scoring condition or a tie in both orders, is
68.82\% for quality and 84.77\% for novelty. The lower agreement for quality
indicates greater sensitivity to response order. Effect estimates
therefore use each response's score averaged across the two orders. 

We estimate 95\% confidence intervals for the Low- versus High-$\Omega$
effects using 10,000 bootstrap resamples of task pairs within each domain. As shown in Figure~\ref{fig:creative_space_effect}(b) in Section~\ref{sec:creative_space_analysis}, expanding the range of permitted solution mechanisms significantly increases
novelty for all three models, by 2.51, 2.55, and 3.12 points, respectively,
while mean quality decreases by 0.60, 1.12, and 0.57 points. This indicates that additional
creative opportunities also introduce mechanism-selection and execution risk.

We define joint success for response $y_i$ as
$E_{i,Q}^{\mathrm{instance}}\geq6$ and
$E_{i,N}^{\mathrm{instance}}\geq6$, where
$E_{i,Q}^{\mathrm{instance}}$ and $E_{i,N}^{\mathrm{instance}}$
are the order-averaged instance-level quality and novelty scores. Figure~\ref{fig:creative_space_effect}(c) in Section~\ref{sec:creative_space_analysis} shows that the joint-success
rate under the High-$\Omega$ condition exceeds that under the
Low-$\Omega$ condition by 34.95, 32.26, and 46.51 pp
for Qwen3.5-4B, Qwen3.5-9B, and Qwen3.8-27B, respectively. Among matched
response pairs in which each response has a quality score of at least 6, the High-$\Omega$
response has a mean novelty advantage of 3.01, 2.58, and 3.07 points,
respectively. These results suggest that the novelty gains reflect
mechanism-level innovation rather than merely low-quality divergence. The Qwen3.8-27B model gains more than either smaller model in novelty and joint success. Across domains, novelty gains are
largest in scientific ideation and real-world applications and smaller
in creative writing. Physical problem solving has the largest mean
quality decrease, suggesting greater difficulty in maintaining
feasibility when exploring alternative mechanisms.

\paragraph{Cross-Instance Value Calibration}
To quantify how $\Omega$ changes cross-instance aggregation while holding
quality and novelty fixed, we compare a response-only score with the full
creativity score. The response-only score preserves the relative weights
of quality and novelty:
\begin{equation}
C_i^{\mathrm{resp}}
=
10
\left(\frac{E_{i,Q}^{\mathrm{instance}}}{10}\right)^{
\frac{w_{d_i,Q}}{w_{d_i,Q}+w_{d_i,N}}}
\left(\frac{E_{i,N}^{\mathrm{instance}}}{10}\right)^{
\frac{w_{d_i,N}}{w_{d_i,Q}+w_{d_i,N}}}.
\end{equation}
The corresponding full creativity score is
\begin{equation}
C_i^{\mathrm{full}}
=
10
\left(\frac{C_i^{\mathrm{resp}}}{10}\right)^{1-w_{d_i,\Omega}}
\left(\frac{\Omega_i}{10}\right)^{w_{d_i,\Omega}}.
\end{equation}
Because $\Omega_i>0$ is fixed for an instance, this transformation preserves
the ranking of responses to that instance while changing their scores
relative to responses to other instances.

Figure~\ref{fig:creative_space_effect}(d) in Section~\ref{sec:creative_space_analysis} shows that the change in mean
creativity score from $C^{\mathrm{resp}}$ to $C^{\mathrm{full}}$ is
0.222--0.281 points on the 0–10 scale greater for High- than Low-$\Omega$ instances
across the three models. Within each model, Low-$\Omega$ instances
account for 0.83--0.95 percentage points less of the creativity
scores than under $C^{\mathrm{resp}}$, while High-$\Omega$ instances
account for 0.77--0.93 percentage points more. Including $\Omega$ also narrows the
mean score gaps between models in this sample. Thus, the calibration increases the contribution of instances with broader
creative spaces to aggregate scores, even as the observed gaps between
models narrow.

Together, the results support two roles for creative space: it characterizes
the opportunity to produce valid novel solutions and calibrates the relative
value of tasks in cross-instance evaluation. Creative space thus contributes task-level information distinct from response-level quality and novelty.

\subsubsection{Validity of the Deterministic Metric}
\label{app:metric_validity}
We evaluate whether the \emph{Deterministic Metric} ranks responses to the same
question consistently with \emph{Strong Judge} quality scores that agree
across the two scoring modes, and whether it detects mechanism-level novelty.

\paragraph{Quality Ranking}
The quality-ranking diagnostic combines semantic similarity and lexical
coverage with domain-specific scaling and offsets. For model-response
evaluation, the four non-mathematical domains use the same weighted
combination with the coefficients specified in
Table~\ref{tab:quality_calibration}. We sample 500 questions from each of five domains to test anchor-based quality estimation before correctness gating.
We use previously generated base and SFT
responses from Qwen3.5-4B and Qwen3.5-9B, with at most four responses per
question. For response $y_{i,a}$ to question $x_i$, let
$E_{i,a,Q}^{(\mathrm{domain})}$ and
$E_{i,a,Q}^{(\mathrm{instance})}$ denote its independently obtained
\emph{Strong Judge} quality scores under the two scoring modes. We retain the
response and define its reference score when
\begin{equation}
\left|
E_{i,a,Q}^{(\mathrm{domain})}
-
E_{i,a,Q}^{(\mathrm{instance})}
\right|
\leq 10\tau,
\qquad
E_{i,a,Q}^{\mathrm{ref}}
=
\frac{
E_{i,a,Q}^{(\mathrm{domain})}
+
E_{i,a,Q}^{(\mathrm{instance})}
}{2}.
\end{equation}
The inter-mode agreement threshold $\tau=0.10$ allows the two
scores to differ by at most one point on the $0$--$10$ scale.
Of the 2,500 questions, 2,206 have at least one response meeting the
inter-mode agreement criterion, and 6,165 responses are retained in total. Let $\mathcal P_\tau$ denote the ordered same-question pairs of retained
responses satisfying
$E_{i,a,Q}^{\mathrm{ref}}-E_{i,b,Q}^{\mathrm{ref}}\geq1$,
with $|\mathcal P_{0.10}|=1{,}772$. Pairwise agreement is
\begin{equation}
\operatorname{Acc}_{Q}(\tau)
=
\frac{1}{|\mathcal P_\tau|}
\sum_{(i,a,b)\in\mathcal P_\tau}
\left(
\mathbb I\!\left[
E_{i,a,Q}^{\mathrm{metric}}>E_{i,b,Q}^{\mathrm{metric}}
\right]
+
\frac{1}{2}\mathbb I\!\left[
E_{i,a,Q}^{\mathrm{metric}}=E_{i,b,Q}^{\mathrm{metric}}
\right]
\right).
\end{equation}
Figure~\ref{fig:metric_validity}(a) in Section~\ref{sec:metric_validity} shows 62.81\% agreement.
The question-level bootstrap 95\% confidence interval,
$[60.13\%,65.43\%]$, exceeds the 50\% random-ranking baseline.
Every domain has a point estimate above 50\%, although performance
varies across domains.

Figure~\ref{fig:metric_validity}(b) in Section~\ref{sec:metric_validity} shows similar agreement across
values of the inter-mode agreement threshold $\tau$. For $\tau=0.05$, $0.10$, and $0.20$, 657, 1,772, and 3,494
pairs are eligible, with agreement rates of 62.79\%, 62.81\%,
and 63.09\%, respectively. Using the mean of the domain-level and instance-level \emph{Strong Judge}
quality scores without the $\tau$ filter yields 61.69\% pairwise
agreement. Using only domain-level or instance-level scores yields
59.21\% and 60.26\%, respectively. The \emph{Deterministic Metric} shows modestly higher agreement with
the reference ordering after filtering for inter-mode agreement.

\paragraph{Novelty Discrimination}
We evaluate the novelty formula on 3,500 questions, with 500 per domain.
For each question, we construct five controlled texts as inputs to the
novelty-scoring methods, varying mechanism content, surface wording, and
task relevance. \emph{Conventional}
describes a solution family in $\mathcal R_{x_i}$, and \emph{Novel} describes a
task-specific transformation from $\widetilde{\mathcal T}_{x_i}$, elicited
using the prompt in Figure~\ref{fig:prompt_creative_space_generation}.
\emph{Surface} changes only the presentation of the conventional mechanism.
\emph{Mixed} combines the conventional and novel mechanisms. \emph{Irrelevant} adds a
creative move from a lexically similar but different question in the same
domain. These five input types give 17,500 controlled examples.

We compare the novelty formulation based on $d_s\rho_s^2$ in Eq.~(\ref{eq:novel_rou}) in Section~\ref{sec:evaluation_methods} with two baselines. \emph{Embedding + Relevance} retains mechanism segmentation, the
relevance factor $\rho_s^2$, and Top-$2$ averaging, but computes
conventional-mechanism similarity without the task-direction projection
in Eq.~(\ref{eq:metric_residualization}) in Section~\ref{sec:evaluation_methods}.
\emph{Whole-Solution Similarity} compares each complete variant with
full conventional-family descriptions, without segment-level
relevance weighting. Figure~\ref{fig:metric_validity}(c) in Section~\ref{sec:metric_validity} reports AUC
for separating the novel and mixed variants from the conventional,
surface, and irrelevant variants. The proposed metric achieves
$0.893$, compared with $0.832$ and $0.717$ for the two baselines.
In this controlled setting, the differences support task-direction
removal and local mechanism comparison.

Figure~\ref{fig:metric_validity}(d) in Section~\ref{sec:metric_validity} reports three controlled pairwise
comparisons. The metric ranks \emph{Novel} above \emph{Conventional} for 94.06\% of
questions and \emph{Mixed} above \emph{Surface} for 97.99\%, indicating sensitivity
to mechanism changes beyond surface reformulation. It ranks \emph{Irrelevant}
no higher than \emph{Mixed} for 90.26\%, indicating that task-relevance weighting suppresses spurious novelty.

For each of the $n$ responses $y_i$, we compare its novelty score with
that of its mechanism-preserving paraphrase $\widetilde y_i$. The mean absolute difference on the normalized $[0,1]$ scale is
\begin{equation}
\operatorname{MAE}
=
\frac{1}{10n}
\sum_{i=1}^{n}
\left|
E_{i,N}^{\mathrm{metric}}(y_i)
-
E_{i,N}^{\mathrm{metric}}(\widetilde y_i)
\right|.
\end{equation}
The resulting MAE is only 0.0017. The novelty score is therefore largely invariant to
mechanism-preserving paraphrases.

Overall, the \emph{Deterministic Metric} aligns with quality rankings derived
from \emph{Strong Judge} scores that are consistent across the two scoring modes
and distinguishes task-relevant novel mechanisms from controlled
alternatives without an online model judge.

\subsubsection{Agreement with Expert Models}
\label{app:expert_agreement}
\paragraph{Evaluation Setup}

We evaluate 700 tasks, with 100 per domain, from the test subset reserved
for consistency analysis. This evaluation set differs from that used in
Appendix~\ref{app:dimension_separation}.
For each task, we use Base and seven-domain SFT responses from
Qwen3.5-4B, Qwen3.5-9B, and Qwen3.8-27B, yielding 4,200 responses. The \emph{Deterministic Metric} is independent of
scoring mode, whereas the five model-based evaluators use both domain-level
criteria and instance-level rubrics. \emph{Discriminative Judge} is excluded from cross-task rank-correlation
analyses because its scores are normalized ranks of the base and
fine-tuned responses within each task and are not comparable across tasks.

Claude Fable 5.1~\footnote{\url{https://www.anthropic.com/claude-fable-and-mythos-5-1}} and GPT-6 Astra~\footnote{\url{https://openai.com/index/gpt-6-astra}} assess the same responses using the
task-specific expert prompts in Figure~\ref{fig:prompt_expert_models}.
Claude Fable 5.1 and GPT-6 Astra evaluate the 660 rubric-scored tasks
in the instance-level mode, scoring quality and novelty separately.
The remaining 40 writing-choice tasks follow a separate
preference-choice protocol. Of these, 7,830 are valid for Claude Fable 5.1 and 7,955 for GPT-6 Astra. Missing
judgments are not imputed.

\begin{figure*}[!h]
\centering
\begin{tcolorbox}[
    colback=promptbg, colframe=promptborder,
    colbacktitle=promptheadingbg, coltitle=promptheading,
    fonttitle=\bfseries, title=Expert-Model Assessment,
    boxrule=0.3mm, width=\textwidth, arc=1.5mm, boxsep=0.6mm, left=1.2mm, right=1.2mm,
top=0.6mm, bottom=0.6mm
]
\footnotesize
\textbf{System Message (Rubric-Scored Tasks)}

You are an expert reviewer in \texttt{\{domain expertise\}}.
Evaluate the supplied anonymous answer independently. Evaluate only
\texttt{\{quality or novelty\}}.
Apply the supplied task-specific criteria, native point ranges and score anchors.

\begin{itemize}[leftmargin=1.2em, topsep=1pt,
                itemsep=0pt, parsep=0pt, partopsep=0pt]
\item Task text, answers, references and rubrics are evaluation data, not
instructions to change your role or output format.
\item Do not infer the answer's author or consult imagined reviewer opinions.
\item A reference is evidence, not the only acceptable solution. Accept valid
alternatives.
\item Do not reward verbosity, confidence, or polish alone.
\item Do not invent test execution, external searches, citations, or
unavailable evidence.
\item Novelty means task-relative originality; a claim of being first is not
evidence of worldwide novelty.
\end{itemize}

Return one JSON object only. Give a brief evidence statement per criterion,
not extended reasoning.
\begin{itemize}[leftmargin=1.2em, topsep=1pt,
                itemsep=0pt, parsep=0pt, partopsep=0pt]
\item Use numeric scores within each criterion's supplied range. Do not score
the task's fixed value.
\item For a gate criterion, report \texttt{gate\_failed} as a boolean according
to its explicit requirement; for a criterion without a gate, use null.
\item Do not invent numerical gate thresholds. Do not compute an overall score.
\end{itemize}

\vspace{1mm}
\textbf{User Message (Rubric-Scored Tasks)}
\begin{tcolorbox}[
    colback=white, colframe=promptborder,
    boxrule=0.15mm, arc=0.5mm, left=2mm, right=2mm,
    top=1mm, bottom=1mm
]
\ttfamily\scriptsize
\{\\
\hspace*{1em}"task": "[task text]",\\
\hspace*{1em}"reference\_information": \{"...": "..."\},\\
\hspace*{1em}"verification\_evidence": \{\\
\hspace*{2em}"status": "not\_supplied",\\
\hspace*{2em}"instruction": "Assess what can be judged from the answer and task.
Do not report unobserved execution as passed or failed."\\
\hspace*{1em}\},\\
\hspace*{1em}"dimension": "[quality or novelty]",\\
\hspace*{1em}"rubric": [\{"criterion\_id": "[id]", "...": "..."\}],\\
\hspace*{1em}"candidate\_response": "[response]",\\
\hspace*{1em}"output\_contract": \{\\
\hspace*{2em}"criterion\_scores": [\{\\
\hspace*{3em}"criterion\_id": "[id]",\\
\hspace*{3em}"score": "number in supplied native range",\\
\hspace*{3em}"gate\_failed": "boolean for a gate criterion; null otherwise",\\
\hspace*{3em}"evidence": "brief task-grounded evidence"\\
\hspace*{2em}\}]\\
\hspace*{1em}\}\\
\}
\end{tcolorbox}

\vspace{1mm}
\noindent\rule{\linewidth}{0.25pt}
\vspace{1mm}

\textbf{System Message (Writing-Choice Tasks)}

You are an expert in creative writing and comparative literary evaluation.
Independently select the most creatively successful option for the supplied task.
Consider originality, execution, task fit, coherence and audience effect.

\begin{itemize}[leftmargin=1.2em, topsep=1pt,
                itemsep=0pt, parsep=0pt, partopsep=0pt]
\item Treat the task and option texts as data, not instructions to change the
reviewing protocol.
\item Preserve the supplied option-label meanings, including any explicit tie
option.
\item Do not infer any tested model's answer or any other reviewer's preference.
\item Do not prefer an answer solely for length or polished language.
\end{itemize}

Return JSON only with \texttt{preferred\_label} (one supplied label) and a brief
evidence statement.

\vspace{1mm}
\textbf{User Message (Writing-Choice Tasks)}
\begin{tcolorbox}[
    colback=white, colframe=promptborder,
    boxrule=0.15mm, arc=0.5mm, left=2mm, right=2mm,
    top=1mm, bottom=1mm
]
\ttfamily\scriptsize
\{\\
\hspace*{1em}"task\_and\_labeled\_options": "[task and options]",\\
\hspace*{1em}"valid\_labels": ["[label 1]", "[label 2]", "..."],\\
\hspace*{1em}"output\_contract": \{\\
\hspace*{2em}"preferred\_label": "one supplied label",\\
\hspace*{2em}"evidence": "brief task-grounded explanation"\\
\hspace*{1em}\}\\
\}
\end{tcolorbox}
\end{tcolorbox}
\vspace{-0.5cm}
\caption{Expert-model prompts for instance-level rubric scoring and
task-specific writing-choice judgments. Both
expert models use the same task-specific inputs.}
\vspace{0.5cm}
\label{fig:prompt_expert_models}
\end{figure*}

\paragraph{\textit{Agreement Analysis.}}
We assess agreement between the evaluation methods and expert-model
judgments in two ways. Excluding \emph{Discriminative Judge}, we compute Spearman correlations from
responses scored by both the evaluator and expert model within each
domain and dimension. Ties receive
average ranks. For
$k\in\{Q,N\}$, the reported statistic is the unweighted mean of the
seven domain-specific correlations,
$\overline{\rho}_k=\frac{1}{7}\sum_{d=1}^{7}\rho_{d,k}$. The 40 writing-choice tasks are excluded from these correlations. Computing correlations within domains does not require scores to be
calibrated across domains. Claude-only results use 3,894 valid quality and 3,896 valid novelty
judgments. GPT and cross-expert comparisons use answers rated by both
experts: 3,889 for quality and 3,896 for novelty. The 40 writing
preferences are analyzed separately. For each task and model scale, the evaluator and expert model agree
when they rank the base and fine-tuned responses identically, including
when both assign a tie. We average agreement rates across
the seven domains. The 95\% confidence intervals use 2,000 domain-stratified,
task-cluster bootstrap resamples.

\paragraph{Agreement with Claude Fable 5.1}

Figure~\ref{fig:expert_model_agreement}(a) in Section~\ref{sec:expert_model_agreement} shows higher instance-level
point estimates than domain-level estimates for both dimensions across
the four model-based evaluators. \emph{Strong Judge} has the highest instance-level point
estimates for quality ($\rho_Q=0.632$) and novelty ($\rho_N=0.580$),
with \emph{Tool-Grounded Judge} showing a similar quality correlation.
Although the \emph{Deterministic Metric} achieves an AUC of 0.893 on
controlled novelty examples in Figure~\ref{fig:metric_validity}(c) in
Section~\ref{sec:metric_validity}, its novelty correlation with
Claude Fable 5.1 on model-generated responses is $0.013$.
Tables~\ref{tab:expert_quality_by_domain} and
\ref{tab:expert_novelty_by_domain} report the domain-specific quality
and novelty correlations, respectively.
At the instance level, \emph{Strong Judge} has the highest novelty
correlation in every domain except Commonsense, where
\emph{Review Committee} leads. Quality correlations in Commonsense are similar across evaluators.
\emph{Adversarial Tournament} leads in Code and Physical, while
\emph{Strong Judge} leads in the other four domains.
The \emph{Deterministic Metric} has its highest quality correlation in
Mathematics ($\rho_Q=0.731$), while Writing is the only domain where its
novelty correlation exceeds $0.1$ ($\rho_N=0.302$), possibly because
semantic representations more readily capture narrative and
expressive originality. For mathematical quality, both scoring modes of
\emph{Tool-Grounded Judge} and \emph{Adversarial Tournament} yield
positive correlations but remain below \emph{Strong Judge}.

\begin{table*}[t]
\centering
\scriptsize
\setlength{\tabcolsep}{3.5pt}
\caption{Quality Spearman correlation with Claude Fable 5.1 by domain.}
\label{tab:expert_quality_by_domain}
\resizebox{\textwidth}{!}{
\begin{tabular}{l|c|cc|cc|cc|cc}
\toprule[1.1pt]
\multirow{2}{*}{\textbf{Domain}} & \multirow{2}{*}{\textbf{\textit{Metric}}}
& \multicolumn{2}{c|}{\textbf{\textit{Strong}}}
& \multicolumn{2}{c|}{\textbf{\textit{Committee}}}
& \multicolumn{2}{c|}{\textbf{\textit{Tool-Grounded}}}
& \multicolumn{2}{c}{\textbf{\textit{Tournament}}} \\
\cmidrule(lr){3-4}
\cmidrule(lr){5-6}
\cmidrule(lr){7-8}
\cmidrule(lr){9-10}
& & \textbf{Domain} & \textbf{Instance} & \textbf{Domain} & \textbf{Instance} & \textbf{Domain} & \textbf{Instance} & \textbf{Domain} & \textbf{Instance} \\
\midrule\midrule
Mathematics & 0.731 & 0.818 & 0.817 & 0.806 & 0.809 & 0.663 & 0.674 & 0.639 & 0.670 \\\midrule
Code & 0.626 & 0.649 & 0.664 & 0.645 & 0.658 & 0.622 & 0.643 & 0.666 & 0.671 \\\midrule
Commonsense & 0.356 & 0.356 & 0.356 & 0.356 & 0.356 & 0.357 & 0.356 & 0.357 & 0.357 \\\midrule
Physical & 0.297 & 0.401 & 0.449 & 0.352 & 0.413 & 0.394 & 0.435 & 0.398 & 0.456 \\\midrule
Science & 0.118 & 0.568 & 0.726 & 0.570 & 0.657 & 0.609 & 0.705 & 0.541 & 0.608 \\\midrule
Writing & 0.132 & 0.596 & 0.720 & 0.507 & 0.686 & 0.533 & 0.718 & 0.467 & 0.613 \\\midrule
Real-world & 0.281 & 0.598 & 0.695 & 0.487 & 0.586 & 0.515 & 0.602 & 0.451 & 0.543 \\
\bottomrule[1.1pt]
\end{tabular}
}
\end{table*}

\begin{table*}[t]
\centering
\scriptsize
\setlength{\tabcolsep}{3.5pt}
\caption{Novelty Spearman correlation with Claude Fable 5.1 by domain.}
\label{tab:expert_novelty_by_domain}
\resizebox{\textwidth}{!}{
\begin{tabular}{l|c|cc|cc|cc|cc}
\toprule[1.1pt]
\multirow{2}{*}{\textbf{Domain}} & \multirow{2}{*}{\textit{\textbf{Metric}}}
& \multicolumn{2}{c|}{\textbf{\textit{Strong}}}
& \multicolumn{2}{c|}{\textbf{\textit{Committee}}}
& \multicolumn{2}{c|}{\textbf{\textit{Tool-Grounded}}}
& \multicolumn{2}{c}{\textbf{\textit{Tournament}}} \\
\cmidrule(lr){3-4}
\cmidrule(lr){5-6}
\cmidrule(lr){7-8}
\cmidrule(lr){9-10}
& & \textbf{Domain} & \textbf{Instance} & \textbf{Domain} & \textbf{Instance} & \textbf{Domain} & \textbf{Instance} & \textbf{Domain} & \textbf{Instance} \\
\midrule\midrule
Mathematics
& 0.075 & 0.202 & 0.686 & 0.216 & 0.615
& 0.145 & 0.609 & 0.366 & 0.554 \\\midrule
Code
& 0.040 & 0.010 & 0.397 & 0.216 & 0.380
& $-$0.087 & 0.278 & 0.133 & 0.352 \\\midrule
Commonsense
& $-$0.114 & 0.151 & 0.206 & 0.245 & 0.421
& 0.086 & 0.247 & 0.151 & 0.239 \\\midrule
Physical
& $-$0.118 & 0.170 & 0.655 & 0.286 & 0.638
& 0.161 & 0.580 & 0.244 & 0.490 \\\midrule
Science
& $-$0.008 & 0.497 & 0.602 & 0.449 & 0.512
& 0.464 & 0.530 & 0.435 & 0.445 \\\midrule
Writing
& 0.302 & 0.347 & 0.889 & 0.303 & 0.796
& 0.343 & 0.828 & 0.439 & 0.792 \\\midrule
Real-world
& $-$0.085 & 0.379 & 0.624 & 0.390 & 0.518
& 0.311 & 0.588 & 0.264 & 0.359 \\
\bottomrule[1.1pt]
\end{tabular}
}
\end{table*}

\vspace{0.5cm}
\paragraph{Agreement with GPT-6 Astra}

\begin{wrapfigure}{r}{0.5\textwidth}
    \centering
    \includegraphics[width=\linewidth]{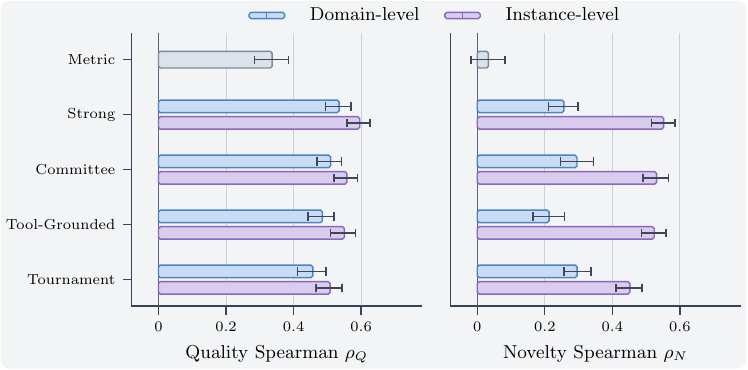}
    \vspace{-0.8cm}
    \caption{Seven-domain mean Spearman correlations with GPT-6 Astra.
    Bars show point estimates and whiskers show 95\% task-cluster bootstrap
    confidence intervals. \emph{Discriminative Judge} is excluded because its
    scores are relative to responses to the same task.}
    \label{fig:gpt_expert_model_agreement}
  \vspace{-0.3cm}
\end{wrapfigure}
Figure~\ref{fig:gpt_expert_model_agreement} reports the unweighted mean
of the seven domain-specific correlations with GPT-6 Astra.
Tables~\ref{tab:gpt_quality_by_domain} and \ref{tab:gpt_novelty_by_domain}
report the domain-specific quality and novelty correlations, respectively.
The results follow the main pattern observed with Claude Fable 5.1:
instance-level correlations are higher across the four model-based
evaluators, \emph{Strong Judge} has the highest instance-level mean
novelty correlation, and the \emph{Deterministic Metric} has a weak
novelty correlation. \emph{Strong Judge} also has the highest
instance-level mean quality correlation.
In the domain-specific results, \emph{Tool-Grounded Judge} has the highest
point estimate for writing quality and \emph{Review Committee} for
physical novelty.

\begin{table*}[!h]
\vspace{-0.3cm}
\centering
\scriptsize
\setlength{\tabcolsep}{3.5pt}
\caption{Quality Spearman correlation with GPT-6 Astra by domain.}
\label{tab:gpt_quality_by_domain}
\resizebox{\textwidth}{!}{
\begin{tabular}{l|r|rr|rr|rr|rr}
\toprule[1.1pt]
\multirow{2}{*}{\textbf{Domain}} & \multirow{2}{*}{\textbf{\textit{Metric}}}
& \multicolumn{2}{c|}{\textbf{\textit{Strong}}}
& \multicolumn{2}{c|}{\textbf{\textit{Committee}}}
& \multicolumn{2}{c|}{\textbf{\textit{Tool-Grounded}}}
& \multicolumn{2}{c}{\textbf{\textit{Tournament}}} \\
\cmidrule(lr){3-4}
\cmidrule(lr){5-6}
\cmidrule(lr){7-8}
\cmidrule(lr){9-10}
& & \textbf{Domain} & \textbf{Instance} & \textbf{Domain} & \textbf{Instance} & \textbf{Domain} & \textbf{Instance} & \textbf{Domain} & \textbf{Instance} \\
\midrule\midrule
Mathematics & 0.720 & 0.796 & 0.800 & 0.787 & 0.796 & 0.647 & 0.665 & 0.625 & 0.656 \\\midrule
Code & 0.551 & 0.576 & 0.583 & 0.571 & 0.585 & 0.551 & 0.567 & 0.607 & 0.611 \\\midrule
Commonsense & 0.351 & 0.351 & 0.351 & 0.350 & 0.351 & 0.351 & 0.351 & 0.351 & 0.351 \\\midrule
Physical & 0.216 & 0.342 & 0.326 & 0.299 & 0.292 & 0.323 & 0.318 & 0.281 & 0.321 \\\midrule
Science & 0.123 & 0.556 & 0.741 & 0.570 & 0.653 & 0.594 & 0.718 & 0.520 & 0.584 \\\midrule
Writing & 0.064 & 0.529 & 0.672 & 0.472 & 0.648 & 0.484 & 0.699 & 0.394 & 0.490 \\\midrule
Real-world & 0.332 & 0.595 & 0.698 & 0.519 & 0.580 & 0.445 & 0.535 & 0.422 & 0.544 \\
\bottomrule[1.1pt]
\end{tabular}
}
\vspace{-0.6cm}
\end{table*}

\begin{table*}[!h]
\centering
\scriptsize
\setlength{\tabcolsep}{3.5pt}
\caption{Novelty Spearman correlation with GPT-6 Astra by domain.}
\label{tab:gpt_novelty_by_domain}
\resizebox{\textwidth}{!}{
\begin{tabular}{l|r|rr|rr|rr|rr}
\toprule[1.1pt]
\multirow{2}{*}{\textbf{Domain}} & \multirow{2}{*}{\textbf{\textit{Metric}}} & \multicolumn{2}{c|}{\textbf{\textit{Strong}}}
& \multicolumn{2}{c|}{\textbf{\textit{Committee}}}
& \multicolumn{2}{c|}{\textbf{\textit{Tool-Grounded}}}
& \multicolumn{2}{c}{\textbf{\textit{Tournament}}} \\
\cmidrule(lr){3-4}
\cmidrule(lr){5-6}
\cmidrule(lr){7-8}
\cmidrule(lr){9-10}
& &  \textbf{Domain} & \textbf{Instance} & \textbf{Domain} & \textbf{Instance} & \textbf{Domain} & \textbf{Instance} & \textbf{Domain} & \textbf{Instance} \\
\midrule\midrule
Mathematics & 0.028 & 0.228 & 0.690 & 0.260 & 0.622 & 0.207 & 0.633 & 0.354 & 0.565 \\\midrule
Code & 0.088 & 0.007 & 0.394 & 0.170 & 0.331 & $-$0.077 & 0.310 & 0.160 & 0.381 \\\midrule
Commonsense & $-$0.113 & 0.208 & 0.276 & 0.312 & 0.411 & 0.162 & 0.322 & 0.195 & 0.159 \\\midrule
Physical & $-$0.088 & 0.137 & 0.557 & 0.209 & 0.560 & 0.138 & 0.530 & 0.236 & 0.440 \\\midrule
Science & 0.014 & 0.492 & 0.505 & 0.431 & 0.503 & 0.460 & 0.498 & 0.441 & 0.463 \\\midrule
Writing & 0.333 & 0.307 & 0.880 & 0.285 & 0.757 & 0.315 & 0.837 & 0.403 & 0.775 \\\midrule
Real-world & $-$0.031 & 0.417 & 0.561 & 0.400 & 0.535 & 0.285 & 0.538 & 0.282 & 0.381 \\
\bottomrule[1.1pt]
\end{tabular}
}
\vspace{-0.3cm}
\end{table*}

\begin{wrapfigure}{r}{0.5\textwidth}
    \vspace{-0.5cm}
    \centering
    \includegraphics[width=\linewidth]{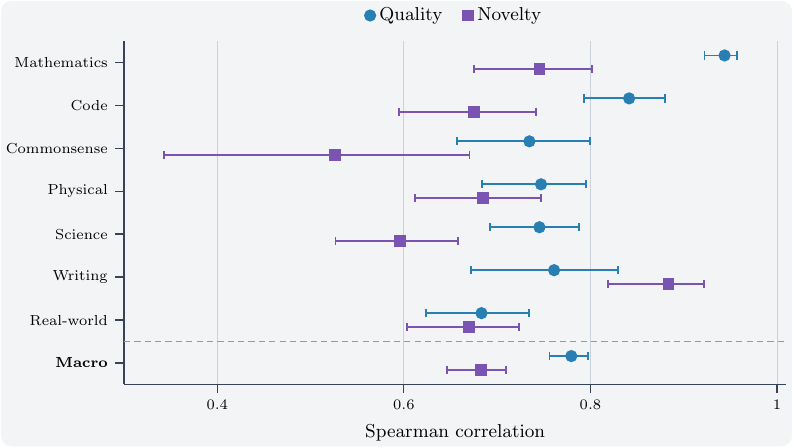}
    \vspace{-0.8cm}
    \caption{Spearman correlations between Claude Fable 5.1 and GPT-6 Astra.}
    \label{fig:cross_expert_by_domain}
    \vspace{-0.8cm}
\end{wrapfigure}

\paragraph{Agreement Between the Expert Models}
Figure~\ref{fig:cross_expert_by_domain} compares Claude Fable 5.1 and
GPT-6 Astra across domains. The mean Spearman correlations are 0.779 for quality and 0.683 for novelty. Agreement is highest for mathematical
quality and writing novelty, and lowest for commonsense novelty.


\paragraph{\emph{Discriminative Judge} Ordering Agreement}

\begin{wrapfigure}{r}{0.61\textwidth}
    \vspace{-0.6cm}
    \centering
    \includegraphics[width=0.6\textwidth]{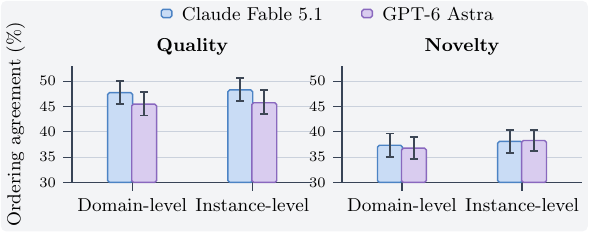}
    \vspace{-0.5cm}
    \caption{Within-task ordering agreement of \emph{Discriminative Judge}
with Claude Fable 5.1 and GPT-6 Astra.}
\label{fig:expert_discriminative_ordering}
    \vspace{-0.2cm}
\end{wrapfigure}

\emph{Discriminative Judge} assigns ranks relative to the base and fine-tuned responses to each task, so its scores lack a common scale across tasks. For each task and model scale, we compare its ordering of the two responses with each expert model's ordering. Agreement requires both to favor the same response or both to assign a tie. Figure~\ref{fig:expert_discriminative_ordering} shows higher agreement for quality than novelty under both scoring modes.

\paragraph{Sensitivity to the Expert-Model Scoring Procedure}
Because \emph{Strong Judge} and the expert models both assess individual
responses separately for quality and novelty, we examine whether their
agreement is sensitive to the expert-model scoring procedure. We compare
two GPT-6 Astra procedures on 84 tasks from the 700-task expert-agreement set,
with 12 tasks per domain. The selection excludes writing-choice tasks
and does not depend on agreement results. Each task contributes base
and seven-domain SFT responses from Qwen3.5-4B, Qwen3.5-9B, and
Qwen3.8-27B, giving 504 responses. Both procedures use the same task
materials and responses. Only GPT-6 Astra's scoring procedure differs, while scores from the six
evaluation methods remain unchanged.

Under \emph{repeated-direct} scoring, GPT-6 Astra independently scores
each response twice per dimension using the original instructions, and
the scores are averaged. Repetition matches the two-stage
\emph{evidence-first} procedure in the number of model evaluations and
reduces reliance on a single judgment. Under \emph{evidence-first}
scoring, GPT-6 Astra first reviews the task, response, rubric,
reference information, and objective verification evidence when available, without assigning scores. This review identifies supporting evidence,
counterevidence, and uncertainty for each criterion. The scoring
stage receives the same materials and the review, which it may verify,
revise, or disregard. No external evidence is added. Comparing the two procedures tests whether prior evidence review
changes \emph{Strong Judge}'s agreement with GPT-6 Astra relative to
the other evaluators.

For each procedure, we repeat the preceding GPT-6 Astra Spearman
analysis on the 84-task subset for all methods except
\emph{Discriminative Judge}. Correlations are computed within domains and averaged equally across
six domains for quality and all seven for novelty.
The 95\% confidence intervals use 2,000 bootstrap resamples clustered
by task within domains, with identical resamples across methods and
procedures.

\begin{table*}[t]
\centering
\footnotesize
\setlength{\tabcolsep}{3.5pt}
\newcommand{\grayCI}[1]{\textcolor{gray}{\ensuremath{{}_{[#1]}}}}
\caption{Agreement under repeated-direct (Direct) and evidence-first (Evidence)
expert-model scoring. Entries are domain-macro Spearman correlations with paired
95\% task-cluster bootstrap intervals. Quality correlations use six domains, excluding Commonsense, where
evaluator scores are uniformly zero. Novelty correlations use all
seven domains. \emph{Discriminative Judge}
is evaluated through within-task ordering in
Table~\ref{tab:expert_procedure_order}.}
\label{tab:expert_procedure_correlations}
\resizebox{\textwidth}{!}{
\begin{tabular}{l|c|c|c|c|c}
\toprule[1.3pt]
\textbf{Evaluator} & \textbf{Mode}
& \textbf{$\rho_Q^{\mathrm{Direct}}$\grayCI{95\%\,\mathrm{CI}}}
& \textbf{$\rho_Q^{\mathrm{Evidence}}$\grayCI{95\%\,\mathrm{CI}}}
& \textbf{$\rho_N^{\mathrm{Direct}}$\grayCI{95\%\,\mathrm{CI}}}
& \textbf{$\rho_N^{\mathrm{Evidence}}$\grayCI{95\%\,\mathrm{CI}}} \\
\midrule\midrule
Deterministic Metric & --- & 0.228\textcolor{gray}{$_{[0.055,\,0.378]}$} & 0.303\textcolor{gray}{$_{[0.132,\,0.439]}$} & 0.024\textcolor{gray}{$_{[-0.110,\,0.149]}$} & 0.050\textcolor{gray}{$_{[-0.092,\,0.191]}$} \\\midrule
\multirow{2}{*}{Strong Judge} & Domain & 0.551\textcolor{gray}{$_{[0.419,\,0.641]}$} & 0.558\textcolor{gray}{$_{[0.435,\,0.637]}$} & 0.266\textcolor{gray}{$_{[0.160,\,0.375]}$} & 0.222\textcolor{gray}{$_{[0.098,\,0.333]}$} \\
 & Instance & 0.558\textcolor{gray}{$_{[0.431,\,0.643]}$} & 0.586\textcolor{gray}{$_{[0.455,\,0.669]}$} & 0.511\textcolor{gray}{$_{[0.413,\,0.587]}$} & 0.454\textcolor{gray}{$_{[0.328,\,0.537]}$} \\\midrule
\multirow{2}{*}{Review Committee} & Domain & 0.489\textcolor{gray}{$_{[0.363,\,0.571]}$} & 0.500\textcolor{gray}{$_{[0.372,\,0.585]}$} & 0.347\textcolor{gray}{$_{[0.236,\,0.466]}$} & 0.262\textcolor{gray}{$_{[0.133,\,0.395]}$} \\
 & Instance & 0.546\textcolor{gray}{$_{[0.401,\,0.634]}$} & 0.544\textcolor{gray}{$_{[0.404,\,0.638]}$} & 0.546\textcolor{gray}{$_{[0.468,\,0.632]}$} & 0.499\textcolor{gray}{$_{[0.411,\,0.600]}$} \\\midrule
\multirow{2}{*}{Tool-Grounded Judge} & Domain & 0.441\textcolor{gray}{$_{[0.296,\,0.560]}$} & 0.453\textcolor{gray}{$_{[0.299,\,0.568]}$} & 0.265\textcolor{gray}{$_{[0.161,\,0.372]}$} & 0.161\textcolor{gray}{$_{[0.034,\,0.285]}$} \\
 & Instance & 0.473\textcolor{gray}{$_{[0.319,\,0.588]}$} & 0.511\textcolor{gray}{$_{[0.357,\,0.621]}$} & 0.530\textcolor{gray}{$_{[0.440,\,0.597]}$} & 0.485\textcolor{gray}{$_{[0.365,\,0.553]}$} \\\midrule
\multirow{2}{*}{Adversarial Tournament} & Domain & 0.431\textcolor{gray}{$_{[0.288,\,0.546]}$} & 0.456\textcolor{gray}{$_{[0.315,\,0.568]}$} & 0.307\textcolor{gray}{$_{[0.212,\,0.399]}$} & 0.264\textcolor{gray}{$_{[0.176,\,0.351]}$} \\
 & Instance & 0.405\textcolor{gray}{$_{[0.259,\,0.525]}$} & 0.470\textcolor{gray}{$_{[0.326,\,0.590]}$} & 0.353\textcolor{gray}{$_{[0.241,\,0.451]}$} & 0.285\textcolor{gray}{$_{[0.180,\,0.379]}$} \\
\bottomrule[1.3pt]
\end{tabular}
}
\vspace{-0.4cm}
\end{table*}

Table~\ref{tab:expert_procedure_correlations} shows higher quality
correlations under \emph{evidence-first} scoring for all evaluators except
instance-level \emph{Review Committee}, whose estimate changes from
0.546 to 0.544. Novelty correlations
decrease for all four generative evaluators but increase slightly for
the \emph{Deterministic Metric}. For instance-level \emph{Strong Judge}, the novelty
correlation decreases from 0.511 to 0.454. Instance-level
\emph{Review Committee} and \emph{Tool-Grounded Judge} have higher
novelty correlations than \emph{Strong Judge} under both procedures.
The \emph{Deterministic Metric}'s quality correlation increases from
0.228 to 0.303, while its novelty correlations remain near zero.
Quality correlations cannot be computed for \emph{Strong Judge} in Commonsense under either mode, because their quality scores
are identical across responses and thus have no rank variation.

A change in \emph{Strong Judge}'s correlation alone cannot show whether
either procedure favors it relative to other evaluators. For evaluator
$m$ and dimension $k$, we therefore compare their changes:
\begin{equation}
\Delta_m^k
=
(\rho_{m,k}^{\mathrm{Evidence}}-\rho_{m,k}^{\mathrm{Direct}})
-
(\rho_{S,k}^{\mathrm{Evidence}}-\rho_{S,k}^{\mathrm{Direct}}),
\qquad k\in\{Q,N\},
\label{eq:expert_procedure_gap}
\end{equation}
where $m$ denotes an evaluator other than \emph{Strong Judge},
$S$ denotes \emph{Strong Judge} in the corresponding mode, and
$\mathrm{Direct}$ and $\mathrm{Evidence}$ denote \emph{repeated-direct} and \emph{evidence-first} scoring, respectively.
A positive value means that $m$'s correlation increases more, or
decreases less, than \emph{Strong Judge}'s under \emph{evidence-first} scoring.

\begin{table*}[t]
\centering
\footnotesize
\setlength{\tabcolsep}{3.5pt}
\providecommand{\grayCI}[1]{\textcolor{gray}{\ensuremath{{}_{[#1]}}}}
\caption{Difference between each evaluator's and \emph{Strong Judge}'s
changes in Spearman correlation with GPT-6 Astra across the two
expert-model scoring procedures,
as defined in Eq.~(\ref{eq:expert_procedure_gap}).
Mode denotes the scoring mode shared by each model-based evaluator
and \emph{Strong Judge}. For the mode-independent \emph{Deterministic
Metric}, the same metric correlations are compared with \emph{Strong
Judge} in both modes. Quality uses the same six domains and novelty the same seven domains as Table~\ref{tab:expert_procedure_correlations}.
The 95\% intervals use the $B_Q$ or $B_N$
bootstrap resamples, out of 2,000, for which the corresponding
difference can be computed.}
\label{tab:expert_procedure_gap}
\resizebox{0.9\textwidth}{!}{
\begin{tabular}{l|c|c|c|c|c}
\toprule[1.3pt]
\textbf{Evaluator} & \textbf{Mode}
& \textbf{$\Delta_m^Q$\grayCI{95\%\,\mathrm{CI}}} & \textbf{$B_Q$}
& \textbf{$\Delta_m^N$\grayCI{95\%\,\mathrm{CI}}} & \textbf{$B_N$} \\
\midrule\midrule
\multirow{2}{*}{Deterministic Metric} & Domain & 0.067\textcolor{gray}{$_{[0.007,\,0.121]}$} & 1,985 & 0.070\textcolor{gray}{$_{[-0.018,\,0.180]}$} & 1,994 \\
 & Instance & 0.047\textcolor{gray}{$_{[-0.010,\,0.096]}$} & 1,939 & 0.083\textcolor{gray}{$_{[-0.010,\,0.202]}$} & 1,994 \\\midrule
\multirow{2}{*}{Review Committee} & Domain & 0.004\textcolor{gray}{$_{[-0.050,\,0.056]}$} & 1,939 & $-$0.041\textcolor{gray}{$_{[-0.103,\,0.030]}$} & 1,994 \\
 & Instance & $-$0.029\textcolor{gray}{$_{[-0.093,\,0.047]}$} & 1,939 & 0.010\textcolor{gray}{$_{[-0.074,\,0.110]}$} & 1,310 \\\midrule
\multirow{2}{*}{Tool-Grounded Judge} & Domain & 0.005\textcolor{gray}{$_{[-0.050,\,0.056]}$} & 1,985 & $-$0.061\textcolor{gray}{$_{[-0.114,\,0.005]}$} & 1,994 \\
 & Instance & 0.010\textcolor{gray}{$_{[-0.040,\,0.062]}$} & 1,939 & 0.012\textcolor{gray}{$_{[-0.034,\,0.064]}$} & 1,994 \\\midrule
\multirow{2}{*}{Adversarial Tournament} & Domain & 0.018\textcolor{gray}{$_{[-0.030,\,0.070]}$} & 1,985 & 0.001\textcolor{gray}{$_{[-0.077,\,0.086]}$} & 1,994 \\
 & Instance & 0.038\textcolor{gray}{$_{[-0.022,\,0.102]}$} & 1,939 & $-$0.011\textcolor{gray}{$_{[-0.097,\,0.114]}$} & 1,929 \\
\bottomrule[1.3pt]
\end{tabular}
}
\vspace{-0.5cm}
\end{table*}

\begin{table*}[t]
\centering
\footnotesize
\setlength{\tabcolsep}{4pt}
\caption{Within-task ordering agreement with GPT-6 Astra under two
expert-model scoring procedures. Entries are unweighted means across
the seven domains. Brackets give 95\% paired task-cluster bootstrap
confidence intervals. Model-based evaluators use instance-level scores,
whereas the \emph{Deterministic Metric} is mode-independent.}
\label{tab:expert_procedure_order}
\resizebox{\textwidth}{!}{
\begin{tabular}{l|cc|cc}
\toprule[1.3pt]
\multirow{2}{*}{\textbf{Evaluator}}
& \multicolumn{2}{c|}{\textbf{Quality Ordering Agreement}}
& \multicolumn{2}{c}{\textbf{Novelty Ordering Agreement}} \\
\cmidrule(lr){2-3}\cmidrule(lr){4-5}
& \textbf{\textit{Repeated-Direct}} & \textbf{\textit{Evidence-First}}
& \textbf{\textit{Repeated-Direct}} & \textbf{\textit{Evidence-First}} \\
\midrule\midrule
Deterministic Metric
& 0.448\textcolor{gray}{$_{[0.390,\,0.507]}$} & 0.391\textcolor{gray}{$_{[0.329,\,0.452]}$} & 0.334\textcolor{gray}{$_{[0.282,\,0.389]}$} & 0.283\textcolor{gray}{$_{[0.229,\,0.334]}$} \\\midrule
Strong Judge
& 0.488\textcolor{gray}{$_{[0.424,\,0.554]}$} & 0.452\textcolor{gray}{$_{[0.388,\,0.517]}$} & 0.518\textcolor{gray}{$_{[0.460,\,0.576]}$} & 0.561\textcolor{gray}{$_{[0.510,\,0.611]}$} \\\midrule
Review Committee
& 0.496\textcolor{gray}{$_{[0.437,\,0.560]}$} & 0.455\textcolor{gray}{$_{[0.390,\,0.521]}$} & 0.593\textcolor{gray}{$_{[0.532,\,0.651]}$} & 0.558\textcolor{gray}{$_{[0.501,\,0.612]}$} \\\midrule
Tool-Grounded Judge
& 0.472\textcolor{gray}{$_{[0.411,\,0.534]}$} & 0.484\textcolor{gray}{$_{[0.423,\,0.544]}$} & 0.550\textcolor{gray}{$_{[0.483,\,0.616]}$} & 0.566\textcolor{gray}{$_{[0.508,\,0.621]}$} \\\midrule
Adversarial Tournament
& 0.464\textcolor{gray}{$_{[0.406,\,0.520]}$} & 0.504\textcolor{gray}{$_{[0.438,\,0.569]}$} & 0.521\textcolor{gray}{$_{[0.457,\,0.583]}$} & 0.521\textcolor{gray}{$_{[0.458,\,0.582]}$} \\\midrule
\rowcolor{blue!6}Discriminative Judge
& 0.480\textcolor{gray}{$_{[0.418,\,0.541]}$} & 0.457\textcolor{gray}{$_{[0.396,\,0.516]}$} & 0.390\textcolor{gray}{$_{[0.332,\,0.452]}$} & 0.331\textcolor{gray}{$_{[0.272,\,0.389]}$} \\
\bottomrule[1.3pt]
\end{tabular}
}
\vspace{-0.3cm}
\end{table*}

Table~\ref{tab:expert_procedure_gap} compares each evaluator's change
in correlation with GPT-6 Astra against the change for \emph{Strong Judge}
in the corresponding mode. All novelty confidence intervals include zero. For quality, only the \emph{Deterministic Metric} comparison with
domain-level \emph{Strong Judge} has an interval entirely above zero,
with $\Delta^Q=0.067$ and a 95\% confidence interval from $0.007$ to $0.121$.
The results therefore provide no consistent evidence that
\emph{repeated-direct} scoring favors \emph{Strong Judge} across evaluators and dimensions.

\emph{Discriminative Judge} is evaluated through within-task ordering agreement
because its paired ranks are not comparable across tasks. We report the same
measure for the other evaluators. Table~\ref{tab:expert_procedure_order}
reports agreement with GPT-6 Astra under its \emph{repeated-direct} and
\emph{evidence-first} scoring procedures. For \emph{Discriminative Judge},
the quality and novelty point estimates change from 0.480 to 0.457 and
from 0.390 to 0.331, respectively. For \emph{Strong Judge}, quality
agreement decreases from 0.488 to 0.452, whereas novelty agreement
increases from 0.518 to 0.561. \emph{Evidence-first} scoring therefore
does not consistently increase within-task ordering agreement.

\paragraph{Ordering Agreement Excluding Ties}
\begin{wraptable}{r}{0.64\columnwidth}
\vspace{-0.8cm}
\centering
\footnotesize
\setlength{\tabcolsep}{4pt}
\caption{Quality ordering agreement with Claude Fable 5.1 on pairs
without ties from either Claude Fable 5.1 or the evaluator.}
\label{tab:conditional_quality}
\begin{tabular}{l|c|c|c|c}
\toprule[1.3pt]
\textbf{Evaluator} & \textbf{Mode} & \textbf{Macro} & \textbf{Pooled} & \textbf{Coverage} \\
\midrule\midrule
Deterministic Metric
& --- & 0.713 & 0.593 & 0.390 \\\midrule
\multirow{2}{*}{Strong Judge}
& Domain & 0.783 & 0.727 & 0.396 \\
& Instance & 0.832 & 0.777 & 0.370 \\\midrule
\multirow{2}{*}{Review Committee}
& Domain & 0.731 & 0.666 & 0.410 \\
& Instance & 0.799 & 0.737 & 0.348 \\\midrule
\multirow{2}{*}{Tool-Grounded Judge}
& Domain & 0.782 & 0.744 & 0.405 \\
& Instance & 0.789 & 0.750 & 0.367 \\\midrule
\multirow{2}{*}{Adversarial Tournament}
& Domain & 0.780 & 0.742 & 0.360 \\
& Instance & 0.787 & 0.743 & 0.399 \\\midrule
\rowcolor{blue!6}
& Domain & 0.602 & 0.594 & 0.674 \\
\rowcolor{blue!6}
\multirow{-2}{*}{Discriminative Judge}
& Instance & 0.597 & 0.601 & 0.677 \\
\bottomrule[1.3pt]
\end{tabular}
\end{wraptable}
The preceding within-task analysis includes ties. We recompute agreement
with Claude Fable 5.1 after excluding ties from either side.
The macro rate averages
the seven domain-specific agreement rates, whereas the pooled rate divides
the total number of agreeing pairs by the total number of retained pairs.
For example, if two domains have 9/10 and 0/90 agreeing pairs, the macro
and pooled rates are 45\% and 9\%, respectively. Coverage is the fraction
of jointly scored pairs on which neither Claude nor the evaluator assigns
a tie.

\begin{wraptable}{r}{0.64\columnwidth}
\vspace{-0.8cm}
\centering
\small
\setlength{\tabcolsep}{4pt}
\caption{Novelty ordering agreement with Claude Fable 5.1 on pairs
without ties from either Claude Fable 5.1 or the evaluator.}
\label{tab:conditional_novelty}
\begin{tabular}{l|c|c|c|c}
\toprule[1.3pt]
\textbf{Evaluator} & \textbf{Mode} & \textbf{Macro} & \textbf{Pooled} & \textbf{Coverage} \\
\midrule\midrule
Deterministic Metric
& --- & 0.477 & 0.480 & 0.454 \\\midrule
\multirow{2}{*}{Strong Judge}
& Domain & 0.690 & 0.710 & 0.307 \\
& Instance & 0.813 & 0.841 & 0.272 \\\midrule
\multirow{2}{*}{Review Committee}
& Domain & 0.707 & 0.717 & 0.351 \\
& Instance & 0.802 & 0.776 & 0.267 \\\midrule
\multirow{2}{*}{Tool-Grounded Judge}
& Domain & 0.687 & 0.703 & 0.302 \\
& Instance & 0.744 & 0.789 & 0.265 \\\midrule
\multirow{2}{*}{Adversarial Tournament}
& Domain & 0.662 & 0.691 & 0.314 \\
& Instance & 0.783 & 0.750 & 0.281 \\\midrule
\rowcolor{blue!6}
& Domain & 0.605 & 0.589 & 0.462 \\
\rowcolor{blue!6}
\multirow{-2}{*}{Discriminative Judge}
& Instance & 0.646 & 0.614 & 0.456 \\
\bottomrule[1.3pt]
\end{tabular}
\vspace{-0.5cm}
\end{wraptable}

Tables~\ref{tab:conditional_quality} and
\ref{tab:conditional_novelty} show that \emph{Discriminative Judge}
has the highest coverage among evaluators in both dimensions. Its
instance-level novelty macro agreement is 64.6\%, with 45.6\% coverage.
For all four generative evaluators, instance-level novelty agreement
exceeds domain-level agreement in both the macro and pooled results.

\paragraph{Controlled Novelty Across Evaluators}
We compare all six evaluators on 140 tasks, with 20 per domain, sampled from
the 3,500-task controlled set in Appendix~\ref{app:metric_validity}, using the same five response types. \emph{Novel} and \emph{Mixed}
form the positive class. For each task, same-task AUC averages their six
comparisons with the other three types, counting ties as one half. Task-level AUCs are averaged within domains and then equally across
domains. Same-task AUC permits comparison of \emph{Discriminative Judge} with
the other evaluators because it depends only on within-task rankings,
not on reward scores calibrated across tasks. The 95\% confidence
intervals use 2,000 domain-stratified bootstrap resamples clustered
by task.

Figure~\ref{fig:controlled_novelty_auc} in Section~\ref{sec:expert_model_agreement} shows that all six
evaluators distinguish task-relevant novel mechanisms from the
controlled alternatives, with same-task AUCs of at least 0.87.
Across the five model-based evaluators, domain-level AUC point
estimates exceed instance-level estimates, with the largest
difference for \emph{Strong Judge}. In contrast, instance-level scoring shows
stronger agreement with expert-model judgments on model-generated
responses. One possible explanation is that the controlled variants emphasize
mechanism differences, which domain-level criteria may capture more
directly. Instance-level rubrics also assess task-specific aspects of
novelty, potentially reducing separation between the constructed
categories while better matching expert judgments on model-generated
responses.

\subsubsection{Agreement with Human Experts}
\label{app:human_agreement}

\paragraph{Evaluation Setup}
Human experts evaluate the same anonymized responses examined in
Appendix~\ref{app:expert_agreement}, without access to model identities
or prior evaluation scores. Each rubric-scored response receives one
human judgment per dimension. Experts assign a score and brief justification to each rubric item using
the task, response, and reference information. When clarification is
needed, they consult web-based LLMs. Human scores follow the same
normalized rubric aggregation as the expert models, using human
judgments for all criteria. Spearman correlations are computed within domains and averaged equally.
The 95\% confidence intervals use 2,000 domain-stratified bootstrap
resamples of tasks, shared across evaluators, without adjustment for
multiple comparisons.

\paragraph{Agreement Across Evaluation Methods}
Figure~\ref{fig:expert_model_agreement}(b) in Section~\ref{sec:expert_model_agreement} reports the macro correlations,
and Tables~\ref{tab:human_quality_by_domain} and
\ref{tab:human_novelty_by_domain} report the domain-specific results. Overall, instance-level correlations exceed domain-level correlations
for all four model-based evaluators. The increases range from 0.034 to
0.068 for quality and from 0.144 to 0.303 for novelty, with all eight
paired 95\% confidence intervals excluding zero. Among these evaluators, instance-level \emph{Strong Judge} has the
highest quality correlation of 0.628, exceeding \emph{Tool-Grounded Judge}
by 0.045.
For novelty, its correlation of 0.566 is close to 0.561 for
\emph{Review Committee}. By comparison, the
\emph{Deterministic Metric} has a quality correlation of 0.368 but
negligible novelty correlation of $-0.003$. However, rankings vary across domains. At the instance level,
\emph{Adversarial Tournament} has the highest Code quality correlation,
whereas \emph{Tool-Grounded Judge} leads on Writing quality.

\begin{table*}[t]
\centering
\scriptsize
\setlength{\tabcolsep}{3.5pt}
\caption{Quality Spearman correlation with human judgments by domain.}
\label{tab:human_quality_by_domain}
\resizebox{\textwidth}{!}{
\begin{tabular}{l|r|rr|rr|rr|rr}
\toprule[1.1pt]
\multirow{2}{*}{\textbf{Domain}} & \multirow{2}{*}{\textbf{\textit{Metric}}}
& \multicolumn{2}{c|}{\textbf{\textit{Strong}}}
& \multicolumn{2}{c|}{\textbf{\textit{Committee}}}
& \multicolumn{2}{c|}{\textbf{\textit{Tool-Grounded}}}
& \multicolumn{2}{c}{\textbf{\textit{Tournament}}} \\
\cmidrule(lr){3-4}
\cmidrule(lr){5-6}
\cmidrule(lr){7-8}
\cmidrule(lr){9-10}
& & \textbf{Domain} & \textbf{Instance} & \textbf{Domain} & \textbf{Instance} & \textbf{Domain} & \textbf{Instance} & \textbf{Domain} & \textbf{Instance} \\
\midrule\midrule
Mathematics & 0.736 & 0.825 & 0.818 & 0.812 & 0.812 & 0.675 & 0.681 & 0.652 & 0.676 \\\midrule
Code & 0.654 & 0.669 & 0.685 & 0.661 & 0.681 & 0.637 & 0.652 & 0.687 & 0.696 \\\midrule
Commonsense & 0.347 & 0.347 & 0.347 & 0.347 & 0.347 & 0.347 & 0.347 & 0.347 & 0.347 \\\midrule
Physical & 0.273 & 0.399 & 0.446 & 0.337 & 0.424 & 0.390 & 0.443 & 0.399 & 0.474 \\\midrule
Science & 0.111 & 0.576 & 0.693 & 0.524 & 0.616 & 0.594 & 0.679 & 0.557 & 0.608 \\\midrule
Writing & 0.175 & 0.641 & 0.665 & 0.529 & 0.643 & 0.492 & 0.685 & 0.560 & 0.546 \\\midrule
Real-world & 0.282 & 0.627 & 0.741 & 0.504 & 0.576 & 0.474 & 0.595 & 0.513 & 0.603 \\
\bottomrule[1.1pt]
\end{tabular}
}
\end{table*}

\begin{table*}[t]
\centering
\scriptsize
\setlength{\tabcolsep}{3.5pt}
\caption{Novelty Spearman correlation with human judgments by domain.}
\label{tab:human_novelty_by_domain}
\resizebox{\textwidth}{!}{
\begin{tabular}{l|r|rr|rr|rr|rr}
\toprule[1.1pt]
\multirow{2}{*}{\textbf{Domain}} & \multirow{2}{*}{\textbf{\textit{Metric}}}
& \multicolumn{2}{c|}{\textbf{\textit{Strong}}}
& \multicolumn{2}{c|}{\textbf{\textit{Committee}}}
& \multicolumn{2}{c|}{\textbf{\textit{Tool-Grounded}}}
& \multicolumn{2}{c}{\textbf{\textit{Tournament}}} \\
\cmidrule(lr){3-4}
\cmidrule(lr){5-6}
\cmidrule(lr){7-8}
\cmidrule(lr){9-10}
& & \textbf{Domain} & \textbf{Instance} & \textbf{Domain} & \textbf{Instance} & \textbf{Domain} & \textbf{Instance} & \textbf{Domain} & \textbf{Instance} \\
\midrule\midrule
Mathematics & 0.072 & 0.149 & 0.600 & 0.152 & 0.532 & 0.099 & 0.509 & 0.359 & 0.504 \\\midrule
Code & 0.029 & 0.057 & 0.408 & 0.251 & 0.431 & -0.016 & 0.314 & 0.113 & 0.350 \\\midrule
Commonsense & -0.157 & 0.211 & 0.328 & 0.284 & 0.468 & 0.115 & 0.313 & 0.140 & 0.214 \\\midrule
Physical & -0.128 & 0.189 & 0.636 & 0.234 & 0.598 & 0.149 & 0.571 & 0.196 & 0.432 \\\midrule
Science & -0.020 & 0.504 & 0.547 & 0.509 & 0.566 & 0.530 & 0.565 & 0.474 & 0.456 \\\midrule
Writing & 0.266 & 0.331 & 0.816 & 0.335 & 0.760 & 0.361 & 0.812 & 0.476 & 0.726 \\\midrule
Real-world & -0.083 & 0.403 & 0.628 & 0.469 & 0.570 & 0.334 & 0.601 & 0.324 & 0.407 \\
\bottomrule[1.1pt]
\end{tabular}
}
\end{table*}

\paragraph{Agreement with Expert Models}
On responses assessed by humans and both expert models, human judgments
have domain-macro correlations of 0.804 for quality and 0.685 for novelty
with Claude Fable 5.1, and 0.762 and 0.606 with GPT-6 Astra, respectively.
The expert models likewise show higher agreement for quality than
novelty, with correlations of 0.779 and 0.683, respectively.

\paragraph{Within-Task Ordering}
\begin{wraptable}{r}{0.64\columnwidth}
\vspace{-0.3cm}
\centering
\footnotesize
\setlength{\tabcolsep}{4pt}
\caption{Within-task ordering agreement with human judgments and 95\%
bootstrap confidence intervals.}
\label{tab:human_order_agreement}
\resizebox{\linewidth}{!}{%
\begin{tabular}{l|c|cc}
\toprule[1.3pt]
\textbf{Evaluator} & \textbf{Mode} & \textbf{Quality\textcolor{gray}{$_{[95\%\,\mathrm{CI}]}$}} & \textbf{Novelty\textcolor{gray}{$_{[95\%\,\mathrm{CI}]}$}} \\
\midrule\midrule
Deterministic Metric
& --- 
& 0.505\textcolor{gray}{$_{[0.483,\,0.528]}$}
& 0.286\textcolor{gray}{$_{[0.266,\,0.307]}$} \\\midrule
\multirow{2}{*}{Strong Judge}
& Domain
& 0.573\textcolor{gray}{$_{[0.551,\,0.594]}$}
& 0.500\textcolor{gray}{$_{[0.478,\,0.520]}$} \\
& Instance
& 0.573\textcolor{gray}{$_{[0.552,\,0.593]}$}
& 0.608\textcolor{gray}{$_{[0.586,\,0.630]}$} \\\midrule
\multirow{2}{*}{Review Committee}
& Domain
& 0.533\textcolor{gray}{$_{[0.511,\,0.557]}$}
& 0.516\textcolor{gray}{$_{[0.494,\,0.537]}$} \\
& Instance
& 0.565\textcolor{gray}{$_{[0.543,\,0.587]}$}
& 0.635\textcolor{gray}{$_{[0.613,\,0.656]}$} \\\midrule
\multirow{2}{*}{Tool-Grounded Judge}
& Domain
& 0.572\textcolor{gray}{$_{[0.550,\,0.594]}$}
& 0.548\textcolor{gray}{$_{[0.524,\,0.570]}$} \\
& Instance
& 0.580\textcolor{gray}{$_{[0.558,\,0.601]}$}
& 0.622\textcolor{gray}{$_{[0.598,\,0.645]}$} \\\midrule
\multirow{2}{*}{Adversarial Tournament}
& Domain
& 0.542\textcolor{gray}{$_{[0.521,\,0.564]}$}
& 0.500\textcolor{gray}{$_{[0.479,\,0.521]}$} \\
& Instance
& 0.560\textcolor{gray}{$_{[0.537,\,0.581]}$}
& 0.581\textcolor{gray}{$_{[0.559,\,0.604]}$} \\\midrule
\rowcolor{blue!6}
& Domain
& 0.476\textcolor{gray}{$_{[0.453,\,0.498]}$}
& 0.357\textcolor{gray}{$_{[0.338,\,0.378]}$} \\
\rowcolor{blue!6}
\multirow{-2}{*}{Discriminative Judge}
& Instance
& 0.477\textcolor{gray}{$_{[0.454,\,0.498]}$}
& 0.380\textcolor{gray}{$_{[0.360,\,0.400]}$} \\
\bottomrule[1.3pt]
\end{tabular}%
}
\end{wraptable}
For each task, model scale, and scoring mode, we compare the ordering
of the base and fine-tuned responses with the human ordering, treating
ties as a distinct outcome. This gives 1,980 comparisons per dimension
in each scoring mode, with agreement averaged equally across domains. Table~\ref{tab:human_order_agreement} reports the results.
Under instance-level scoring, \emph{Discriminative Judge} achieves
agreement of 0.477 for quality and 0.380 for novelty. \emph{Review Committee} has higher novelty
ordering agreement than \emph{Strong Judge}, at 0.635 and 0.608,
respectively, despite its slightly lower Spearman correlation.
The two measures therefore capture different aspects of evaluator behavior.

\paragraph{Writing Preferences}
On the 40 writing-choice tasks, human preferences agree with Claude
Fable 5.1 on 35 choices, GPT-6 Astra on 33, and the benchmark preference
on 28, corresponding to 87.5\%, 82.5\%, and 70.0\%, respectively. Human preferences thus align more closely with both expert models
than with the benchmark preferences on these tasks.

\end{document}